%% file: example_paper.tex
\documentclass{article}

\usepackage{microtype}
\usepackage{graphicx}
\usepackage{subcaption}
\usepackage{placeins}
\usepackage{booktabs} 

\usepackage{hyperref}

\usepackage[preprint]{icml2026}
\hypersetup{pdfsubject={Preprint}}

\usepackage{amsmath}
\usepackage{amssymb}
\usepackage{mathtools}
\usepackage{amsthm}

\usepackage[capitalize,noabbrev]{cleveref}

\theoremstyle{plain}
\newtheorem{theorem}{Theorem}[section]

\newtheorem{corollary}[theorem]{Corollary}
\theoremstyle{definition}
\newtheorem{definition}[theorem]{Definition}

\theoremstyle{remark}

\newtheorem*{theoremcriticalrestatement}
    {Theorem~\ref{thm:general-critical-beta}}

\begin{document}

\twocolumn[
  \icmltitle{Beyond Gaussian and Dirichlet \texorpdfstring{$\beta$}{β}-VAEs: Critical Thresholds for the Local Stability of Posterior Collapse}



  \icmlsetsymbol{equal}{*}

  \begin{icmlauthorlist}
    \icmlauthor{Delphine Doutsas}{yyy,sch}
    \icmlauthor{Bruno Figliuzzi}{yyy}
  \end{icmlauthorlist}

  \icmlaffiliation{yyy}{Center of Statistics and Image, Mines Paris, PSL University, France}
  \icmlaffiliation{sch}{Laboratory of Perceptual Systems, {É}cole Normale Sup{é}rieure, PSL University, France}

  \icmlcorrespondingauthor{Delphine Doutsas}{delphine.doutsas@minesparis.psl.eu}
  \icmlcorrespondingauthor{Bruno Figliuzzi}{bruno.figliuzzi@minesparis.psl.eu}


  \vskip 0.3in
]



\printAffiliationsAndNotice{}  

\begin{abstract}
    Posterior collapse hinders the ability of variational autoencoders (VAEs) to learn informative latent representations. Although previous works have established its link to the regularization strength $\beta$, existing characterizations remain largely confined to Gaussian models, with a recent extension to Dirichlet latents. We derive a general critical threshold $\beta_c$ separating saddle-point and local-minimum regimes of jointly stationary collapsed configurations in VAEs with affine decoders. Its spectral expression separates the contributions of the latent distribution, likelihood, and data distribution, allowing the threshold to be computed before training and recovering previously established thresholds. We further show that replacing the KL regularizer with a sufficiently regular $f$-divergence with $f''(1)>0$ rescales the threshold without eliminating the local-minimum regime. Experiments on existing VAEs demonstrate the predictive power of this threshold under standard training conditions, while revealing its sensitivity to influential observations and its limitations with alternative regularizers. Our findings provide a theoretically grounded reference scale for choosing $\beta$ across VAE models and datasets.
\end{abstract}

\input{sections/introduction}
\input{sections/theory}

\input{sections/experiments}

\input{sections/discussion_ccl}

\section*{Acknowledgements}

We thank Christian Lantuejoul for insightful discussions and for kindly drawing our attention to several relevant references. We also gratefully acknowledge the support of TTi.5 at Mines Paris, PSL University. 

\section*{Impact Statement}

This paper presents work whose goal is to advance the field of Machine
Learning. There are many potential societal consequences of our work, none which we feel must be specifically highlighted here.


\bibliography{example_paper}
\bibliographystyle{icml2026}

\newpage

\onecolumn
\appendix

\include{appendices/more_experiments}
\include{appendices/proofs}

\include{appendices/llm_declaration}


\end{document}

%% file: sections/introduction.tex
\section{Introduction}

Variational autoencoders (VAEs) \cite{kingma-welling-vae, rezende-vae, vae-kingma-intro-2019} are generative models that represent high-dimensional observations in a lower-dimensional probabilistic latent space. They are widely used for probabilistic modeling and representation learning, particularly in scientific applications where latent variables may represent interpretable quantities of interest, such as material abundances in blind hyperspectral unmixing \cite{mantripragada-hyperspectral-dirihchlet-latent-vae} or biological factors in single-cell RNA sequencing \cite{svensson-ldvae-scrna, transcriptomic-nb-vae}. Posterior collapse, a degenerate regime in which the variational posterior coincides with the prior regardless of the observation, therefore compromises the very purpose of inference by making the inferred latent variables meaningless.

Since its early observations \cite{bowman-first-collapse-vae}, posterior collapse has been linked to inference lag \cite{lagging-inference-in-vae}, sub-optimal local minima introduced by decoder nonlinearities \cite{dai-usual-supsect} or coexistence of global optima \cite{yacoby-collapse-can-be-global-minima}, while exact and near posterior collapse has been characterized in terms of latent non-identifiability \cite{wang-latent-non-identifiabilty-collapse, lipschitz-decoder-vae}. These analyses have motivated various strategies to mitigate it including  \cite{bowman-first-collapse-vae, cyclical-kl-annealing, control-vae, beta-vae-controller, lipschitz-decoder-vae, avoiding-collapse-skip-connections}. Here we focus on the reconstruction-regularization trade-off, controlled in $\beta$-VAEs \cite{higgins-beta-vae, burgess-beta-vae}  through $\beta$ in the negative $\beta$-ELBO
\begin{equation*}
    \begin{aligned}
        \mathcal L_\beta
        = 
        \mathcal{L}_{\text{Rec.}}
        +
        \beta\mathcal{L}_{\text{Reg.}},
    \end{aligned}
\end{equation*}
where $\mathcal{L}_{\text{Rec.}}$ is the expected negative log-likelihood under the variational posterior and $\mathcal{L}_{\text{Reg.}}$ is the KL divergence from the variational posterior to the prior, both averaged over the data and with $\beta=1$ recovering the standard VAE objective. 

The KL regularizer penalizes both latent-observation mutual information and the mismatch between the aggregated posterior and the prior \cite{alemi-fixing-broken-elbo, surgery-elbo, chen-isolating-source-of-disen, achille-and-saotto}. From a variational perspective, $\beta$ acts as a temperature governing the optimal unrestricted posterior for a fixed generative model \cite{taming-vaes, camuto-towards-better-und-vaes}. Although these perspectives provide insights into the influence of regularization on latent representations, they do not directly identify the critical regularization strength at which collapse becomes locally optimal in jointly trained VAEs.

Critical regularization thresholds have been characterized primarily in linear Gaussian VAEs. Establishing the link with probabilistic PCA \cite{tipping-and-bishop-ppca}, \citet{lucas-dontblameelbo} highlighted the role of the data spectrum and decoder noise in posterior collapse. These results were extended to broader linear Gaussian models either with arbitrary $\beta$ \cite{linear-posterior-wang}, or to conditional and hierarchical one \cite{dang-conditional-hierachical-beta-vae}. Critical thresholds have also been studied through learning dynamics and high-dimensional asymptotics \cite{ichikawa-high-dimensional-collapse, ichikawa-training-dynamics-linear-gaussian-vae}. 

Taylor expansions with respect to latent variables have been used to construct tractable approximations of the VAE objective, revealing implicit decoder regularization \citep{kumar-poole-approx-elbo} and oversmoothing-induced collapse \citep{takida-oversmoothing}. Following this approach, \citet{sicks-glm-vae} derived analytical pruning conditions for exponential dispersion likelihoods with Gaussian latents. However, the approximation error limits the extent to which these conditions characterize the original objective. In contrast, direct second-order analyses around collapsed configurations have yielded local stability criteria for nonlinear Gaussian VAEs through functional perturbations \citep{li-collapse-phase-transition} and for Dirichlet $\beta$-VAEs with affine Gaussian decoders through parameter perturbations \citep{dirichlet-beta-vae}. Despite their local nature, such criteria have demonstrated predictive power under standard training conditions. A unified characterization of these thresholds across different latent distributions and likelihoods is still lacking.

This restriction contrasts with the diversity of probabilistic models used in practice, where the choice of latent distribution and likelihood is often dictated by the structure of the data and the desired properties of the representation. Yet applications use Dirichlet latents for compositional representations \citep{joo-dirichlet-vae, srivastava-topic-modelling-vae, mantripragada-hyperspectral-dirihchlet-latent-vae, beta-vae-controller}, Poisson and negative binomial latents for discrete neural representations \citep{poisson-vae, nb-vae}, and count likelihoods for single-cell transcriptomics \citep{svensson-ldvae-scrna, transcriptomic-nb-vae}. Alternative divergences have also been used in place of KL, in generalized variational inference \citep{kl-replaced-general-inference} and VAEs \citep{kl-replaced-by-jensen, kl-replaced-by-cauchy}. 

Critical values of $\beta$ need not generalize across latent-likelihood pairs, especially since \citet{dirichlet-beta-vae} highlighted their dependence on the latent distribution. We therefore aim to generalize this local stability analysis and assess its practical relevance. Our contributions are threefold:
\begin{itemize}
    \item Under appropriate regularity assumptions, we characterize jointly stationary collapsed configurations and derive a critical regularization threshold $\beta_c$ separating saddle-point and local-minimum regimes for a broad class of latent distributions and likelihoods with affine decoders. The resulting spectral expression separates the contributions of the latent distribution, the data, and the likelihood.
    \item We extend this analysis to regular $f$-divergences with $f''(1)>0$, showing that replacing the KL regularizer rescales the critical threshold by a factor $1/f''(1)$ without preventing the local stabilization of collapse at sufficiently large $\beta$.
    \item We assess the predictive power of $\beta_c$ across different latent distributions, likelihoods, and regularizers. Through experiments, we investigate its predictive power beyond the theoretical assumptions, its limitations, and its practical relevance for guiding the choice of $\beta$ before training.
\end{itemize}

%% file: sections/theory.tex
\section{Problem Formulation}
\label{sec:problem-formulation}


\subsection{Generalized VAE Objective}

Let $Y\sim P_Y$ denote an observation in $\mathbb R^d$ and let $p$ be a fixed latent prior on $\mathbb R^K$ with mean $m_0$ and finite covariance $\Sigma_Z \succeq 0$. All latent densities are taken with respect to a common dominating measure $\mu$, and we write $dz$ for $d\mu(z)$. We consider a likelihood $p_\theta(y\mid z)$ parameterized by a decoder $\theta$ and a variational posterior $q_\phi(z\mid y)$ parameterized by an encoder $\phi$. For $\beta>0$, we study the population objective
\begin{equation}
\label{eq:generalized-vae-objective}
\begin{aligned}
\mathcal L_\beta(\theta,\phi)
=\mathbb E_{P_Y}\bigl[
&-\mathbb E_{q_\phi(z\mid Y)}
\log p_\theta(Y\mid Z)\\
&+\beta\mathcal D
\bigl(q_\phi(\cdot\mid Y), \; p \bigr)
\bigr],
\end{aligned}
\end{equation}
where $\mathcal D$ is a nonnegative regularizer satisfying $\mathcal D(q,p)=0$ whenever $q=p$. We assume that the parameter spaces are open and that $q_\phi(\cdot\mid Y)\ll p$, $P_Y$-a.s. We restrict the stationarity analysis to configurations at which both terms of \cref{eq:generalized-vae-objective} are finite and differentiable. When $\mathcal D=D_{\mathrm{KL}}$ and $\beta=1$, Eq.~\eqref{eq:generalized-vae-objective} is the negative evidence lower bound (ELBO). Replacing the KL regularizer does not generally preserve the lower bound interpretation of the ELBO.

Our goal is to characterize stationary posterior collapse and derive its local stability threshold for general latent families, likelihoods, and smooth regularizers.


\subsection{Posterior Collapse Regime}
\label{subsec:collapse-regime}

Since the collapse of VAEs is multifaceted in terms of its causes, architecture, and training dynamics, several definitions coexist \cite{dai-usual-supsect, lipschitz-decoder-vae}. In this work, we focus on the ubiquitous phenomenon of posterior collapse, where the variational posterior matches the prior, as defined below. 
\begin{definition}[Posterior collapse]
The encoder is collapsed if $q_\phi(\cdot\mid Y)=p$ for $P_Y$-almost every $Y$.
\end{definition}

By itself, posterior collapse does not imply stationarity of the objective with respect to the encoder and decoder parameters. Previous works have established the existence of collapsed stationary points and, in specific settings, their stability under sufficiently strong KL regularization \cite{dai-usual-supsect, lucas-dontblameelbo, linear-posterior-wang, ichikawa-training-dynamics-linear-gaussian-vae}. Motivated by these results and by the simplification of the Taylor expansion first-order term, we perform the Taylor expansion around points that are both collapsed and jointly stationary and denote $\mathcal{J}$ their set. 
\begin{definition}[Jointly stationary and collapsed point set]
\label{def:jointly-stationary-collapse}
For $\beta>0$, let
\begin{equation}
    \label{eq:jointly-stationary-collapse}
        \mathcal J
        :=
        \bigl\{(\phi,\theta) \;|\; 
        q_\phi(\cdot\mid Y)=p \; P_Y\text{-a.s.}, 
        \nabla_{(\phi, \theta)} \mathcal L_\beta=0
        \bigr\}.
\end{equation}
\end{definition}
Note that at posterior collapse, the regularizer attains its global minimum and its gradient vanishes. Hence, $\mathcal J$ is independent of $\beta>0$, although the local geometry of $\mathcal L_\beta$ around its elements may depend on $\beta$.


\section{Theoretical Analysis}
\label{sec:theoretical-analysis}
Rather than optimizing a surrogate objective obtained through a latent-space Taylor expansion, as in \cite{sicks-glm-vae}, we expand the original objective with respect to the decoder parameters and the variational distribution parameters around jointly stationary collapsed configurations, allowing asymptotic control of the remainder near jointly stationary collapsed points. We thereby generalize the approach of \cite{dirichlet-beta-vae} beyond the Dirichlet-Gaussian setting, establishing a characterization of these points from which we derive the quadratic form governing the local curvature around them. Despite the locality of the theory, we demonstrate its practical relevance in \cref{sec:experiments}.

Throughout this section, we consider an affine decoder $r_\theta(z) = Wz + b$, with unconstrained parameters $\theta=(W,b)$. The likelihood depends on $\theta$ only through $r_\theta \in \mathbb{R}^d$ with other likelihood parameters fixed. We write $\ell_Y(r)$ for the corresponding negative log-likelihood and define the mean likelihood loss $F(r):= \mathbb E_Y[\ell_Y(r)]$.

\subsection{Characterization of Collapsed Equilibria}
\label{subsec:collapse-characterization}
We first characterize the collapsed parameters manifold induced by the collapsed and stationarity conditions. 

\begin{theorem}[Stationary collapsed equilibria]
\label{thm:collapsed-equilibria}
Assume that $F$ is finite and strictly convex, attains its minimum at $r_0$, and that the order of integration in the reconstruction term at collapse can be exchanged, allowing the value $+\infty$. Then, at configurations where both objective terms are finite and differentiable,
\begin{equation}
        (\phi, \theta) \in \mathcal{J} 
        \iff 
        \begin{cases}
            q_\phi(\cdot | Y) = p \; P_Y\text{-a.s.} \\
            W \Sigma_Z W^T = 0 \\
            W m_0 + b = r_0 
        \end{cases}
\end{equation}
\end{theorem}%
\begin{proof}[Proof sketch.]
    $(\Rightarrow)$ %
    At posterior collapse, $q_{\phi_0}=p$, hence the regularization term and its differential vanish. Exchanging the order of integration, we obtain
    $
    \mathcal L_\beta(\theta,\phi_0)
    =
    \mathbb E_{Z\sim p}[F(WZ+b)]
    $
    and
    $
    \nabla_\theta\mathcal L_\beta(\theta,\phi_0)
    =
    \nabla_\theta\mathbb E_{Z\sim p}[F(WZ+b)]
    $.
    Since $F$ is strictly convex and the decoder is affine, the objective is convex in $\theta$ (possibly taking the value $+\infty$). Decoder stationarity therefore implies global optimality with respect to the decoder parameters $(W,b)$. Moreover,
    $
    \mathbb E_{Z\sim p}[F(WZ+b)]\geq F(r_0)
    $,
    with equality attained at $(W,b)=(0,r_0)$. By uniqueness of the minimizer of $F$, global optimality implies $WZ+b=r_0$, $p$-a.s. Finally, taking the mean and covariance of $WZ+b$ yields 
    \begin{equation*}
    Wm_0+b=r_0,\qquad W\Sigma_ZW^\top=0.
    \end{equation*}
    $(\Leftarrow)$ %
    Conversely, the conditions on the RHS imply that $WZ+b=r_0$ $p$-a.s. Therefore, the decoder achieves the global minimum for the collapsed encoder and is stationary in $\theta$. By absolute continuity, the reconstruction term is independent of $\phi$. As the regularization is minimized at $q_\phi=p$, we obtain stationarity in $\phi$.
\end{proof} 
Interestingly, \cref{thm:collapsed-equilibria} shows that the decoder is constant on the prior support, making the likelihood independent of the latent variable $Z$. Our set $\mathcal{J}$ thus constitutes a particular case of latent variable non-identifiability in the sense of \cite{wang-latent-non-identifiabilty-collapse}, implying that the exact posterior collapses as well for observations with finite, positive marginal likelihood.

\subsection{General Local Stability and Critical Thresholds}
\label{subsec:local-stability}

Now that the stationary collapsed points are characterized, we can investigate their local stability as a function of $\beta$ through a second-order Taylor expansion. 

Since our analysis considers free perturbations of the variational distribution parameters rather than the encoder weights, we write $
q_\phi(\cdot\mid Y)=q_{a_\phi(Y)}
$, where $a_\phi(Y)$ denotes the encoder output. We consider a collapsed
configuration with $a_\phi(Y)=a_0$, $P_Y$-a.s., and $q_{a_0}=p$. For what follows, it is also useful to introduce $J_m$, the Jacobian of the variational mean $m(a):=\mathbb E_{q_a}[Z]$ at $a_0$, and define the Hessians
\begin{equation*}
        H_F 
        := 
        \nabla_r^2 F(r_0), \quad
        H_{\mathrm{KL}} 
        :=
        \left.
            \nabla_a^2 D_{\mathrm{KL}}(q_a \, \| \, p)
        \right|_{a=a_0}.
\end{equation*}

\begin{theorem}[General critical threshold]
\label{thm:general-critical-beta}
Let $\mathcal D=D_{\mathrm{KL}}$. In addition to the assumptions
of \cref{thm:collapsed-equilibria}, assume that $a_0$ is an interior
point of the variational parameter space, $q_{a_0}=p$, and
$q_a\ll p$ near $a_0$.
Assume $\mathcal C^2$ regularity of the variational density,
KL divergence and negative log-likelihood, a common local
dominating envelope with a finite exponential moment for
the variational density and its first two parameter derivatives,
and at most exponential growth of the negative log-likelihood
Hessian with an integrable prefactor.
Assume further that $\ell_Y(r_0)\in L^1(P_Y)$,
$\nabla_r\ell_Y(r_0)\in L^2(P_Y)$,
$H_F\succ0$ and $H_{\mathrm{KL}}\succ0$.
The precise regularity conditions, denoted from (H1) to (H4) are stated in
\cref{app:general-critical-beta}.

Define the critical regularization threshold
\begin{equation}
    \label{eq:critical-beta}
    \beta_c :=
    \lambda_{\max}(M_Z)\lambda_{\max}(M_Y),
\end{equation}
where
\begin{equation*}
    \begin{aligned}
        M_Z &:=
        H_{\mathrm{KL}}^{-1/2}
        J_m^\top\Sigma_Z^\dagger J_m
        H_{\mathrm{KL}}^{-1/2},\\
        M_Y &:=
        H_F^{-1/2}
        \mathbb E_Y[
            \nabla_r\ell_Y(r_0)
            \nabla_r\ell_Y(r_0)^\top
        ]H_F^{-1/2},
    \end{aligned}
\end{equation*}
with $\dagger$ denoting the pseudoinverse. 

Then, for $\beta>0$, with respect to free variational parameter perturbations in the $L^\infty(P_Y)$ topology and affine decoder parameter perturbations, each point in $\mathcal J$ with $a_\phi(Y)=a_0$ $P_Y$-a.s. satisfies the following:
\begin{enumerate}
    \item If $\beta<\beta_c$, collapse is a saddle point.
    \item If $\beta>\beta_c$, collapse is a local minimum.
    \item If $\beta=\beta_c$, the second-order analysis
    is inconclusive in general.
\end{enumerate}
\end{theorem}
Note that the choice of the $L^\infty(P_Y)$ topology is motivated by practical training settings, where variational parameter perturbations are bounded on finite datasets.

\begin{proof}[Proof sketch.]
\textbf{Second-order Taylor expansion and quadratic form.}
Let $(\phi_0,\theta_0)\in\mathcal J$ with collapsed variational
parameter $a_0$. Consider the perturbations
$a_t(Y)=a_0+t\eta(Y)$ and $r_t(Z)=r_0+t(AZ+u)$,
with $\eta\in L^\infty(P_Y)$.
Denote by $L(t)$ the objective along this perturbation.
Under hypothesis (H1) to (H4), we establish that $L$ is $\mathcal C^2$
near $0$ and that $L'(0)=0$. Hence,
\begin{equation*}
    L(t)=L(0)+\frac{t^2}{2}\mathcal Q_\beta(\eta,A,u)
    +R_\beta(t),
\end{equation*}
where $R_\beta(t)=o(t^2)$ for any fixed direction and
\begin{equation}
    \label{eq:quadratic-decomposition}
    \mathcal Q_\beta(\eta,A,u)
    =
    \mathcal Q^{\mathrm{rec}}(\eta,A,u)
    +
    \beta\mathcal Q^{\mathrm{KL}}(\eta),
\end{equation}
with
\begin{equation*}
    \begin{aligned}
        \mathcal Q^{\mathrm{rec}}(\eta,A,u)
        &=
        \mathbb E_{Z\sim p}[(AZ+u)^\top H_F(AZ+u)]\\
        &\quad+
        2\mathbb E_Y[\nabla_r\ell_Y(r_0)^\top AJ_m\eta(Y)],
    \end{aligned}
\end{equation*}
and $\mathcal Q^{\mathrm{KL}}(\eta)
=\mathbb E_Y[\eta^\top H_{\mathrm{KL}}\eta]$.

\textbf{Reduction of the quadratic form.}
For fixed $\eta$, minimizing over $u$ gives $u^\star=-Am_0$.
Since $\operatorname{Im}(J_m)\subseteq\operatorname{Im}(\Sigma_Z)$
by absolute continuity, completing the square in $A$ yields
\begin{equation*}
    \begin{aligned}
        \mathcal Q_\beta^\star(\eta)
        &:=
        \min_{A,u}\mathcal Q_\beta(\eta,A,u)\\
        &=
        \beta\mathcal Q^{\mathrm{KL}}(\eta)
        -
        \|B_\eta(\Sigma_Z^\dagger)^{1/2}\|_F^2,
    \end{aligned}
\end{equation*}
where $B_\eta:=\mathbb E_Y[h(Y)(J_m\eta(Y))^\top]$
and $h(Y):=H_F^{-1/2}\nabla_r\ell_Y(r_0)$.

\textbf{Saddle point when $\beta<\beta_c$.}
The reduced quadratic form admits a negative direction if
and only if $\beta<\beta_c$, where
\begin{equation*}
    \beta_c
    =
    \sup_{\substack{\eta\in L^\infty(P_Y)\\\eta\neq0}}
    \frac{\|B_\eta(\Sigma_Z^\dagger)^{1/2}\|_F^2}
         {\mathcal Q^{\mathrm{KL}}(\eta)}.
\end{equation*}
Spectral bounds and the Cauchy--Schwarz inequality give
$\beta_c\leq\lambda_{\max}(M_Z)\lambda_{\max}(M_Y)$,
with equality obtained using truncations of
$\eta^\star(Y)=H_{\mathrm{KL}}^{-1/2}e_Ze_Y^\top h(Y)$,
where $e_Z$ and $e_Y$ are leading unit eigenvectors
of $M_Z$ and $M_Y$. Since pure bias perturbations
have positive curvature, collapse is a saddle point.

\textbf{Local minimum when $\beta>\beta_c$.}
By definition of $\beta_c$,
$\|B_\eta(\Sigma_Z^\dagger)^{1/2}\|_F^2
\leq\beta_c\mathcal Q^{\mathrm{KL}}(\eta)$.
Using the Cauchy--Schwarz inequality and $2xy\leq x^2+y^2$,
we establish coercivity after removing the flat decoder
directions associated with $\ker(\Sigma_Z)$:
\begin{equation*}
    \mathcal Q_\beta(\eta,A,u)
    \geq
    c_\beta(\|\eta\|_{L^2}^2+\|A\|_F^2+\|u\|^2)
\end{equation*}
for some $c_\beta>0$.
Under hypothesis (H1) to (H4), we establish that
$R_\beta(t)=o(t^2(\|\eta\|_{L^2}^2+\|A\|_F^2+\|u\|^2))$
as $|t|(\|\eta\|_{L^\infty}+\|A\|_F+\|u\|)\to0$,
uniformly in the perturbation direction.
Together with coercivity and the projection preserving the
decoder output, this establishes local minimality.
Full details are in \cref{app:general-critical-beta}.
\end{proof}
\cref{eq:critical-beta} separates the contribution of the latent distribution, through $M_Z$, from that of the data distribution and likelihood, through $M_Y$. This factorization allows us to derive explicit thresholds for various latent-likelihood pairs without repeating the local stability analysis.

\subsection{Explicit Thresholds and Existing VAE Families}
\label{subsec:explicit-thresholds}
The generality of the assumptions of \cref{thm:general-critical-beta} makes it possible to consider many prior-likelihood distributions commonly used in VAEs \cite{poisson-vae, nb-vae, svensson-ldvae-scrna, dirichlet-beta-vae}, as established by the following corollary. 

\begin{corollary}[Common VAE families]
    \label[corollary]{cor:vae-couples}
    Assume that $Y\in L^2(P_Y)$ and consider Gaussian likelihoods with fixed positive
    definite covariance and factorized count likelihoods with log-mean parameterization, $Y\in\mathbb N^d$ $P_Y$-a.s.\ and strictly positive observation means, with fixed positive dispersion for the negative binomial.
    Consider Gaussian latent families with freely varying means and fixed or learned positive definite covariance (diagonal or full, in independent coordinates), Dirichlet families in concentration coordinates, and factorized Poisson and negative binomial families in positive mean coordinates, with fixed positive dispersion for the latter. The prior belongs to the corresponding variational family with interior parameters.
    Then, the conclusions of \cref{thm:general-critical-beta} hold for all twelve latent-likelihood pairs within the setting of \cref{thm:collapsed-equilibria}.
\end{corollary}
\begin{proof}[Proof sketch.]
By the classical properties of the considered distributions, the latent families satisfy the smoothness conditions in (H1) with $H_{\mathrm{KL}}\succ0$. Their densities and first and second parameter derivatives admit local dominating envelopes with finite exponential moments, yielding (H2). For the three likelihoods, $\ell_Y$ is smooth, and $F$ is strictly convex with $H_F\succ0$ and admits a unique minimizer given
by $r_0=\mathbb E[Y]$ for Gaussian and $r_0=\log\mathbb E[Y]$ for Poisson and negative binomial. Moreover, $Y\in L^2(P_Y)$ ensures that $\ell_Y(r_0)\in L^1(P_Y)$ and $\nabla_r\ell_Y(r_0)\in L^2(P_Y)$, yielding (H4).

Gaussian and negative binomial likelihoods have Hessians uniformly bounded in $r$ by an integrable function of $Y$, whereas the Poisson Hessian
grows exponentially in $r$, yielding (H3). The exchange of integrals at collapse follows from Tonelli's theorem, after adding a constant if needed to make the integrand nonnegative. Thus, the assumptions of \cref{thm:general-critical-beta} are satisfied in the stated setting. See \cref{app:explicit-factors} for details.
\end{proof}

The spectral factorization of $\beta_c$ allows the latent and likelihood contributions to be computed independently. \Cref{tab:spectral-factors} summarizes them for the distributions considered above. 
\begin{table}[!ht]
    \centering
    \caption{Latent and likelihood contributions to $\beta_c$.}
    \label{tab:spectral-factors}
    \footnotesize
    \setlength{\tabcolsep}{1pt}
    \renewcommand{\arraystretch}{1.8}
    \begin{tabular*}{\columnwidth}{@{\extracolsep{\fill}}lcc@{}}
        \toprule
        Distribution
        & $\lambda_{\max}(M_Z)$
        & $\lambda_{\max}(M_Y)$ \\
        \midrule
        Gaussian
        & $1$
        & $\frac{\lambda_{\max}(\Sigma_Y)}{\sigma^2}$ \\

        Dirichlet
        & $\frac{K\alpha+1}{K\alpha^2\psi_1(\alpha)}$
        & - \\

        Poisson
        & $1$
        & $\lambda_{\max}(\operatorname{diag}(\mathbb E[Y])^{-1}
            \Sigma_Y)$ \\

        Neg. binomial
        & $1$ 
        & $\lambda_{\max}(\operatorname{diag}
            (\mathbb E[Y]+\mathbb E[Y]^2/\kappa)^{-1}\Sigma_Y)$ \\
        \bottomrule
    \end{tabular*}
\end{table}

Here, $\Sigma_Y=\operatorname{Cov}(Y)$, $\sigma^2I$ is the fixed isotropic Gaussian likelihood covariance, $\kappa>0$ is the fixed negative binomial dispersion parameter, $\alpha > 0$ is the symmetric Dirichlet prior concentration, and $\psi_1$ is the trigamma function. The square of $\mathbb E[Y]$ is taken componentwise.

\subsection{Effect of alternative divergences}
Alternative divergences have been considered in VAEs and variational inference. Although they do not generally preserve the ELBO interpretation, alternative regularizers have been proposed to mitigate posterior collapse \cite{kl-replaced-by-cauchy,kl-replaced-by-jensen, kl-replaced-general-inference}. 
In this section, we investigate the effect of this practice when the regularizer is an $f$-divergence in the sense of \cite{f-divergence}. 

\begin{definition}[$f$-divergence]
    Let $f:[0,\infty)\to\mathbb R\cup\{+\infty\}$ be a convex function, $\mathcal{C}^2$ in a neighborhood of $1$ and such that $f(1)=0$ and $f''(1)>0$. Let $q$ and $p$ be two densities of probability on the same space such that $q \ll p$ so that the ratio $q/p$ is well-defined $p$-a.s. An $f$-divergence is 
    \begin{equation*}
        \mathcal{D}_f(q,p) := \int f\left(\frac{dq}{dp}\right)\,dp.
    \end{equation*}
\end{definition}
The next corollary shows that replacing the KL by an $f$-divergence satisfying the stated regularity conditions does not eliminate the local-minimum regime of collapse, but only rescales the critical threshold.

\begin{corollary}[Critical threshold for $f$-divergences]
    \label[corollary]{cor:f-divergence-threshold}
    Under the assumptions of \cref{thm:general-critical-beta}, let $\mathcal D_f$ be an $f$-divergence with $f$ of class $\mathcal C^2$ near $1$ and $f''(1)>0$. Assume further that $\mathcal D_f(q_a,p)$ is $\mathcal C^2$ near $a_0$ and that differentiation under the integral is valid up to second order for both divergences.
    Then, the conclusions of \cref{thm:general-critical-beta} hold for $\mathcal D=\mathcal D_f$ with 
    \begin{equation}
        \beta_c^{(f)}
        =
        \frac{\beta_c^{(\mathrm{KL})}}{f''(1)}.
    \end{equation}
    Here, $\beta_c^{(\mathrm{KL})}$ is the threshold in \cref{eq:critical-beta}.
\end{corollary}
\begin{proof}[Proof sketch.]
At posterior collapse, differentiating the $f$-divergence twice yields $H_{\mathcal D_f}=f''(1)H_{\mathrm{KL}}$ (see \cref{app:f-divergences}). Since the reconstruction term is unchanged, we obtain 
$
    \mathcal Q_\beta^{(f)}
    =
    \mathcal Q_{\beta f''(1)}^{(\mathrm{KL})}.
$
The local smoothness of $\mathcal D_f$ ensures uniform control of the regularization remainder. Applying the arguments of \cref{thm:general-critical-beta} with $\beta$ replaced by $\beta f''(1)$ yields the result.
\end{proof}

\Cref{tab:beta-c-div} summarizes the rescaling factors for several common $f$-divergences whenever the regularity conditions of \cref{cor:f-divergence-threshold} hold. Interestingly, the forward and reverse KL divergences yield identical critical thresholds. 

\begin{table}[tbp!]
    \centering
    \caption{Rescaling factors for common $f$-divergences.}
    \label{tab:beta-c-div}
    \footnotesize
    \setlength{\tabcolsep}{3pt}
    \renewcommand{\arraystretch}{1.7}
    \begin{tabular*}{\columnwidth}{@{\extracolsep{\fill}}lcc@{}}
        \toprule
        Divergence & $f(x)$ & $1/f''(1)$ \\
        \midrule
        Reverse KL
        & $x\log x$
        & $1$ \\

        Forward KL
        & $-\log x$
        & $1$ \\

        General $\chi^n$
        & $x^n-1$
        & $\frac{1}{n(n-1)}$ \\

        Hellinger-$\alpha$
        & $\frac{x^\alpha-1}{\alpha-1}$
        & $\frac{1}{\alpha}$ \\

        Pearson $\chi^2$
        & $(x-1)^2$
        & $\frac{1}{2}$ \\

        Jensen-Shannon
        & $\begin{aligned}
            &\tfrac12 x\log x\\
            &-\tfrac12(x+1)\log\tfrac{x+1}{2}
          \end{aligned}$
        & $4$ \\

        Squared Hellinger
        & $(\sqrt{x}-1)^2$
        & $2$ \\
        \bottomrule
    \end{tabular*}
    \par\smallskip
    $n<0$ or $n>1$, and $\alpha>0$ with $\alpha\neq1$.
\end{table}

%% file: sections/experiments.tex
\section{Experiments}
\label{sec:experiments}

The theory relies on the restricted assumptions that the analysis is local. Therefore, in this section, we assess the predictive power of $\beta_c$ in settings motivated by existing VAE models and their applications. We then investigate the predictive power of the theoretical thresholds obtained with alternative regularizers. 

\textbf{Collapse diagnostics.} To diagnose proximity to jointly stationary collapsed configurations (\cref{thm:collapsed-equilibria}), we measure the final average reverse KL divergence, regardless of the regularizer used during training, and, where available, the deviations of the decoder parameters from their collapsed values, namely $\|W\|_F$ and $\|b-r_0\|_2$, omitting the latter for bias-free decoders. We report the mean and min-max range across seeds.

\subsection{Applications to Existing VAE Models}

\textbf{VAE with latent Poisson.}
We consider the Poisson VAE introduced in \cite{poisson-vae}, a model inspired by the visual perception system that encodes sensory inputs into discrete spike counts. It combines a factorized Poisson latent distribution with a Gaussian likelihood that we use to assess the predictive power of our threshold. 

In this setting, the latent contribution reduces to 
$
    \rho_{\mathrm{latent}}
    =
    1
$, while the likelihood contribution is 
$
    \rho_{\mathrm{likelihood}}
    =
    \lambda_{\max}(\Sigma_Y)/\sigma^2
$, where $\Sigma_Y$ denotes the data covariance matrix and $\sigma^2$ the likelihood variance. Consequently,
\begin{equation}
    \label{eq:poisson-latent-betac}
    \beta_c
    =
    \underbrace{1}_{\text{latent}}
    \times
    \underbrace{\frac{\lambda_{\max}(\Sigma_Y)}{\sigma^2}}_{\text{likelihood}}.
\end{equation}
We reuse the authors' implementation on CIFAR-10, keeping their data preprocessing and training procedure, except for the prior and $\beta$ that are kept fixed during training. Following their reconstruction convention ($\sigma^2=1/2$), we obtain, by computing the empirical covariance of the data and taking the maximum eigenvalue, $\beta_c \simeq 4.27$. Since \cref{eq:poisson-latent-betac} is independent of the prior, we also vary the rates $r \in \{e^{-5},e^{-3},e^{-1},1\}$, spanning different sparsity regimes.  We compare linear and residual MLP encoders while keeping the decoder linear. Each configuration is trained for $200$ epochs, which we empirically find long enough for the training metrics to stabilize, over $5$ seeds, with the random initialization used by \citet{poisson-vae}, which is not specifically designed to be close to collapse. \Cref{tab:li-poisson-2-encoders-archi} compares the two encoder architectures, while \cref{fig:poisson-prior} compares the impact of different prior rates with a linear encoder. For more results, see App.~\ref{app:poisson-vae}. 

\textbf{Results.} Within the grid resolution, the KL divergence drops by several orders of magnitude as $\beta$ reaches $\beta_c$, across prior rates and encoder architectures. The simultaneous decrease in $\|W\|_F$ (\cref{fig:poisson-prior}(b)) corroborates this transition under standard random initialization.

\input{tables/table_encoder}

\input{latex/poisson-li-prior-kl-decoder-prior}

\textbf{VAE with Negative-Binomial likelihood.}
For this experiment, we consider a VAE with Gaussian latent distribution and negative binomial likelihood, developed to learn interpretable representations of single-cell RNA sequencing data \cite{transcriptomic-nb-vae}. Unlike the Poisson VAE experiment, \cref{tab:spectral-factors} predicts that the threshold is dependent of the dispersion $\kappa$ of the likelihood. Therefore, besides testing the threshold $\beta_c$ as in the previous experiment, we are also varying $\kappa\in{0.1,1,10,100}$ to assess its effect on the threshold. 
We fully reuse the authors' online implementation and the PBMC dataset available in their repository. Their architecture is a $10$-dimensional standard Gaussian prior, an MLP encoder with $2$ hidden layers of $128$ neurons and ReLU activations, and an affine decoder followed by an exponential activation, to yield an affine parameterization of the log-mean. We disable biological constraints or additional regularization. However, consistently with our theoretical assumptions, we fix $\kappa$ throughout training rather than learning. Following the original implementation, the encoder is fed $\log(1+y)$ to reduce the dynamic range of gene expression counts, and the likelihood is evaluated on raw counts. To limit computational cost, we retain $1{,}000$ highly variable genes. We consider $\kappa \in \{0.1,1,10,100\}$ and train each configuration, with $\beta \in \{ 0.5, 0.8, 0.9, 0.95, 1.0, 1.05, 1.1, 1.2\} \times \beta_c$ held fixed throughout training, for $400$ epochs over $5$ random seeds. The resulting theoretical thresholds are $\beta_c \simeq 595$, $2039$, $2719$, and $2813$ for $\kappa=0.1$, $1$, $10$, and $100$, respectively.

\textbf{Results.} Looking at \Cref{fig:expimap-comparison}(a), it seems that the threshold does not appear to be predictive of the onset of collapse for all four values of $\kappa$. To investigate this discrepancy, we examined the contribution of each observation to the largest eigenvalue of $M_Y$ influencing the threshold. Recall that $M_Y = V_\kappa^{-1/2}\Sigma_Y V_\kappa^{-1/2}$, with $V_\kappa := \operatorname{diag}\left(\mathbb{E}[Y]+\mathbb{E}[Y]^2/\kappa\right)$, where the square is taken component-wise. Let $v_{\max}$ be a unit eigenvector associated with the largest eigenvalue of $M_Y$. We have
\begin{equation*}
    \beta_c
    = v_{\max}^\top M_Y v_{\max}
    = \frac{1}{N}\sum_{i=1}^{N}
    \underbrace{
    \left(v_{\max}^\top V_\kappa^{-1/2}(y_i-\bar y)\right)^2
    }_{s_i^2}.
\end{equation*}
This decomposition allows us to quantify the relative contribution of each observation to the threshold with
\begin{equation*}
    c_i=\frac{s_i^2}{\sum_{j=1}^{N}s_j^2}.
\end{equation*}
Interestingly, for all values of $\kappa$, the same five observations account for more than $99.75\%$ of the largest eigenvalue. This reveals an extreme concentration of the variance along the associated direction, which may partly explain the limited predictive power of the threshold in this setting. To investigate this hypothesis, we repeat the experiments after removing these five observations ($0.037\%$ of the dataset). Recomputing the theoretical thresholds yields $\beta_c \simeq 46.74$, $76.37$, $230.95$, and $344.31$ for $\kappa=0.1$, $1$, $10$, and $100$, respectively. \Cref{fig:expimap-comparison}(b) reveals a more pronounced transition, although not as sharp as in the Poisson VAE or the Gaussian models. For $\kappa=0.1$, however, the threshold remains poorly predictive. The decoder diagnostics in \cref{fig:expimap-comparison}(c-f), with $r_0=\log\mathbb{E}[Y]$, corroborate the observations made from the KL divergence. Further details are provided in \cref{app:expimap}.

\input{latex/main_expimap_kl_decoder_bias}

\input{tables/NB-VAE-transcriptomic/table_kl_main}

\subsection{Effect of Alternative Divergences}

We investigate the predictive power of the critical thresholds derived when the KL divergence is replaced with other $f$-divergences in Section~\ref{sec:theoretical-analysis}. We compare our baseline, the reverse KL, to the forward KL, the Square Hellinger, Hellinger-$1/4$ and the Jensen-Shannon divergences, whose theoretical rescaling factors are respectively $1$, $1$, $2$, $4$, and $4$. We use Gaussian VAEs to evaluate the reconstruction term analytically. We test a simple model  with an MLP encoder, an affine decoder, a standard Gaussian prior, and a fixed likelihood variance $\sigma^2=1/2$. By computing the largest eigenvalue of the data empirical covariance, we obtain the reference threshold $\beta_c^{(\mathrm{KL})}\simeq 10.23$ and $107.50$ on MNIST and SVHN datasets, respectively. Using \cref{cor:f-divergence-threshold}, we then compute $\beta_c^{(f)}=\beta_c^{(\mathrm{KL})}/f''(1)$. For each divergence, we vary $\beta$ in $\{ 0.8, 0.9, 0.95, 1.0, 1.05, 1.10, 1.2\} \times \beta_c^{(f)}$ and train each configuration for $800$ epochs over $4$ seeds, using standard random initialization. Further experimental details are provided in App.~\ref{app:exp-f-divergences}.

\textbf{Results.} \Cref{fig:div-aligned} shows that the reverse KL $\beta$-threshold remains highly predictive on both datasets, for a model trained with this divergence, consistent with what has been observed for the other models. However, depending on the alternative divergence and the dataset used for training, $\beta_c^{(f)}$ does not mark the onset of collapse. Indeed, while a similar agreement with the theoretical prediction is observed for forward KL and Hellinger-$1/4$ on SVHN, it does not hold consistently on MNIST, where collapsed and non-collapsed solutions seem to be recovered by the model. For squared Hellinger, collapse even occurs at a larger $\beta$ on SVHN, or do not occur at all for the Jensen-Shannon within the considered grid. 

\input{latex/main_div_aligned}

%% file: tables/table_encoder.tex
\begin{table}[htbp!]
  \centering
  \caption{Final KL divergence on CIFAR-10 after 200 epochs for linear and residual MLP encoders. Each cell reports the mean and $[\min,\max]$ across five seeds, with a shared power of ten and mantissas rounded to two decimal places. The decoder is linear and $r=e^{-5}$.}
  \label{tab:li-poisson-2-encoders-archi}
  \small
  \setlength{\tabcolsep}{2pt}
  \renewcommand{\arraystretch}{1.15}
  \begin{tabular*}{\columnwidth}{@{\extracolsep{\fill}}ccc@{}}
    \toprule
    $\beta/\beta_c$ & Linear & Residual MLP \\
    \midrule
    0.80 & $4.87\,[4.85,\,4.88]\times10^{-1}$ & $1.13\,[1.10,\,1.17]\times10^{0}$ \\
    0.90 & $1.28\,[1.24,\,1.31]\times10^{-1}$ & $2.84\,[2.75,\,2.93]\times10^{-1}$ \\
    0.95 & $3.41\,[3.41,\,3.41]\times10^{-2}$ & $9.93\,[7.29,\,11.58]\times10^{-2}$ \\
    1.00 & $2.62\,[2.61,\,2.63]\times10^{-4}$ & $2.64\,[2.64,\,2.65]\times10^{-4}$ \\
    1.10 & $2.11\,[2.10,\,2.12]\times10^{-4}$ & $2.13\,[2.12,\,2.13]\times10^{-4}$ \\
    \bottomrule
  \end{tabular*}
\end{table}

%% file: latex/poisson-li-prior-kl-decoder-prior.tex
\begin{figure}[t!]
    \centering
    \begin{subfigure}[t]{0.49\columnwidth}
        \centering
        \includegraphics[width=\linewidth]{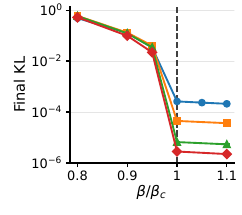}
        \caption{Encoder}
        \label{fig:poisson-prior:a}
    \end{subfigure}\hfill
    \begin{subfigure}[t]{0.49\columnwidth}
        \centering
        \includegraphics[width=\linewidth]{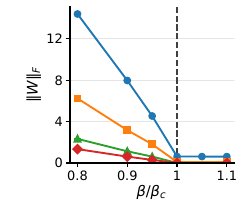}
        \caption{Decoder}
        \label{fig:poisson-prior:b}
    \end{subfigure}

    \includegraphics[width=\columnwidth]{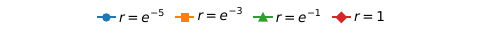}
    \caption{Final KL divergence and decoder Frobenius norm
    $\|W\|_F$ for different Poisson prior rates on CIFAR-10,
    with a linear encoder and decoder. Markers and error bars
    indicate the mean and min-max range over $5$ seeds.
    The dashed line indicates the theoretical critical threshold.}
    \label{fig:poisson-prior}
\end{figure}

%% file: latex/main_expimap_kl_decoder_bias.tex
\begin{figure}[h!]
    \centering
    \begin{subfigure}[h!]{0.49\linewidth}
        \centering
        \includegraphics[width=\linewidth]{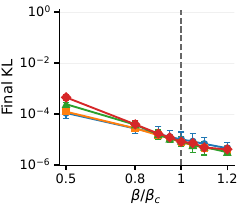}
        \caption{Original dataset}
        \label{fig:expimap-comparison:a}
    \end{subfigure}\hfill
    \begin{subfigure}[h!]{0.49\linewidth}
        \centering
        \includegraphics[width=\linewidth]{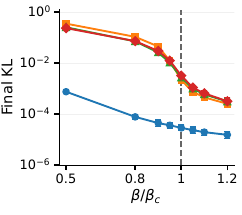}
        \caption{Five cells removed}
        \label{fig:expimap-comparison:b}
    \end{subfigure}

    \begin{subfigure}[h!]{0.49\linewidth}
        \centering
        \includegraphics[width=\linewidth]{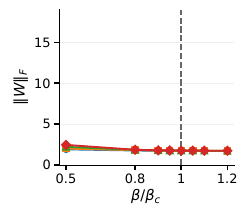}
        \caption{Original dataset}
        \label{fig:expimap-comparison:c}
    \end{subfigure}\hfill
    \begin{subfigure}[h!]{0.49\linewidth}
        \centering
        \includegraphics[width=\linewidth]{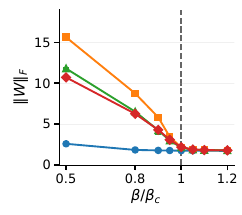}
        \caption{Five cells removed}
        \label{fig:expimap-comparison:d}
    \end{subfigure}

    \begin{subfigure}[h!]{0.49\linewidth}
        \centering
        \includegraphics[width=\linewidth]{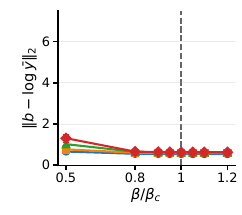}
        \caption{Original dataset}
        \label{fig:expimap-comparison:e}
    \end{subfigure}\hfill
    \begin{subfigure}[h!]{0.49\linewidth}
        \centering
        \includegraphics[width=\linewidth]{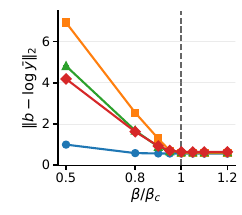}
        \caption{Five cells removed}
        \label{fig:expimap-comparison:f}
    \end{subfigure}

    \includegraphics[width=\linewidth]{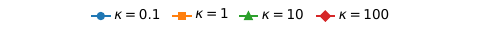}
    \caption{Final KL divergence (a,b), decoder weight norm (c,d),
    and bias deviation $\|b-\log\bar y\|_2$ (e,f)
    on the original and reduced PBMC datasets. Markers and error
    bars indicate the mean and min-max range over five seeds.
    The dashed line marks $\beta/\beta_c=1$, with $\beta_c$
    recomputed for each dataset and inverse dispersion $\kappa$.}
    \label{fig:expimap-comparison}
\end{figure}

%% file: tables/NB-VAE-transcriptomic/table_kl_main.tex
\begin{table}[t!]
  \centering
  \caption{Final KL divergence on the original and reduced PBMC datasets after 400 epochs. Each cell reports the mean and $[\min,\max]$ across five seeds, with a shared power of ten.}
  \label{tab:expimap-kl-main}
  \small
  \setlength{\tabcolsep}{1pt}
  \renewcommand{\arraystretch}{1.1}
  \begin{tabular*}{\columnwidth}{@{\extracolsep{\fill}}cccc@{}}
    \toprule
    $\beta/\beta_c$ & $\kappa$ & Original & Reduced \\
    \midrule
    0.8 & 0.1 & $2.73\,[1.78,\,4.77]\times10^{-5}$ & $7.82\,[6.53,\,9.54]\times10^{-5}$ \\
     & 1 & $2.79\,[2.36,\,3.91]\times10^{-5}$ & $1.07\,[0.98,\,1.15]\times10^{-1}$ \\
     & 10 & $3.86\,[2.91,\,4.97]\times10^{-5}$ & $7.13\,[6.40,\,7.90]\times10^{-2}$ \\
     & 100 & $3.97\,[2.59,\,5.56]\times10^{-5}$ & $7.30\,[6.70,\,8.00]\times10^{-2}$ \\
    \midrule
    0.9 & 0.1 & $1.69\,[1.04,\,3.26]\times10^{-5}$ & $4.47\,[3.34,\,5.86]\times10^{-5}$ \\
     & 1 & $1.50\,[1.30,\,1.89]\times10^{-5}$ & $4.49\,[4.02,\,5.01]\times10^{-2}$ \\
     & 10 & $1.61\,[1.05,\,2.38]\times10^{-5}$ & $2.62\,[1.97,\,2.98]\times10^{-2}$ \\
     & 100 & $1.73\,[1.45,\,2.13]\times10^{-5}$ & $3.00\,[2.73,\,3.21]\times10^{-2}$ \\
    \midrule
    1.0 & 0.1 & $1.02\,[0.62,\,2.02]\times10^{-5}$ & $2.90\,[2.29,\,3.79]\times10^{-5}$ \\
     & 1 & $7.83\,[6.03,\,8.95]\times10^{-6}$ & $2.16\,[1.86,\,2.34]\times10^{-3}$ \\
     & 10 & $8.98\,[5.36,\,13.09]\times10^{-6}$ & $2.73\,[2.30,\,3.06]\times10^{-3}$ \\
     & 100 & $8.23\,[6.58,\,10.40]\times10^{-6}$ & $3.23\,[2.69,\,3.80]\times10^{-3}$ \\
    \midrule
    1.1 & 0.1 & $6.82\,[4.23,\,12.36]\times10^{-6}$ & $1.97\,[1.46,\,2.50]\times10^{-5}$ \\
     & 1 & $4.82\,[3.95,\,5.43]\times10^{-6}$ & $4.56\,[3.60,\,5.70]\times10^{-4}$ \\
     & 10 & $5.17\,[2.53,\,8.10]\times10^{-6}$ & $5.94\,[5.16,\,7.12]\times10^{-4}$ \\
     & 100 & $4.92\,[4.03,\,6.62]\times10^{-6}$ & $6.55\,[5.47,\,8.25]\times10^{-4}$ \\
    \bottomrule
  \end{tabular*}
\end{table}

%% file: latex/main_div_aligned.tex
\begin{figure}[htbp!]
    \centering
    \begin{subfigure}[t]{0.49\linewidth}
        \centering
        \includegraphics[width=\linewidth]{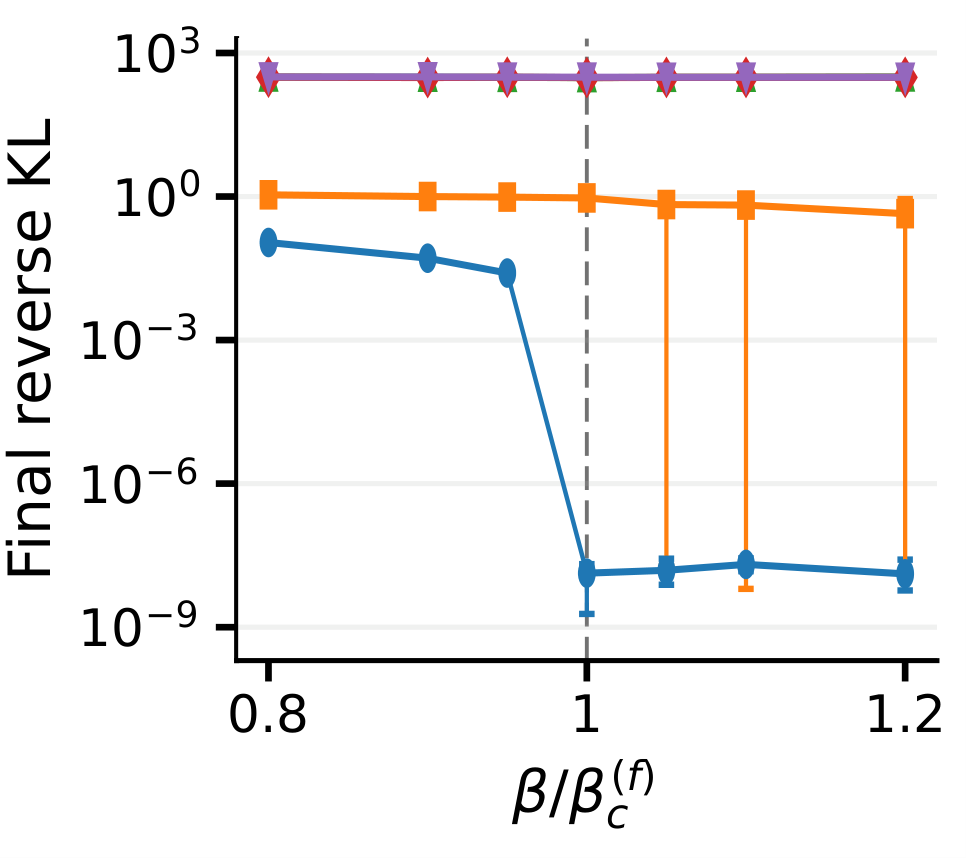}
        \caption{MNIST}
        \label{fig:div-aligned:a}
    \end{subfigure}\hfill
    \begin{subfigure}[t]{0.49\linewidth}
        \centering
        \includegraphics[width=\linewidth]{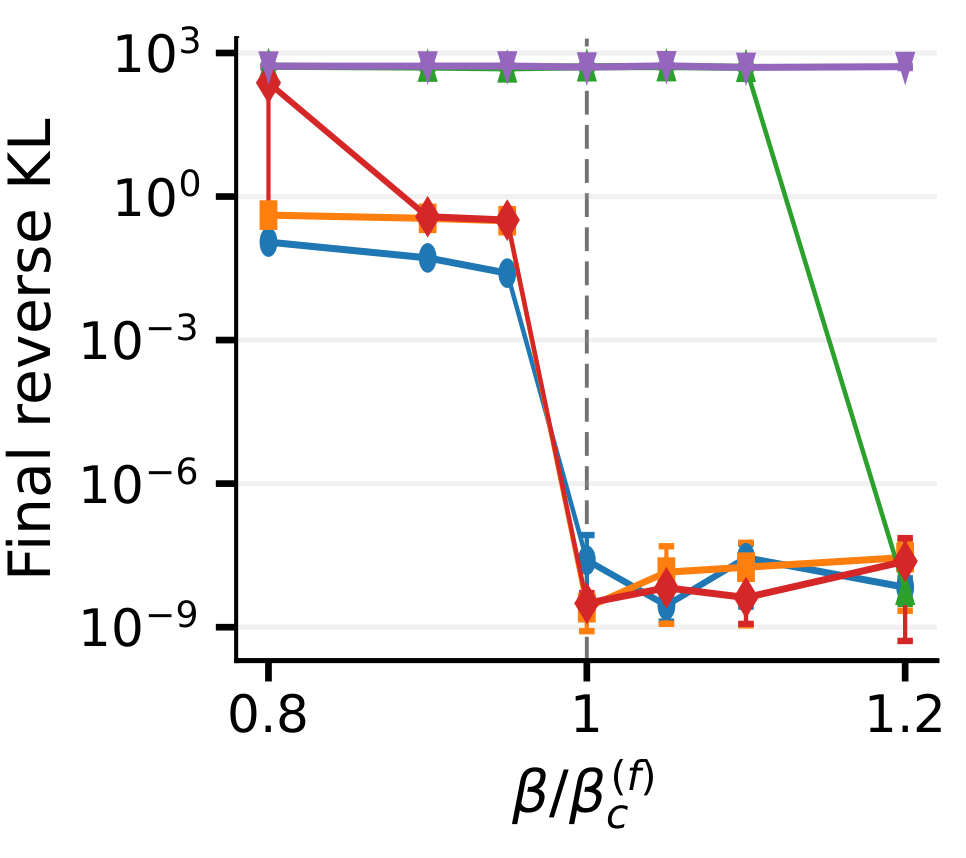}
        \caption{SVHN}
        \label{fig:div-aligned:b}
    \end{subfigure}
    \par\vspace{1pt}
    \includegraphics[width=\linewidth]{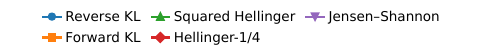}
    \caption{Final reverse KL divergence as a function of $\beta/\beta_c^{(f)}$ for models trained with alternative $f$-divergences. Markers and error bars report the mean and min-max range over four seeds. The dashed line indicates the theoretical threshold.}
    \label{fig:div-aligned}
\end{figure}

%% file: sections/discussion_ccl.tex
\section{Discussion and Limitations}

\textbf{Predictive power and practical use of $\beta_c$.}
The dependence of $\beta_c$ on the latent distribution, likelihood, and data distribution suggests that $\beta$ should be chosen accordingly to these three components. Despite the local nature of our analysis, it remains predictive for several VAE models with affine decoders and standard random initialization. However, since the analysis doesn't include training dynamics or nonlinear decoders, $\beta_c$ should be viewed as an indicator of collapse risk rather than a guarantee of its onset.

\textbf{Sensitivity to the data distribution.}
Our scRNA-seq experiments \cref{sec:experiments} show that a few observations can dominate the spectral direction determining $\beta_c$, limiting its predictive power. While removing these observations improves the agreement with the theoretical threshold in several settings, it does not systematically resolve the discrepancy and may discard meaningful information. The spectral formulation of $\beta_c$ allows such situations to be identified before training, suggesting that the threshold should be considered alongside the individual contributions to its leading eigenvalue.

\textbf{Alternative regularizers.}
Replacing the KL divergence with a sufficiently regular $f$-divergence rescales $\beta_c$ without eliminating the local-minimum regime of collapse. However, our experiments show that this rescaling does not necessarily predict the empirical onset of collapse. While alternative divergences may mitigate collapse in practice, consistent with previous empirical findings \cite{kl-replaced-by-jensen}, they do not prevent collapse from becoming locally optimal under sufficiently strong regularization.

\section{Conclusion}
In this work, we establish a general critical threshold $\beta_c$ governing the local stability of posterior collapse in VAEs with affine decoders. Its expression separates the contributions of the latent distribution, likelihood, and data distribution. We further show that replacing the KL divergence with a sufficiently regular $f$-divergence rescales this threshold without suppressing the local-minimum regime. Our experiments show that $\beta_c$ can predict the onset of collapse under standard training conditions, but also reveal limitations arising from spectrally dominant observations and alternative regularizers. Overall, $\beta_c$ provides a reference scale that can be computed before training to guide the choice of $\beta$ and assess the risk of collapse. Extending the analysis to nonlinear decoders or accounting for training dynamics remain open directions for future work.

%% file: appendices/more_experiments.tex
\section{Applications to Existing VAE Models}

\subsection{Poisson VAE}
\label{app:poisson-vae}

\paragraph{Probabilistic model.}
Following \citet{poisson-vae}, we consider a factorized Poisson prior and a variational posterior with residual rate parameterization:
\begin{align}
    p_{\boldsymbol r}(z)
    =
    \prod_{k=1}^{K}\operatorname{Pois}(z_k;r_k),
    \qquad
    q_{\phi}(z\mid y)
    =
    \prod_{k=1}^{K}
    \operatorname{Pois}
    \left(z_k;r_k\exp(h_{\phi,k}(y))\right),
\end{align}
where $\boldsymbol r\in\mathbb R_{>0}^{K}$ denotes the fixed prior rates and $h_\phi$ the encoder output. The likelihood is Gaussian with a linear decoder,
\begin{equation}
    p_W(y\mid z)
    =
    \mathcal N(y;Wz,\sigma^2 I).
\end{equation}

Writing $\boldsymbol\lambda_\phi(y)=\boldsymbol r\odot\exp(h_\phi(y))$, both the reconstruction and regularization terms admit analytical expressions. Up to an additive constant, the reconstruction term is
\begin{align}
    \mathcal L_{\mathrm{rec}}(y)
    =
    \frac{1}{2\sigma^2}
    \Bigg(
    \left\|y-W\boldsymbol\lambda_\phi(y)\right\|_2^2
    +
    \sum_{k=1}^{K}
    \lambda_{\phi,k}(y)\|W_{:,k}\|_2^2
    \Bigg),
\end{align}
while the regularization term is
\begin{equation}
    \mathcal L_{\mathrm{KL}}(y)
    =
    \sum_{k=1}^{K}
    r_k
    \left[
    1+e^{h_{\phi,k}(y)}
    \left(h_{\phi,k}(y)-1\right)
    \right].
\end{equation}
In the original implementation, the factor $1/(2\sigma^2)$ in the reconstruction term is omitted, therefore, this implicitly corresponds to a Gaussian likelihood with a fixed variance $\sigma^2=1/2$.

\paragraph{Specialization of the critical threshold.}
We detail the two contributions to the spectral expression of $\beta_c$ in \cref{thm:general-critical-beta}.

\textit{Latent contribution.}
Let $\boldsymbol\eta=\log\boldsymbol r$ denote the natural parameter of the Poisson prior. Its covariance matrix, Fisher information matrix, and Jacobian of the latent mean with respect to the natural parameter coincide:
\begin{equation}
    \operatorname{Cov}_{p}(Z)
    =
    \mathcal I(\boldsymbol\eta)
    =
    \frac{\partial\mathbb E_p[Z]}
    {\partial\boldsymbol\eta}
    =
    \operatorname{diag}(\boldsymbol r).
\end{equation}
Substituting these quantities into the latent spectral contribution yields
$
    \rho_{\mathrm{latent}}=1.
$ 
Note that it is independent of the prior rates therefore $\beta_c$ shouldn't vary when the prior rate does.

\textit{Likelihood contribution.}
For a Gaussian likelihood with fixed isotropic covariance, the score with respect to the likelihood mean $a$, evaluated at the stationary constant prediction $a_c=\mathbb E[Y]$, is
\begin{equation}
    s(Y)
    =
    \left.
    \nabla_a\log p(Y\mid a)
    \right|_{a=a_c}
    =
    \frac{Y-\mathbb E[Y]}{\sigma^2}.
\end{equation}
The corresponding score covariance and expected negative log-likelihood Hessian are
\begin{equation}
    S=\frac{\Sigma_Y}{\sigma^4},
    \qquad
    H=\frac{1}{\sigma^2}I.
\end{equation}
Consequently,
\begin{equation}
    \rho_{\mathrm{likelihood}}
    =
    \lambda_{\max}
    \left(H^{-1/2}SH^{-1/2}\right)
    =
    \frac{\lambda_{\max}(\Sigma_Y)}{\sigma^2}.
\end{equation}

Combining the contributions, we find
\begin{equation}
    \beta_c
    =
    \frac{\lambda_{\max}(\Sigma_Y)}{\sigma^2}.
\end{equation}
We estimate the data covariance using the training observations,
\begin{equation}
    \widehat\Sigma_Y
    =
    \frac{1}{N}
    \sum_{i=1}^{N}
    (y_i-\bar y)(y_i-\bar y)^\top.
\end{equation}
For CIFAR $16 \times 16$, we obtain
$\lambda_{\max}(\widehat\Sigma_Y)\simeq 2.135612$, resulting in the predicted threshold $\beta_c\simeq 4.271223$.

\paragraph{Experimental protocol.}
We use the $16 \times 16$ dataset provided by the repository of \citet{poisson-vae} with their pre-training, consisting of preprocessed $16\times16$ image patches. The training set contains $200{,}000$ observations of dimension $D=256$.

We consider their two encoder architectures: a linear encoder and a residual MLP encoder. The latter consists of a residual dense block with an expansion factor of 16, followed by a linear projection to the latent space. Both architectures use linear decoder without any bias and a latent dimension of $K=512$.

We investigate the influence of prior sparsity by considering homogeneous Poisson rates $r_k=r$ for all $k$, with
\begin{equation}
    \log r\in\{-5,-3,-1,0\}.
\end{equation}
The reference rate $r=e^{-5}$ is chosen to match the order of magnitude of the prior initialization, in the range $[e^{-6} \; ; \; e^{-4}]$, used in the original linear Poisson VAE.

The influence of the encoder architecture is tested separately while keeping the prior rate fixed at $r=e^{-5}$.
\begin{table}[!htbp]
    \centering
    \caption{Training hyperparameters for the Poisson VAE experiments. Adapted from \citet{poisson-vae}.}
    \label{tab:poisson-vae-hyperparameters}
    \small
    \begin{tabular*}{\columnwidth}{@{\extracolsep{\fill}}lclc@{}}
    \toprule
    Hyperparameter & Value & Hyperparameter & Value \\
    \midrule
    Latent dimension & 512 & Number of epochs & 200 \\
    Likelihood variance & $1/2$ & Initialization scale & 0.05 \\
    Optimizer & AdaMax & Number of seeds & 5 \\
    Learning rate & $5\times10^{-3}$ & $\beta$-annealing & None \\
    Learning rate scheduler & Cosine & Additional regularization & None \\
    Learning rate warmup & $1\%$ & Reconstruction estimator & Analytical \\
    Batch size & 1000 &  &  \\
    \bottomrule
    \end{tabular*}
\end{table}
For each configuration, $\beta$ is fixed, with $\beta/\beta_c\in\{0.8,0.9,0.95,1,1.1\}$. For the linear encoder at $r=e^{-5}$, we also test $1.05$ and $1.2$. We report the KL divergence averaged over the training observations during the last epoch and the Frobenius norm of the final decoder weights $\|W\|_F$. We aggregate each metric using the mean and min-max range across five seeds.

\paragraph{Implementation details and scope of the theoretical prediction.}
We reuse the code of \citet{poisson-vae} at \url{https://github.com/hadivafaii/PoissonVAE}, fixing the prior rates and recording training metrics. At $q_\phi=p$,
\begin{equation*}
    \left.\nabla_W\mathcal L_{\mathrm{rec}}\right|_{W=0}
    =-\frac{1}{\sigma^2}\mathbb E_Y[Y]\mathbb E_p[Z]^\top.
\end{equation*}
Since $\mathbb E_p[Z]=\boldsymbol r\neq0$, joint stationarity at $W=0$ requires centered data for the bias-free decoder. The empirical mean is approximately, but not exactly, zero.

\paragraph{Supplementary results.}
\Cref{tab:li-poisson-prior} reports the KL divergence for all tested prior rates with the linear encoder. 
\input{tables/table_prior}

\subsection{Negative-Binomial VAE}
\label{app:expimap}

\paragraph{Probabilistic model.}
Following \citet{transcriptomic-nb-vae}, we consider a standard Gaussian prior and a diagonal Gaussian variational posterior,
\begin{equation}
    p(z)=\mathcal{N}(z;0,I_K),
    \qquad
    q_\phi(z\mid y)
    =
    \mathcal{N}\left(
        z;m_\phi(y),\operatorname{diag}(v_\phi(y))
    \right).
\end{equation}
Using the exponential decoder activation available in the original  implementation, we obtain a factorized negative binomial likelihood,
\begin{equation}
    p_\theta(y\mid z)
    =
    \prod_{j=1}^{d}
    \operatorname{NB}
    \left(
        y_j;\mu_j(z),\kappa
    \right),
    \qquad
    \mu_j(z)=\exp(w_j^\top z+b_j),
\end{equation}
where $\kappa>0$ denotes the inverse dispersion parameter, such that
\begin{equation}
    \operatorname{Var}(Y_j\mid Z=z)
    =
    \mu_j(z)+\frac{\mu_j(z)^2}{\kappa}.
\end{equation}
Unlike in the original model, the inverse dispersion parameter is shared across genes and kept fixed throughout training.

\paragraph{Specialization of the critical threshold.}
For a Gaussian latent distribution, the latent contribution is $\rho_{\mathrm{latent}}=1$. Following the derivations in \cref{app:explicit-factors}, the likelihood contribution depends on $\kappa$, yielding
\begin{equation}
    \beta_c(\kappa)
    =
    \lambda_{\max}\left(
        V_\kappa^{-1/2}\Sigma_Y V_\kappa^{-1/2}
    \right),
    \qquad
    V_\kappa
    =
    \operatorname{diag}\left(
        \mathbb{E}[Y]+\frac{\mathbb{E}[Y]^2}{\kappa}
    \right),
\end{equation}
where the square of $\mathbb{E}[Y]$ is taken componentwise. We estimate the observation mean and covariance from the training dataset, using a normalization by the number of observations.

\paragraph{Dataset and preprocessing.}
We use the PBMC dataset of \citet{pbmc-kang-2018} provided in the reproducibility repository of \citet{transcriptomic-nb-vae}, containing $13{,}576$ cells and $14{,}053$ genes. To limit computational cost, we filter out genes detected in fewer than ten cells and retain the $1{,}000$ most highly variable genes.

For gene selection only, the counts are normalized to a total of $10^4$ counts per cell and logarithmically transformed. Highly variable genes are then identified using the Seurat procedure implemented in Scanpy. The original counts of the selected genes are retained for training.

Following the authors' implementation, the encoder receives $\log(1+y)$ to reduce the dynamic range of gene expression counts, while the reconstruction term is evaluated on raw counts. No library-size correction is applied to the likelihood.

\paragraph{Architecture and implementation.}
We reuse the implementation of expiMap available in the scArches library (version 0.6.1). The encoder is an MLP with two hidden layers of $128$ units and ReLU activations, followed by two separate output layers parameterizing the posterior mean and variance, respectively. The latent dimension is $K=10$.

We disable the biological constraints on the decoder weights by using an all-ones mask, hence the weight matrix $W \in \mathbb{R}^{d\times K})$ is unconstrained.  The original implementation allows conditioning on categorical covariates associated with each cell, such as the experimental batch for instance. We simplify the model by assigning the same condition label to all cells, so that the condition-dependent term reduces to a shared trainable bias $b$. Combined with the exponential activation, this yields an affine decoder in the log-mean parameterization of the negative binomial likelihood.

We disable batch normalization, layer normalization, dropout and additional regularizers. The dispersion parameter is initialized at the prescribed value and frozen before training. These adaptations are performed without modifying the source code of the scArches library.

\paragraph{Experimental protocol.}
For each inverse dispersion parameter $\kappa\in\{0.1,1,10,100\}$, we independently train the models for
\begin{equation}
    \frac{\beta}{\beta_c(\kappa)}
    \in
    \{0.5,0.8,0.9,0.95,1,1.05,1.1,1.2\}.
\end{equation}
Each configuration is trained over five random seeds, using the hyperparameters reported in \cref{tab:expimap-settings}. Both $\beta$ and $\kappa$ are held fixed throughout training.

\begin{table}[!htbp]
    \centering
    \caption{Training hyperparameters for the expiMap experiments.}
    \label{tab:expimap-settings}
    \small
    \begin{tabular*}{\columnwidth}{@{\extracolsep{\fill}}lclc@{}}
    \toprule
    Hyperparameter & Value & Hyperparameter & Value \\
    \midrule
    Latent dimension & 10 & $\beta$-annealing & None \\
    Encoder hidden dimensions & 128, 128 & Early stopping & None \\
    Encoder activation & ReLU & Normalization layers & None \\
    Optimizer & Adam & Dropout & None \\
    Learning rate & $10^{-3}$ & Weight decay & None \\
    Adam $\epsilon$ & $10^{-2}$ & Additional regularization & None \\
    Batch size & 128 & Reconstruction estimator & Monte Carlo \\
    Number of epochs & 400 & KL estimator & Analytical \\
    Number of seeds & 5 &  &  \\
    \bottomrule
    \end{tabular*}
\end{table}

\paragraph{Spectral sensitivity analysis.}
To investigate the sensitivity of the threshold to individual observations, we consider the matrix
\begin{equation}
    M_Y(\kappa)
    =
    V_\kappa^{-1/2}\Sigma_Y V_\kappa^{-1/2}
\end{equation}
and denote by $v_1$ a unit eigenvector associated with its largest eigenvalue. For each observation $y_i$, we define its projection along the corresponding normalized spectral direction,
\begin{equation}
    s_i
    =
    v_1^\top V_\kappa^{-1/2}(y_i-\bar y).
\end{equation}
Since
\begin{equation}
    \beta_c(\kappa)
    =
    \frac{1}{N}\sum_{i=1}^{N}s_i^2,
\end{equation}
the relative contribution of each observation to the leading eigenvalue is given by
\begin{equation}
    c_i
    =
    \frac{s_i^2}{\sum_{j=1}^{N}s_j^2}.
\end{equation}

The same five observations have the largest contributions for all four values of $\kappa$. Removing them yields a reduced dataset of $13{,}571$ cells with the same $1{,}000$ genes. We recompute $\beta_c$ for each $\kappa$ and repeat the protocol unchanged. \Cref{tab:expimap-spectral-sensitivity,tab:expimap-progressive-removal} quantify this sensitivity.

\paragraph{Evaluation metrics.}
We report the average KL divergence over the training dataset and the distances of the decoder parameters from their collapsed values,
\begin{equation}
    \|W\|_F,\qquad \|b-\log\bar y\|_2,
\end{equation}
where $\bar y$ is the empirical mean of the corresponding dataset. The final reconstruction term is estimated using four Monte Carlo samples per observation. We report the mean and min-max range across five seeds.

\input{latex/appendix_expimap_results}

\FloatBarrier
\section{Experiments with Alternative Divergences}
\label{app:exp-f-divergences}

\paragraph{Probabilistic model.}
We consider a fixed standard Gaussian prior and a diagonal Gaussian variational posterior,
\begin{align*}
    p(z)&=\mathcal N(0,I_K),\\
    q_\phi(z\mid y)&=\mathcal N\bigl(
        \mu_\phi(y),\operatorname{diag}(v_\phi(y))
    \bigr).
\end{align*}
The likelihood is Gaussian with an affine decoder,
\begin{equation*}
    p_\theta(y\mid z)=
    \mathcal N(y;Wz+b,\sigma^2 I_d),
\end{equation*}
where $\sigma^2=1/2$ is fixed throughout the experiments. Up to an additive constant independent of the model parameters, the reconstruction term is evaluated analytically:
\begin{equation*}
    \mathcal L_{\mathrm{rec}}(y)
    =\frac{1}{2\sigma^2}\biggl[
    \|y-W\mu_\phi(y)-b\|_2^2
    +\sum_{k=1}^K v_{\phi,k}(y)\|W_{:,k}\|_2^2
    \biggr].
\end{equation*}

\paragraph{Data and critical thresholds.}
We use the standard training splits of MNIST and SVHN, containing $60{,}000$ and $73{,}257$ observations, respectively. For SVHN, we extract a deterministic central crop of size $28\times28$ from the RGB images. Pixel intensities are rescaled to $[0,1]$ and images are flattened, yielding observation dimensions $d=784$ and $2352$, respectively. 

We estimate the data covariance using
\begin{equation*}
    \widehat\Sigma_Y
    =
    \frac{1}{N}\sum_{i=1}^{N}
    (y_i-\bar y)(y_i-\bar y)^\top.
\end{equation*}
Its largest eigenvalues are $5.1168$ and $53.7512$ for MNIST and SVHN, respectively. Using the predicted threshold
\begin{equation*}
    \beta_c^{(f)}
    =
    \frac{\lambda_{\max}(\widehat\Sigma_Y)}
    {\sigma^2 f''(1)},
\end{equation*}
we obtain the values reported in \cref{tab:div-thresholds}.

\input{tables/f-divergences/div_thresholds}

\paragraph{Experimental protocol.}
For both datasets, the encoder consists of two fully connected hidden layers of widths $512$ and $256$, with ReLU activations, followed by two affine heads predicting the posterior mean and log-variance. The log-variances are unconstrained. The decoder is a single affine layer without an output activation, and the latent dimension is fixed to $K=16$. All linear layers retain the default PyTorch initialization, without specifically initializing near collapse.

The common training settings are reported in \cref{tab:div-settings}. For each divergence and dataset, we train independent models at fixed regularization strengths corresponding to
\begin{equation*}
    \frac{\beta}{\beta_c^{(f)}}
    \in\{0.8,0.9,0.95,1,1.05,1.1,1.2\},
\end{equation*}
for $800$ epochs over four random seeds.

\input{tables/f-divergences/div_settings}

\paragraph{Evaluation of the regularizers.}
All divergences are evaluated between the joint latent distributions $q_\phi(\cdot\mid y)$ and $p$. Both KL divergences are computed analytically. For the Hellinger divergences, we exploit the closed-form expression of the power integral \cite{hellinger-alpha},
\begin{equation*}
    I_\alpha(q,p)
    =
    \int q(z)^\alpha p(z)^{1-\alpha}\,dz.
\end{equation*}
Writing $q=\mathcal N(\mu,\operatorname{diag}(v))$, $p=\mathcal N(0,I_K)$ and $B_{\alpha,k}=\alpha+(1-\alpha)v_k$, we have
\begin{equation*}
    \log I_\alpha(q,p)
    =\frac12\sum_{k=1}^K\biggl[
    (1-\alpha)\log v_k-\log B_{\alpha,k}
    -\frac{\alpha(1-\alpha)\mu_k^2}{B_{\alpha,k}}
    \biggr].
\end{equation*}
Under our normalization, squared Hellinger and Hellinger-$1/4$ are given by $2(1-I_{1/2})$ and $\frac43(1-I_{1/4})$, respectively.

The Jensen-Shannon divergence,
\begin{equation*}
    D_{\mathrm{JS}}(q,p)
    =
    \frac12 D_{\mathrm{KL}}(q\|m)
    +
    \frac12 D_{\mathrm{KL}}(p\|m),
\end{equation*}
where $m=(q+p)/2$, is estimated using $32$ Monte Carlo samples from each distribution per observation, with Gaussian reparameterization for samples from $q$ and evaluation of the density ratios in the log domain.

\paragraph{Collapse diagnostics.}
To compare models trained with different regularizers, we use the average reverse KL divergence
\begin{equation*}
    \overline D_{\mathrm{KL}}
    =
    \frac{1}{N}\sum_{i=1}^N
    D_{\mathrm{KL}}
    \bigl(q_\phi(\cdot\mid y_i)\|p\bigr).
\end{equation*}
We also monitor the Frobenius norm of the decoder weight matrix $\|W\|_F$ since the collapsed weight decoder matrix is $W_0=0$. Final metrics are evaluated on the entire training set with the final model parameters held fixed. Since our aim is to study collapse of the training objective, we do not evaluate generalization performance. We report the mean and min-max range over the four seeds.

%% file: tables/table_prior.tex
\begin{table}[!htbp]
  \centering
  \caption{Final KL divergence on CIFAR-10 after 200 epochs, with a linear encoder and decoder. Each cell reports the mean and $[\min,\max]$ across five seeds, with a shared power of ten. A dash denotes an untested configuration.}
  \label{tab:li-poisson-prior}
  \small
  \setlength{\tabcolsep}{4pt}
  \renewcommand{\arraystretch}{1.15}
  \begin{tabular*}{\columnwidth}{@{\extracolsep{\fill}}ccccc@{}}
    \toprule
    $\beta/\beta_c$ & $r=e^{-5}$ & $r=e^{-3}$ & $r=e^{-1}$ & $r=1$ \\
    \midrule
    0.80 & $4.87\,[4.85,\,4.88]\times10^{-1}$ & $5.92\,[5.89,\,5.94]\times10^{-1}$ & $5.86\,[5.85,\,5.86]\times10^{-1}$ & $5.24\,[5.24,\,5.24]\times10^{-1}$ \\
    0.90 & $1.28\,[1.24,\,1.31]\times10^{-1}$ & $1.32\,[1.31,\,1.33]\times10^{-1}$ & $1.23\,[1.23,\,1.23]\times10^{-1}$ & $9.87\,[9.87,\,9.87]\times10^{-2}$ \\
    0.95 & $3.41\,[3.41,\,3.41]\times10^{-2}$ & $4.03\,[4.03,\,4.03]\times10^{-2}$ & $3.47\,[3.46,\,3.47]\times10^{-2}$ & $2.20\,[2.20,\,2.20]\times10^{-2}$ \\
    1.00 & $2.62\,[2.61,\,2.63]\times10^{-4}$ & $4.49\,[4.43,\,4.53]\times10^{-5}$ & $6.64\,[6.50,\,6.75]\times10^{-6}$ & $2.83\,[2.71,\,2.88]\times10^{-6}$ \\
    1.10 & $2.11\,[2.10,\,2.12]\times10^{-4}$ & $3.66\,[3.62,\,3.70]\times10^{-5}$ & $5.42\,[5.31,\,5.51]\times10^{-6}$ & $2.25\,[2.16,\,2.30]\times10^{-6}$ \\
    \bottomrule
  \end{tabular*}
\end{table}

%% file: latex/appendix_expimap_results.tex
\input{tables/NB-VAE-transcriptomic/expimap_spectral_sensitivity}
\input{tables/NB-VAE-transcriptomic/expimap_progressive_removal}

\paragraph{Supplementary results.}
\Cref{tab:expimap-kl-original,tab:expimap-kl-reduced,tab:expimap-decoder-original,tab:expimap-decoder-reduced,tab:expimap-bias-original,tab:expimap-bias-reduced} report the numerical results underlying \cref{fig:expimap-comparison} for the full grid of regularization strengths.
\input{tables/NB-VAE-transcriptomic/table_kl_original}
\input{tables/NB-VAE-transcriptomic/table_kl_reduced}
\input{tables/NB-VAE-transcriptomic/table_decoder_original}
\input{tables/NB-VAE-transcriptomic/table_decoder_reduced}
\input{tables/NB-VAE-transcriptomic/table_bias_original}
\input{tables/NB-VAE-transcriptomic/table_bias_reduced}

%% file: tables/NB-VAE-transcriptomic/expimap_spectral_sensitivity.tex
\begin{table}[!htbp]
\centering
\caption{Spectral concentration and sensitivity of the critical thresholds. Top 1 and Top 5 denote the percentage of the original leading eigenvalue attributable to the most influential observations. The same five cells are removed for every dispersion.}
\label{tab:expimap-spectral-sensitivity}
\small
\begin{tabular*}{\columnwidth}{@{\extracolsep{\fill}}rrrrrr@{}}
\toprule
$\kappa$ & Original $\beta_c$ & Top 1 (\%) & Top 5 (\%) & Reduced $\beta_c$ & Reduction \\
\midrule
0.1 & 595.02 & 97.97 & 99.75 & 46.74 & 12.73 \\
1 & 2039.33 & 98.84 & 99.82 & 76.37 & 26.70 \\
10 & 2719.37 & 98.94 & 99.83 & 230.95 & 11.77 \\
100 & 2813.70 & 98.95 & 99.83 & 344.31 & 8.17 \\
\bottomrule
\end{tabular*}
\end{table}

%% file: tables/NB-VAE-transcriptomic/expimap_progressive_removal.tex
\begin{table}[!htbp]
\centering
\caption{Sensitivity to progressive removal of the most influential cells for $\kappa=1$. The cumulative contribution is computed on the original dataset and the threshold is recomputed after each removal.}
\label{tab:expimap-progressive-removal}
\small
\begin{tabular*}{\columnwidth}{@{\extracolsep{\fill}}rrr@{}}
\toprule
Removed cells & Cumulative contribution (\%) & $\beta_c$ \\
\midrule
0 & 0.00 & 2039.33 \\
1 & 98.84 & 190.91 \\
2 & 99.48 & 193.65 \\
5 & 99.82 & 76.37 \\
10 & 99.90 & 76.34 \\
20 & 99.94 & 76.32 \\
50 & 99.98 & 76.28 \\
100 & 99.98 & 76.18 \\
136 & 99.98 & 76.14 \\
\bottomrule
\end{tabular*}
\end{table}

%% file: tables/NB-VAE-transcriptomic/table_kl_original.tex
\begin{table}[!htbp]
  \centering
  \caption{Final KL divergence on the original PBMC dataset after 400 epochs. Each cell reports the mean and $[\min,\max]$ across five seeds, with a shared power of ten.}
  \label{tab:expimap-kl-original}
  \small
  \setlength{\tabcolsep}{3pt}
  \renewcommand{\arraystretch}{1.15}
  \begin{tabular*}{\columnwidth}{@{\extracolsep{\fill}}ccccc@{}}
    \toprule
    $\beta/\beta_c$ & $\kappa=0.1$ & $\kappa=1$ & $\kappa=10$ & $\kappa=100$ \\
    \midrule
    0.50 & $1.11\,[0.68,\,1.65]\times10^{-4}$ & $1.25\,[0.96,\,1.62]\times10^{-4}$ & $2.46\,[2.20,\,2.90]\times10^{-4}$ & $4.55\,[3.60,\,5.82]\times10^{-4}$ \\
    0.80 & $2.73\,[1.78,\,4.77]\times10^{-5}$ & $2.79\,[2.36,\,3.91]\times10^{-5}$ & $3.86\,[2.91,\,4.97]\times10^{-5}$ & $3.97\,[2.59,\,5.56]\times10^{-5}$ \\
    0.90 & $1.69\,[1.04,\,3.26]\times10^{-5}$ & $1.50\,[1.30,\,1.89]\times10^{-5}$ & $1.61\,[1.05,\,2.38]\times10^{-5}$ & $1.73\,[1.45,\,2.13]\times10^{-5}$ \\
    0.95 & $1.28\,[0.76,\,2.32]\times10^{-5}$ & $1.13\,[0.85,\,1.55]\times10^{-5}$ & $1.07\,[0.80,\,1.30]\times10^{-5}$ & $1.23\,[0.96,\,1.45]\times10^{-5}$ \\
    1.00 & $1.02\,[0.62,\,2.02]\times10^{-5}$ & $7.83\,[6.03,\,8.95]\times10^{-6}$ & $8.98\,[5.36,\,13.09]\times10^{-6}$ & $8.23\,[6.58,\,10.40]\times10^{-6}$ \\
    1.05 & $8.52\,[4.83,\,17.21]\times10^{-6}$ & $6.11\,[5.24,\,6.74]\times10^{-6}$ & $6.03\,[3.10,\,8.21]\times10^{-6}$ & $7.34\,[5.69,\,8.68]\times10^{-6}$ \\
    1.10 & $6.82\,[4.23,\,12.36]\times10^{-6}$ & $4.82\,[3.95,\,5.43]\times10^{-6}$ & $5.17\,[2.53,\,8.10]\times10^{-6}$ & $4.92\,[4.03,\,6.62]\times10^{-6}$ \\
    1.20 & $4.62\,[3.05,\,7.89]\times10^{-6}$ & $3.76\,[2.75,\,5.61]\times10^{-6}$ & $3.21\,[2.37,\,3.88]\times10^{-6}$ & $4.18\,[2.57,\,5.44]\times10^{-6}$ \\
    \bottomrule
  \end{tabular*}
\end{table}

%% file: tables/NB-VAE-transcriptomic/table_kl_reduced.tex
\begin{table}[!htbp]
  \centering
  \caption{Final KL divergence on the reduced PBMC dataset after 400 epochs. Each cell reports the mean and $[\min,\max]$ across five seeds, with a shared power of ten.}
  \label{tab:expimap-kl-reduced}
  \small
  \setlength{\tabcolsep}{3pt}
  \renewcommand{\arraystretch}{1.15}
  \begin{tabular*}{\columnwidth}{@{\extracolsep{\fill}}ccccc@{}}
    \toprule
    $\beta/\beta_c$ & $\kappa=0.1$ & $\kappa=1$ & $\kappa=10$ & $\kappa=100$ \\
    \midrule
    0.50 & $7.58\,[6.78,\,9.47]\times10^{-4}$ & $3.54\,[3.33,\,3.67]\times10^{-1}$ & $2.55\,[2.37,\,2.64]\times10^{-1}$ & $2.36\,[2.25,\,2.56]\times10^{-1}$ \\
    0.80 & $7.82\,[6.53,\,9.54]\times10^{-5}$ & $1.07\,[0.98,\,1.15]\times10^{-1}$ & $7.13\,[6.40,\,7.90]\times10^{-2}$ & $7.30\,[6.70,\,8.00]\times10^{-2}$ \\
    0.90 & $4.47\,[3.34,\,5.86]\times10^{-5}$ & $4.49\,[4.02,\,5.01]\times10^{-2}$ & $2.62\,[1.97,\,2.98]\times10^{-2}$ & $3.00\,[2.73,\,3.21]\times10^{-2}$ \\
    0.95 & $3.67\,[2.84,\,4.67]\times10^{-5}$ & $1.24\,[0.87,\,1.51]\times10^{-2}$ & $1.04\,[0.85,\,1.32]\times10^{-2}$ & $1.26\,[1.09,\,1.45]\times10^{-2}$ \\
    1.00 & $2.90\,[2.29,\,3.79]\times10^{-5}$ & $2.16\,[1.86,\,2.34]\times10^{-3}$ & $2.73\,[2.30,\,3.06]\times10^{-3}$ & $3.23\,[2.69,\,3.80]\times10^{-3}$ \\
    1.05 & $2.36\,[1.70,\,3.15]\times10^{-5}$ & $7.49\,[7.03,\,8.32]\times10^{-4}$ & $9.99\,[7.31,\,11.71]\times10^{-4}$ & $1.10\,[0.80,\,1.34]\times10^{-3}$ \\
    1.10 & $1.97\,[1.46,\,2.50]\times10^{-5}$ & $4.56\,[3.60,\,5.70]\times10^{-4}$ & $5.94\,[5.16,\,7.12]\times10^{-4}$ & $6.55\,[5.47,\,8.25]\times10^{-4}$ \\
    1.20 & $1.54\,[1.12,\,2.10]\times10^{-5}$ & $2.54\,[1.93,\,3.25]\times10^{-4}$ & $3.13\,[2.39,\,4.15]\times10^{-4}$ & $3.20\,[2.24,\,4.61]\times10^{-4}$ \\
    \bottomrule
  \end{tabular*}
\end{table}

%% file: tables/NB-VAE-transcriptomic/table_decoder_original.tex
\begin{table}[!htbp]
  \centering
  \caption{Final decoder Frobenius norm $\|W\|_F$ on the original PBMC dataset after 400 epochs. Each cell reports the mean and $[\min,\max]$ across five seeds, with a shared power of ten.}
  \label{tab:expimap-decoder-original}
  \small
  \setlength{\tabcolsep}{3pt}
  \renewcommand{\arraystretch}{1.15}
  \begin{tabular*}{\columnwidth}{@{\extracolsep{\fill}}ccccc@{}}
    \toprule
    $\beta/\beta_c$ & $\kappa=0.1$ & $\kappa=1$ & $\kappa=10$ & $\kappa=100$ \\
    \midrule
    0.50 & $1.93\,[1.89,\,1.99]\times10^{0}$ & $2.03\,[1.98,\,2.05]\times10^{0}$ & $2.24\,[2.17,\,2.27]\times10^{0}$ & $2.47\,[2.39,\,2.53]\times10^{0}$ \\
    0.80 & $1.79\,[1.76,\,1.83]\times10^{0}$ & $1.83\,[1.80,\,1.87]\times10^{0}$ & $1.87\,[1.84,\,1.91]\times10^{0}$ & $1.88\,[1.85,\,1.93]\times10^{0}$ \\
    0.90 & $1.76\,[1.73,\,1.80]\times10^{0}$ & $1.80\,[1.77,\,1.83]\times10^{0}$ & $1.81\,[1.77,\,1.85]\times10^{0}$ & $1.81\,[1.77,\,1.85]\times10^{0}$ \\
    0.95 & $1.75\,[1.72,\,1.79]\times10^{0}$ & $1.79\,[1.75,\,1.82]\times10^{0}$ & $1.79\,[1.75,\,1.83]\times10^{0}$ & $1.79\,[1.76,\,1.83]\times10^{0}$ \\
    1.00 & $1.74\,[1.71,\,1.78]\times10^{0}$ & $1.78\,[1.75,\,1.81]\times10^{0}$ & $1.78\,[1.75,\,1.82]\times10^{0}$ & $1.78\,[1.75,\,1.82]\times10^{0}$ \\
    1.05 & $1.74\,[1.71,\,1.78]\times10^{0}$ & $1.77\,[1.74,\,1.81]\times10^{0}$ & $1.77\,[1.74,\,1.81]\times10^{0}$ & $1.77\,[1.74,\,1.81]\times10^{0}$ \\
    1.10 & $1.73\,[1.70,\,1.77]\times10^{0}$ & $1.77\,[1.74,\,1.80]\times10^{0}$ & $1.77\,[1.74,\,1.80]\times10^{0}$ & $1.77\,[1.74,\,1.80]\times10^{0}$ \\
    1.20 & $1.72\,[1.70,\,1.76]\times10^{0}$ & $1.76\,[1.73,\,1.79]\times10^{0}$ & $1.76\,[1.74,\,1.80]\times10^{0}$ & $1.76\,[1.74,\,1.80]\times10^{0}$ \\
    \bottomrule
  \end{tabular*}
\end{table}

%% file: tables/NB-VAE-transcriptomic/table_decoder_reduced.tex
\begin{table}[!htbp]
  \centering
  \caption{Final decoder Frobenius norm $\|W\|_F$ on the reduced PBMC dataset after 400 epochs. Each cell reports the mean and $[\min,\max]$ across five seeds, with a shared power of ten.}
  \label{tab:expimap-decoder-reduced}
  \small
  \setlength{\tabcolsep}{3pt}
  \renewcommand{\arraystretch}{1.15}
  \begin{tabular*}{\columnwidth}{@{\extracolsep{\fill}}ccccc@{}}
    \toprule
    $\beta/\beta_c$ & $\kappa=0.1$ & $\kappa=1$ & $\kappa=10$ & $\kappa=100$ \\
    \midrule
    0.50 & $2.61\,[2.53,\,2.64]\times10^{0}$ & $1.56\,[1.56,\,1.56]\times10^{1}$ & $1.18\,[1.18,\,1.18]\times10^{1}$ & $1.07\,[1.07,\,1.07]\times10^{1}$ \\
    0.80 & $1.86\,[1.82,\,1.90]\times10^{0}$ & $8.76\,[8.75,\,8.79]\times10^{0}$ & $6.53\,[6.48,\,6.58]\times10^{0}$ & $6.27\,[6.22,\,6.32]\times10^{0}$ \\
    0.90 & $1.80\,[1.77,\,1.85]\times10^{0}$ & $5.85\,[5.76,\,5.96]\times10^{0}$ & $4.26\,[3.82,\,4.59]\times10^{0}$ & $4.32\,[3.98,\,4.52]\times10^{0}$ \\
    0.95 & $1.79\,[1.76,\,1.83]\times10^{0}$ & $3.46\,[3.13,\,3.79]\times10^{0}$ & $3.00\,[2.90,\,3.29]\times10^{0}$ & $3.11\,[2.97,\,3.23]\times10^{0}$ \\
    1.00 & $1.78\,[1.75,\,1.82]\times10^{0}$ & $2.18\,[2.11,\,2.27]\times10^{0}$ & $2.16\,[2.09,\,2.24]\times10^{0}$ & $2.20\,[2.10,\,2.30]\times10^{0}$ \\
    1.05 & $1.77\,[1.73,\,1.80]\times10^{0}$ & $1.91\,[1.87,\,1.95]\times10^{0}$ & $1.91\,[1.87,\,1.96]\times10^{0}$ & $1.91\,[1.87,\,1.96]\times10^{0}$ \\
    1.10 & $1.76\,[1.73,\,1.80]\times10^{0}$ & $1.85\,[1.82,\,1.88]\times10^{0}$ & $1.85\,[1.81,\,1.87]\times10^{0}$ & $1.85\,[1.81,\,1.87]\times10^{0}$ \\
    1.20 & $1.75\,[1.72,\,1.79]\times10^{0}$ & $1.81\,[1.78,\,1.85]\times10^{0}$ & $1.81\,[1.78,\,1.84]\times10^{0}$ & $1.81\,[1.77,\,1.84]\times10^{0}$ \\
    \bottomrule
  \end{tabular*}
\end{table}

%% file: tables/NB-VAE-transcriptomic/table_bias_original.tex
\begin{table}[!htbp]
  \centering
  \caption{Final bias deviation $\|b-\log\bar y\|_2$ on the original PBMC dataset after 400 epochs. Each cell reports the mean and $[\min,\max]$ across five seeds, with a shared power of ten.}
  \label{tab:expimap-bias-original}
  \small
  \setlength{\tabcolsep}{3pt}
  \renewcommand{\arraystretch}{1.15}
  \begin{tabular*}{\columnwidth}{@{\extracolsep{\fill}}ccccc@{}}
    \toprule
    $\beta/\beta_c$ & $\kappa=0.1$ & $\kappa=1$ & $\kappa=10$ & $\kappa=100$ \\
    \midrule
    0.50 & $6.62\,[6.53,\,6.67]\times10^{-1}$ & $7.67\,[7.41,\,7.94]\times10^{-1}$ & $1.02\,[0.93,\,1.11]\times10^{0}$ & $1.31\,[1.11,\,1.46]\times10^{0}$ \\
    0.80 & $5.52\,[5.40,\,5.60]\times10^{-1}$ & $6.04\,[5.91,\,6.12]\times10^{-1}$ & $6.46\,[6.29,\,6.64]\times10^{-1}$ & $6.57\,[6.38,\,6.79]\times10^{-1}$ \\
    0.90 & $5.42\,[5.31,\,5.49]\times10^{-1}$ & $5.93\,[5.83,\,6.01]\times10^{-1}$ & $6.29\,[6.20,\,6.39]\times10^{-1}$ & $6.36\,[6.26,\,6.48]\times10^{-1}$ \\
    0.95 & $5.40\,[5.29,\,5.46]\times10^{-1}$ & $5.90\,[5.81,\,5.98]\times10^{-1}$ & $6.25\,[6.17,\,6.36]\times10^{-1}$ & $6.32\,[6.24,\,6.44]\times10^{-1}$ \\
    1.00 & $5.38\,[5.28,\,5.44]\times10^{-1}$ & $5.88\,[5.80,\,5.96]\times10^{-1}$ & $6.23\,[6.15,\,6.34]\times10^{-1}$ & $6.30\,[6.22,\,6.41]\times10^{-1}$ \\
    1.05 & $5.37\,[5.27,\,5.43]\times10^{-1}$ & $5.87\,[5.78,\,5.95]\times10^{-1}$ & $6.22\,[6.14,\,6.33]\times10^{-1}$ & $6.29\,[6.21,\,6.41]\times10^{-1}$ \\
    1.10 & $5.36\,[5.26,\,5.42]\times10^{-1}$ & $5.86\,[5.78,\,5.95]\times10^{-1}$ & $6.21\,[6.13,\,6.33]\times10^{-1}$ & $6.28\,[6.20,\,6.40]\times10^{-1}$ \\
    1.20 & $5.35\,[5.25,\,5.41]\times10^{-1}$ & $5.85\,[5.77,\,5.94]\times10^{-1}$ & $6.20\,[6.11,\,6.32]\times10^{-1}$ & $6.27\,[6.18,\,6.39]\times10^{-1}$ \\
    \bottomrule
  \end{tabular*}
\end{table}

%% file: tables/NB-VAE-transcriptomic/table_bias_reduced.tex
\begin{table}[!htbp]
  \centering
  \caption{Final bias deviation $\|b-\log\bar y\|_2$ on the reduced PBMC dataset after 400 epochs. Each cell reports the mean and $[\min,\max]$ across five seeds, with a shared power of ten.}
  \label{tab:expimap-bias-reduced}
  \small
  \setlength{\tabcolsep}{3pt}
  \renewcommand{\arraystretch}{1.15}
  \begin{tabular*}{\columnwidth}{@{\extracolsep{\fill}}ccccc@{}}
    \toprule
    $\beta/\beta_c$ & $\kappa=0.1$ & $\kappa=1$ & $\kappa=10$ & $\kappa=100$ \\
    \midrule
    0.50 & $9.98\,[9.52,\,10.30]\times10^{-1}$ & $6.92\,[6.91,\,6.95]\times10^{0}$ & $4.82\,[4.80,\,4.84]\times10^{0}$ & $4.19\,[4.16,\,4.20]\times10^{0}$ \\
    0.80 & $5.85\,[5.71,\,6.07]\times10^{-1}$ & $2.55\,[2.51,\,2.58]\times10^{0}$ & $1.68\,[1.65,\,1.70]\times10^{0}$ & $1.63\,[1.61,\,1.64]\times10^{0}$ \\
    0.90 & $5.69\,[5.59,\,5.85]\times10^{-1}$ & $1.29\,[1.27,\,1.31]\times10^{0}$ & $8.93\,[8.03,\,9.75]\times10^{-1}$ & $9.30\,[8.56,\,9.99]\times10^{-1}$ \\
    0.95 & $5.66\,[5.56,\,5.81]\times10^{-1}$ & $7.04\,[6.39,\,7.59]\times10^{-1}$ & $6.80\,[6.56,\,7.17]\times10^{-1}$ & $7.07\,[6.75,\,7.30]\times10^{-1}$ \\
    1.00 & $5.64\,[5.55,\,5.78]\times10^{-1}$ & $5.95\,[5.85,\,6.06]\times10^{-1}$ & $6.30\,[6.16,\,6.45]\times10^{-1}$ & $6.45\,[6.30,\,6.60]\times10^{-1}$ \\
    1.05 & $5.62\,[5.53,\,5.75]\times10^{-1}$ & $5.88\,[5.78,\,6.01]\times10^{-1}$ & $6.26\,[6.10,\,6.42]\times10^{-1}$ & $6.40\,[6.22,\,6.57]\times10^{-1}$ \\
    1.10 & $5.61\,[5.52,\,5.74]\times10^{-1}$ & $5.88\,[5.77,\,6.00]\times10^{-1}$ & $6.26\,[6.10,\,6.43]\times10^{-1}$ & $6.40\,[6.22,\,6.57]\times10^{-1}$ \\
    1.20 & $5.60\,[5.51,\,5.71]\times10^{-1}$ & $5.87\,[5.76,\,6.00]\times10^{-1}$ & $6.28\,[6.11,\,6.44]\times10^{-1}$ & $6.41\,[6.23,\,6.58]\times10^{-1}$ \\
    \bottomrule
  \end{tabular*}
\end{table}

%% file: tables/f-divergences/div_thresholds.tex
\begin{table}[!htbp]
\centering
\caption{Critical regularization thresholds for the Gaussian VAE experiments with alternative divergences. Values are computed from the empirical covariance eigenvalues reported in the text, with $\sigma^2=1/2$.}
\label{tab:div-thresholds}
\small
\begin{tabular*}{\columnwidth}{@{\extracolsep{\fill}}lrrr@{}}
\toprule
Regularizer & $1/f^{\prime\prime}(1)$ & MNIST & SVHN \\
\midrule
Reverse KL & 1 & 10.23 & 107.50 \\
Forward KL & 1 & 10.23 & 107.50 \\
Squared Hellinger & 2 & 20.47 & 215.00 \\
Hellinger-$1/4$ & 4 & 40.93 & 430.01 \\
Jensen-Shannon & 4 & 40.93 & 430.01 \\
\bottomrule
\end{tabular*}
\end{table}

%% file: tables/f-divergences/div_settings.tex
\begin{table}[!htbp]
\centering
\caption{Available training and evaluation settings for the Gaussian VAE experiments with alternative divergences.}
\label{tab:div-settings}
\small
\begin{tabular*}{\columnwidth}{@{\extracolsep{\fill}}lclc@{}}
    \toprule
    Hyperparameter & Value & Hyperparameter & Value \\
    \midrule
    Latent dimension & 16 & Regularization strength & Fixed $\beta$ \\
    Encoder hidden dimensions & 512, 256 & Initialization & PyTorch default \\
    Encoder activation & ReLU & Reconstruction estimator & Analytical \\
    Prior & $\mathcal{N}(0,I)$ & KL and Hellinger estimators & Analytical \\
    Likelihood variance & $1/2$ & Jensen-Shannon estimator & 32 MC samples per distribution \\
    Number of epochs & 800 &   &   \\
    Number of seeds & 4 &  &  \\
    \bottomrule
    \end{tabular*}
\end{table}

%% file: appendices/proofs.tex
\section{Proofs and Additional Theoretical Results}
\label{app:theory}

\subsection{Notation}

Denote $p$ the distribution on $Z$. \\
Denote by $r$ the affine decoder, $r(z) := Wz + b$. \\
Denote by $m(a):=\mathbb{E}_{Z\sim q_a}[Z]$ the variational mean. \\
Define the mean reconstruction loss $F(r) := \mathbb E_Y \left[ \ell_Y(r) \right]$. 

\subsection{Proof of \cref{thm:general-critical-beta}}
\label{app:general-critical-beta}

We now study the local curvature around the points in $\mathcal J$. Extending the idea of \cite{dirichlet-beta-vae}, we perform a Taylor expansion around those points to characterize their local stability. Note that unlike former approaches like \cite{sicks-glm-vae}, since it is performed in the parameters space of collapse and tends toward the points of $\mathcal J$, it is possible to demonstrate that the remainder tends to $0$.

\begin{theoremcriticalrestatement}[General critical threshold]
Let $D=D_{\mathrm{KL}}$. In addition to the assumptions of
Theorem~3.1, assume that $a_0$ is an interior point of the
variational parameter space, that $q_{a_0}=p$ and that
$q_a\ll p$ in a neighborhood of $a_0$.
Assume the following regularity conditions.

\begin{enumerate}
    \item[(H1)] The mappings $a\mapsto q_a(z)$ and
    $a\mapsto D_{\mathrm{KL}}(q_a\|p)$ are $\mathcal{C}^2$
    in a neighborhood of $a_0$, the former for almost every $z$
    with respect to the dominating measure.
    The mapping $r\mapsto\ell_Y(r)$ is $\mathcal{C}^2$
    on $\mathbb R^d$ for $P_Y$-almost every $Y$.

    \item[(H2)] There exist $\delta>0$, $c>0$ and a
    nonnegative measurable function $g$ such that, for
    almost every $z$,
    \begin{equation*}
        \sup_{\|a-a_0\|\leq\delta}
        \left(
            q_a(z)
            +
            \|\nabla_a q_a(z)\|
            +
            \|\nabla_a^2 q_a(z)\|_{\mathrm{op}}
        \right)
        \leq g(z),
    \end{equation*}
    with
    \begin{equation*}
        \int e^{c\|z\|}g(z)\,dz<\infty.
    \end{equation*}

    \item[(H3)] There exist $\gamma\geq0$ and a nonnegative
    random variable $c_Y$ with $\mathbb E_Y[c_Y]<\infty$
    such that, for $P_Y$-almost every $Y$ and all
    $r\in\mathbb R^d$,
    \begin{equation*}
        \|\nabla_r^2\ell_Y(r)\|_{\mathrm{op}}
        \leq
        c_Y e^{\gamma\|r-r_0\|}.
    \end{equation*}

    \item[(H4)] We have
    $\ell_Y(r_0)\in L^1(P_Y)$ and
    $\nabla_r\ell_Y(r_0)\in L^2(P_Y)$.
\end{enumerate}

Assume further that $H_F\succ0$ and $H_{\mathrm{KL}}\succ0$.
Define the critical regularization threshold
\begin{equation*}
    \beta_c
    :=
    \lambda_{\max}(M_Z)\lambda_{\max}(M_Y),
\end{equation*}
where
\begin{equation*}
    \begin{aligned}
        M_Z
        &:=
        H_{\mathrm{KL}}^{-1/2}
        J_m^\top\Sigma_Z^\dagger J_m
        H_{\mathrm{KL}}^{-1/2},\\
        M_Y
        &:=
        H_F^{-1/2}
        \mathbb E_Y\left[
            \nabla_r\ell_Y(r_0)
            \nabla_r\ell_Y(r_0)^\top
        \right]
        H_F^{-1/2},
    \end{aligned}
\end{equation*}
with $\dagger$ denoting the pseudoinverse.

Then, for $\beta>0$, with respect to free variational
parameter perturbations in the $L^\infty(P_Y)$ topology
and affine decoder parameter perturbations, each point
in $\mathcal J$ with $a_\phi(Y)=a_0$ $P_Y$-a.s. satisfies
the following:
\begin{enumerate}
    \item If $\beta<\beta_c$, collapse is a saddle point.
    \item If $\beta>\beta_c$, collapse is a local minimum.
    \item If $\beta=\beta_c$, the second-order analysis
    is inconclusive in general.
\end{enumerate}
\end{theoremcriticalrestatement}

\begin{proof}[Proof of \cref{thm:general-critical-beta}.]
Fix $\beta > 0$.

\paragraph{Second-order Taylor expansion.} 
Consider a point $(\phi_0,\theta_0)\in\mathcal{J}$ such that $a_{\phi_0}(Y)=a_0$ $P_Y$-a.s., and consider the following perturbations, parameterized by $t\in\mathbb R$,
\begin{equation*}
    \begin{aligned}
        a_t(Y) &= a_0 + t \eta(Y), \qquad \eta\in L^\infty(P_Y) \\
        r_t(Z) &= r_0 + t (AZ + u).
    \end{aligned}
\end{equation*}
Since $a_0$ is an interior point of the variational parameter space and $\eta\in L^\infty(P_Y)$, these perturbations remain in their space for sufficiently small $|t|$. 

Define
\begin{equation*}
    L(t) 
    := 
    \underbrace{
    \mathbb E_Y \left[ 
        \mathbb E_{Z \sim q_{a_{t}}} \left[
            \ell_Y(r_t(Z))
        \right]
    \right]
    }_{=: \: L_{\textrm{rec.}}(t)}
        +
    \beta 
    \underbrace{
    E_Y \left[
        \mathrm{KL}(q_{a_{t}} \: \| \: p)
    \right]
    }_{=: \: L_{\textrm{reg.}}(t)}.
\end{equation*}

We seek to perform a second-order Taylor expansion of $L(t)$ around $t=0$. To this end, we 1) establish that $L$ is $\mathcal{C}^2$ in a neighborhood of $t = 0$ and explicit its terms, and 2) control the remainder uniformly, which will be used later to prove local minimality.

\subparagraph{Reconstruction term.}
By (H1), for almost every $(Y,z)$, the integrand of
\begin{equation*}
    L_{\textrm{rec.}}(t)
    =
    \mathbb E_Y \left[
        \int q_{a_t}(z)\ell_Y(r_t(z))\,dz
    \right]
\end{equation*}
is $\mathcal{C}^2$ with respect to $t$ in a neighborhood of $0$. By the product rule, also we have
\begin{equation*}
    \begin{aligned}
        \frac{d}{dt}(q_{a_t}\ell_Y(r_t))
        =
        \dot q_{a_t}\ell_Y(r_t)
        + q_{a_t}\dot\ell_Y(r_t), 
        \qquad
        \frac{d^2}{dt^2}(q_{a_t}\ell_Y(r_t))
        =
        \ddot q_{a_t}\ell_Y(r_t)
        + 2\dot q_{a_t}\dot\ell_Y(r_t)
        + q_{a_t}\ddot\ell_Y(r_t).
    \end{aligned}
\end{equation*}
Now, applying the chain rule, we obtain
\begin{equation*}
    \begin{aligned}
        \dot q_{a_t}(z)
        & = 
        \nabla_a q_{a_t}(z)^\top \eta(Y), 
        \qquad
        & 
        \dot \ell_Y(r_t(z))
        & = 
        \nabla_r\ell_Y(r_t(z))^\top(Az+u) \\
        \ddot q_{a_t}(z)
        & = 
        \eta(Y)^\top \nabla_a^2 q_{a_t}(z)\eta(Y) 
        \qquad
        &
        \ddot\ell_Y(r_t(z))
        & = 
        (Az+u)^\top
        \nabla_r^2\ell_Y(r_t(z))(Az+u).
    \end{aligned}
\end{equation*}

Now, let's justify that differentiation under the integral is valid in a neighborhood of $t = 0$. Denote the perturbation 
$\rho(t) := |t|\left(\|\eta\|_{L^\infty}+\|A\|_F+\|u\| \right)$
. Since $|a_t(Y)-a_0|=|t||\eta(Y)|\leq\rho(t)$ $P_Y$-a.s., for $\rho(t)\leq\delta$, we obtain by (H2) and the Cauchy–Schwarz inequality
\begin{equation}
    \label{eq:general-beta-density-bounds}
    \begin{aligned}
        q_{a_t}(z)&\leq g(z),\\
        |\dot q_{a_t}(z)|
        &\leq|\nabla_a q_{a_t}(z)| \|\eta(Y)\|
        \leq g(z)\|\eta(Y)\|,\\
        |\ddot q_{a_t}(z)|
        &\leq|\nabla_a^2 q_{a_t}(z)|_{\mathrm{op}}\|\eta(Y)\|^2
        \leq g(z)\|\eta(Y)\|^2.
    \end{aligned}
\end{equation}
Similarly, by Cauchy-Schwartz and (H3), we have 
\begin{equation}
    \label{eq:general-beta-likelihood-hessian-bound}
    \begin{aligned}
        |\ddot\ell_Y(r_t(z))|
        \leq \|\nabla_r^2\ell_Y(r_t(z))\|_{\mathrm{op}}\|Az+u\|^2 
        \leq c_Y e^{\gamma|t|\|Az+u\|}\|Az+u\|^2.
    \end{aligned}
\end{equation}
By the fundamental theorem of calculus and Taylor's formula with integral remainder (H1), we obtain
\begin{equation}
    \label{eq:general-beta-likelihood-taylor}
    \begin{aligned}
        \dot\ell_Y(r_t(z))
        &= \dot\ell_Y(r_0)
        + t\int_0^1\ddot\ell_Y(r_{tv}(z))\,dv, \\
        \ell_Y(r_t(z))
        &= \ell_Y(r_0) + t\dot\ell_Y(r_0)
        + t^2\int_0^1(1-v)\ddot\ell_Y(r_{tv}(z))\,dv.
    \end{aligned}
\end{equation}
Using the above bound on $\ddot \ell_Y$ and the fact that
$
    |\dot\ell_Y(r_0)|
    \leq 
    \|\nabla_r\ell_Y(r_0)\|\|Az+u\|,
$
we obtain
\begin{equation*}
    \begin{aligned}
        |\dot\ell_Y(r_t(z))|
        &\leq 
        \| \nabla_r \ell_Y(r_0)\| \| A z + u \|
        + 
        |t| c_Y e^{\gamma|t| \| A z + u \|} \| A z + u \|^2, \\
        | \ell_Y( r_t(z) ) |
        &\leq 
        |\ell_Y(r_0)|
        + 
        |t| \| \nabla_r \ell_Y( r_0 ) \| \| A z + u \| 
        + 
        \frac{t^2}{2} 
        c_Y
        e^{\gamma|t|\|Az+u\|}\|Az+u\|^2.
    \end{aligned}
\end{equation*}
Since
\begin{equation}
    \label{eq:general-beta-decoder-perturbation}
    |t| 
    \|Az+u\|
    \leq 
    |t| 
    \left( \|A\|_F + \|u\| \right) \left( 1 + \|z\| \right)
    \leq 
    \rho(t) 
    (1+\|z\|),
\end{equation}
we choose $\rho_0>0$ sufficiently small such that $\rho_0 \leq \delta$ and $\gamma \rho_0 \leq c/2$, where $c>0$ is given by (H2).

Then, for $\rho(t)\leq\rho_0$,
\begin{equation}
    \label{eq:general-beta-exponential-bound}
    (1+\|z\|)^2 e^{\gamma|t|\|Az+u\|}
    \leq
    (1+\|z\|)^2 e^{c(1+\|z\|)/2}
    \leq C'e^{c\|z\|}
\end{equation}
for some constant $C'>0$, since exponential growth dominates polynomial growth.

Combining the above inequalities and using $\eta\in L^\infty(P_Y)$, for sufficiently small $|t|$, the integrand and its first and second derivatives with respect to $t$ are bounded in absolute value by
\begin{equation*}
    C\left(
        |\ell_Y(r_0)|
        +\|\nabla_r\ell_Y(r_0)\|
        +c_Y
    \right)
    e^{c\|z\|}g(z),
\end{equation*}
where $C>0$ may depend on the fixed perturbation $(\eta,A,u)$ but is independent of $t$, $Y$ and $z$. This bound is integrable with respect to $P_Y\otimes\mu$, since
\begin{equation*}
    \mathbb E_Y\left[
        |\ell_Y(r_0)|
        +\|\nabla_r\ell_Y(r_0)\|
        +c_Y
    \right]<\infty
\end{equation*}
by (H3), (H4) and $L^2(P_Y)\subset L^1(P_Y)$, and $\int e^{c\|z\|}g(z)\,dz<\infty$ by (H2).
Therefore, differentiation under the integral sign is justified twice in a neighborhood of 0, yielding
\begin{equation*}
    \begin{aligned}
        L'_{\textrm{rec.}}(t)
        &=
        \mathbb E_Y\left[
            \int\left(
                \dot q_{a_t}\ell_Y(r_t)
                +q_{a_t}\dot\ell_Y(r_t)
            \right)
            dz
        \right],\\
        L''_{\textrm{rec.}}(t)
        &=
        \mathbb E_Y\left[
            \int\left(
                \ddot q_{a_t}\ell_Y(r_t)
                +
                2\dot q_{a_t}\dot\ell_Y(r_t)
                +
                q_{a_t}\ddot\ell_Y(r_t)
            \right)
            dz
        \right].
    \end{aligned}
\end{equation*}
Finally, by the point-wise continuity of the derivatives (H1) and the integrable bound established above, the dominated convergence theorem ensures that $L_{\textrm{rec.}}$ is $\mathcal C^2$ in a neighborhood of $0$.

\subparagraph{Regularization term.}
By (H1), $a \mapsto \mathrm{KL}(q_a\|p)$ is $\mathcal{C}^2$ in a neighborhood of $a_0$. Since $\eta \in L^\infty(P_Y)$, for sufficiently small $|t|$, $a_t(Y)$ belongs $P_Y$-a.s. to a compact subset of this neighborhood, on which the KL divergence and its first and second derivatives are bounded. By the chain rule and the Cauchy-Schwarz inequality, we obtain
\begin{equation*}
        \left|
            \frac{d}{dt}\mathrm{KL}(q_{a_t}\|p)
        \right|
        \leq 
        C\|\eta(Y)\|, 
        \qquad
        \left|
            \frac{d^2}{dt^2}\mathrm{KL}(q_{a_t}\|p)
        \right|
        \leq 
        C\|\eta(Y)\|^2,
\end{equation*}
where $C>0$ is independent of $t$ and $Y$.
Since $\eta\in L^\infty(P_Y)\subset L^2(P_Y)\subset L^1(P_Y)$,
these bounds are integrable.
Therefore, differentiation under the expectation is
justified twice, yielding
\begin{equation*}
    \begin{aligned}
        L'_{\textrm{reg.}}(t)
        &=
        \mathbb E_Y\left[
            \nabla_a\mathrm{KL}(q_{a_t}\|p)^\top\eta(Y)
        \right], \\
        L''_{\textrm{reg.}}(t)
        &=
        \mathbb E_Y\left[
            \eta(Y)^\top
            \nabla_a^2\mathrm{KL}(q_{a_t}\|p)\eta(Y)
        \right].
    \end{aligned}
\end{equation*}
By the continuity of the derivatives (H1) and the dominated
convergence theorem, $L_{\textrm{reg.}}$ is $\mathcal{C}^2$
in a neighborhood of $0$.

\subparagraph{Combining both terms for Taylor expansion} 
Consequently, $L$ is $\mathcal{C}^2$ in a neighborhood of $0$. By Taylor's formula, we have
\begin{equation*}
    L(t)
    =
    L(0)
    +
    tL'(0)
    +
    \frac{t^2}{2}L''(0)
    +
    R_\beta(t),
\end{equation*}
where $R_\beta(t)=o(t^2)$ for any fixed admissible perturbation direction $(\eta,A,u)$. To later control the remainder uniformly, we use its integral expression
\begin{equation*}
    R_\beta(t)
    =
    t^2\int_0^1(1-v)
    \left(L''(tv)-L''(0)\right)\,dv.
\end{equation*}

\paragraph{Closed-form of the quadratic form $\mathcal{Q}_\beta$.}
To identify the coefficients of the Taylor expansion, we evaluate $L'(0)$ and $L''(0)$ by considering the reconstruction and regularization terms separately.

\subparagraph{Reconstruction term.}
Since $q_{a_t}$ is a probability density, differentiating its normalization condition, which is possible because of (H1) and (H2), gives
\begin{equation}
    \label{eq:general-beta-density-normalization}
    \int\dot q_{a_t}\,dz
    =
    \int\ddot q_{a_t}\,dz
    =0.
\end{equation}
At collapse, $q_{a_0}=p$ and the decoder output is constant and equal to $r_0$. Evaluating the expression of $L'_{\textrm{rec.}}(t)$ derived above at $t=0$, we obtain
\begin{equation*}
    \begin{aligned}
        L'_{\textrm{rec.}}(0)
        &=
        \mathbb E_Y\left[
            \ell_Y(r_0)\int\dot q_{a_0}\,dz
        \right]
        +
        \mathbb E_Y\left[
            \int p(z)\nabla_r\ell_Y(r_0)^\top(Az+u)\,dz
        \right]
        \\
        &=
        \mathbb E_Y[\nabla_r\ell_Y(r_0)]^\top(Am_0+u).
    \end{aligned}
\end{equation*}
Recall that $F(r)=\mathbb E_Y[\ell_Y(r)]$. For any fixed $\varepsilon>0$ and $\|r-r_0\|\leq\varepsilon$, we have by (H1) and (H3)
\begin{equation*}
        \|\nabla_r\ell_Y(r)\|
        \leq
        \|\nabla_r\ell_Y(r_0)\|
        +
        \varepsilon c_Ye^{\gamma\varepsilon}, 
        \qquad
        \|\nabla_r^2\ell_Y(r)\|_{\mathrm{op}}
        \leq 
        c_Ye^{\gamma\varepsilon}.
\end{equation*}
These bounds are integrable by (H3) and (H4). Together with the integrability of $\ell_Y(r_0)$ (H4), they ensure the integrability of $\ell_Y(r)$ in this
neighborhood and justify differentiating $F$ twice under the expectation, yielding
\begin{equation*}
    \nabla_r F(r_0)
    =
    \mathbb E_Y[\nabla_r\ell_Y(r_0)],
    \qquad
    H_F
    =
    \nabla_r^2F(r_0)
    =
    \mathbb E_Y[\nabla_r^2\ell_Y(r_0)].
\end{equation*}
Since $r_0$ minimizes $F$, we finally obtain $L'_{\textrm{rec.}}(0) = 0$.

Let us now evaluate the three contributions to $L''_{\textrm{rec.}}(0)$.
For the first term, since $\ell_Y(r_0)$ is independent of $z$, we have
\begin{equation*}
    \mathbb E_Y\left[
        \int\ddot q_{a_0}\ell_Y(r_0)\,dz
    \right]
    =
    \mathbb E_Y\left[
        \ell_Y(r_0)\int\ddot q_{a_0}\,dz
    \right]
    =0.
\end{equation*}
For the second term, substituting the expressions of
the derivatives gives
\begin{equation*}
    \begin{aligned}
        2\mathbb E_Y\left[
            \int\dot q_{a_0}\dot\ell_Y(r_0)\,dz
        \right]
        &=
        2\mathbb E_Y\left[
            \int
            \nabla_r\ell_Y(r_0)^\top(Az+u)
            \nabla_a q_{a_0}(z)^\top\eta(Y)\,dz
        \right]\\
        &=
        2\mathbb E_Y\left[
            \nabla_r\ell_Y(r_0)^\top A
            \left(
                \int z\nabla_a q_{a_0}(z)^\top\,dz
            \right)
            \eta(Y)
        \right],
    \end{aligned}
\end{equation*}
where the last equality follows from $\int\nabla_a q_{a_0}(z)\,dz=0$, obtained by differentiating the normalization condition with respect to $a$ by (H1) and (H2). Moreover, since
\begin{equation*}
    m(a)=\int zq_a(z)\,dz,
    \qquad
    \|z\|\|\nabla_a q_a(z)\|\leq\|z\|g(z),
\end{equation*}
where the RHS is integrable by (H2), differentiation under the integral sign is justified by (H1) and (H2), yielding
\begin{equation*}
    J_m
    =
    \left.\frac{\partial m(a)}{\partial a}\right|_{a=a_0}
    =
    \int z\nabla_a q_{a_0}(z)^\top\,dz.
\end{equation*}
Hence,
\begin{equation*}
    2
    \mathbb E_Y\left[
        \int \dot q_{a_0} \dot\ell_Y(r_0) \, dz
    \right]
    =
    2
    \mathbb E_Y\left[
        \nabla_r \ell_Y(r_0)^\top A J_m \eta(Y)
    \right].
\end{equation*}
Finally, for the third term, by independence of $Y$ and $Z$ at posterior collapse, we obtain
\begin{equation*}
    \begin{aligned}
        \mathbb E_Y\left[
            \int p(z)\ddot\ell_Y(r_0)\,dz
        \right]
        &=
        \mathbb E_{Y,Z\sim P_Y\otimes p}\left[
            (AZ+u)^\top
            \nabla_r^2\ell_Y(r_0)
            (AZ+u)
        \right]\\
        &=
        \mathbb E_{Z\sim p}\left[
            (AZ+u)^\top H_F(AZ+u)
        \right].
    \end{aligned}
\end{equation*}
The expectations above are finite by (H2), (H3) and (H4) and $\eta\in L^\infty(P_Y)$, which also justify the exchanges of integration.

Combining these three terms finally gives
\begin{equation*}
    L''_{\textrm{rec.}}(0)
    =
    \mathbb E_{Z\sim p}\left[
        (AZ+u)^\top H_F(AZ+u)
    \right]
    +
    2\mathbb E_Y\left[
        \nabla_r\ell_Y(r_0)^\top AJ_m\eta(Y)
    \right].
\end{equation*}

\subparagraph{Regularization term.}
Since $q_{a_0}=p$, $a_0$ is an interior minimizer of the KL divergence. Thus, by (H1), 
\begin{equation*}
    \left.
        \nabla_a\mathrm{KL}(q_a\|p)
    \right|_{a=a_0}
    =
    0.
\end{equation*}
Evaluating the derivatives of $L_{\textrm{reg.}}$ derived above at $t=0$, we obtain
\begin{equation*}
    L'_{\textrm{reg.}}(0)
    =
    0,
    \qquad
    L''_{\textrm{reg.}}(0)
    =
    \mathbb E_Y\left[
        \eta(Y)^\top H_{\mathrm{KL}}\eta(Y)
    \right],
\end{equation*}
where
\begin{equation*}
    H_{\mathrm{KL}}
    =
    \left.
        \nabla_a^2\mathrm{KL}(q_a\|p)
    \right|_{a=a_0}.
\end{equation*}

Finally, combining the reconstruction and regularization terms, we obtain $L'(0)=0$ and
\begin{equation*}
    L''(0)
    =
    \mathcal Q_\beta(\eta,A,u)
    =
    \mathcal Q^{\mathrm{rec}}(\eta,A,u)
    +
    \beta\mathcal Q^{\mathrm{KL}}(\eta),
\end{equation*}
with
\begin{equation*}
    \begin{aligned}
        \mathcal Q^{\mathrm{rec}}(\eta,A,u)
        &:=
        \mathbb E_{Z\sim p} \left[
            (AZ+u)^\top H_F(AZ+u)
        \right]
        +
        2\mathbb E_Y\left[
            \nabla_r \ell_Y(r_0)^\top A J_m\eta(Y)
        \right], \\
        \mathcal Q^{\mathrm{KL}}(\eta)
        &:=
        \mathbb E_Y\left[
            \eta(Y)^\top H_{\mathrm{KL}}\eta(Y)
        \right].
    \end{aligned}
\end{equation*}
Consequently,
\begin{equation*}
    L(t)
    =
    L(0)
    +\frac{t^2}{2}\mathcal Q_\beta(\eta,A,u)
    +R_\beta(t),
\end{equation*}
with
\begin{equation*}
    Q_\beta(\eta,A,u)
    = 
    \mathbb E_{Z\sim p} \left[
            (AZ+u)^\top H_F(AZ+u)
        \right]
        +
        2\mathbb E_Y\left[
            \nabla_r \ell_Y(r_0)^\top A J_m\eta(Y)
        \right]
        +
        \beta \mathbb E_Y\left[
            \eta(Y)^\top H_{\mathrm{KL}}\eta(Y)
        \right].
\end{equation*}

\paragraph{Uniform control of the remainder $R_\beta(t)$ in all directions $(\eta, A, u)$}
To control the remainder uniformly over sufficiently small and admissible perturbations, we seek to bound 
$
    |L''(tv)-L''(0)|
$ uniformly in $v \in [0,1]$. Unless stated otherwise, in this paragraph, $C>0$ denotes a constant that may change from one inequality to another but is independent of $(t,v,\eta,A,u)$. We consider $\rho(t) \leq \rho_0$, reducing $\rho_0$ if necessary so that $\rho_0 \leq 1$ and the closed ball of radius $\rho_0$ around $a_0$ is contained in the neighborhood given by (H1).

\subparagraph{Reconstruction term.}
Using the expression of $L''_{\textrm{rec.}}$ derived above, we have
\begin{equation*}
    \begin{aligned}
        L''_{\textrm{rec.}}(tv)-L''_{\textrm{rec.}}(0)
        &=
        \mathbb E_Y\left[
            \int
            \left(
                \ddot q_{a_{tv}}\ell_Y(r_{tv})
                -
                \ddot q_{a_0}\ell_Y(r_0)
            \right)dz
        \right]\\
        &\quad+
        2\mathbb E_Y\left[
            \int
            \left(
                \dot q_{a_{tv}}\dot\ell_Y(r_{tv})
                -
                \dot q_{a_0}\dot\ell_Y(r_0)
            \right)dz
        \right]\\
        &\quad+
        \mathbb E_Y\left[
            \int
            \left(
                q_{a_{tv}}\ddot\ell_Y(r_{tv})
                -
                p\ddot\ell_Y(r_0)
            \right)dz
        \right].
    \end{aligned}
\end{equation*}
We bound these three contributions separately. Dividing the first inequality in \cref{eq:general-beta-decoder-perturbation} by $|t|$ for $t \neq 0$ and using \cref{eq:general-beta-exponential-bound} at $tv$, since 
$
    \rho(tv) \leq \rho(t) \leq \rho_0
$, 
we obtain by (H2), uniformly in $v \in [0,1]$,
\begin{equation}
    \label{eq:general-beta-integral-bounds}
    \begin{aligned}
        \int g(z)\|Az+u\|\,dz
        \leq C(\|A\|_F+\|u\|),\qquad
        \int g(z)e^{\gamma|tv|\|Az+u\|}
        \|Az+u\|^2\,dz
        \leq C(\|A\|_F^2+\|u\|^2).
    \end{aligned}
\end{equation}

For the first contribution, by \cref{eq:general-beta-density-normalization} (H1 and H2), we have
\begin{equation*}
    \mathbb E_Y\left[
        \int
        \left(
            \ddot q_{a_{tv}}\ell_Y(r_{tv})
            -
            \ddot q_{a_0}\ell_Y(r_0)
        \right)dz
    \right]
    =
    \mathbb E_Y\left[
        \int\ddot q_{a_{tv}}
        \left(\ell_Y(r_{tv})-\ell_Y(r_0)\right)dz
    \right].
\end{equation*}
By \cref{eq:general-beta-likelihood-taylor,eq:general-beta-likelihood-hessian-bound} (H1 and H3), and using $|\dot\ell_Y(r_0)|\leq\|\nabla_r\ell_Y(r_0)\|\|Az+u\|$, we have
\begin{equation*}
    \begin{aligned}
        |\ell_Y(r_{tv})-\ell_Y(r_0)|
        \leq
        |tv|\|\nabla_r\ell_Y(r_0)\|\|Az+u\|
        +
        \frac{(tv)^2}{2}c_Y
        e^{\gamma|tv|\|Az+u\|}
        \|Az+u\|^2.
    \end{aligned}
\end{equation*}
Combining this inequality with \cref{eq:general-beta-density-bounds} (H2) and using $|tv|\|\eta(Y)\|\leq\rho(t)$, we obtain
\begin{equation*}
    \begin{aligned}
        |\ddot q_{a_{tv}}
        (\ell_Y(r_{tv})-\ell_Y(r_0))|
        \leq
        \rho(t)g(z)\|\eta(Y)\|
        \|\nabla_r\ell_Y(r_0)\|\|Az+u\|
        +
        \frac{\rho(t)^2}{2}g(z)c_Y
        e^{\gamma|tv|\|Az+u\|}\|Az+u\|^2.
    \end{aligned}
\end{equation*}
Integrating this inequality, using \cref{eq:general-beta-integral-bounds} (H2), the integrability of $c_Y$ (H3), and the Cauchy-Schwarz inequality in $L^2(P_Y)$ (H4), we obtain
\begin{equation*}
    \begin{aligned}
        \left|
            \mathbb E_Y\left[
                \int\ddot q_{a_{tv}}
                (\ell_Y(r_{tv})-\ell_Y(r_0))\,dz
            \right]
        \right|
        &\leq
        C\rho(t)\|\eta\|_{L^2}(\|A\|_F+\|u\|)
        +
        C\rho(t)^2(\|A\|_F^2+\|u\|^2) \\
        &\leq
        C\rho(t)
        \left(
            \|\eta\|_{L^2}^2+\|A\|_F^2+\|u\|^2
        \right),
    \end{aligned}
\end{equation*}
where the last inequality follows from $\rho(t)\leq1$
and $2ab\leq a^2+b^2$. 
For the second contribution, we write
\begin{equation*}
        \dot q_{a_{tv}}\dot\ell_Y(r_{tv})
        -
        \dot q_{a_0}\dot\ell_Y(r_0)
        =
        (\dot q_{a_{tv}}-\dot q_{a_0})
        \dot\ell_Y(r_0)
        +
        \dot q_{a_{tv}}
        (\dot\ell_Y(r_{tv})-\dot\ell_Y(r_0)).
\end{equation*}
By the fundamental theorem of calculus and
\cref{eq:general-beta-density-bounds}, we have
\begin{equation*}
    \begin{aligned}
        |\dot q_{a_{tv}}-\dot q_{a_0}|
        =
        \left|
            tv\int_0^1\ddot q_{a_{tvs}}\,ds
        \right|
        \leq
        |tv|g(z)\|\eta(Y)\|^2
        \leq
        \rho(t)g(z)\|\eta(Y)\|.
    \end{aligned}
\end{equation*}
Moreover, by
\cref{eq:general-beta-likelihood-taylor,eq:general-beta-likelihood-hessian-bound}, we obtain
\begin{equation*}
    |\dot\ell_Y(r_{tv})-\dot\ell_Y(r_0)|
    \leq
    |tv|c_Ye^{\gamma|tv|\|Az+u\|}
    \|Az+u\|^2.
\end{equation*}
Combining these bounds with
$|tv|\|\eta(Y)\|\leq\rho(t)$ gives
\begin{equation*}
    \begin{aligned}
        |\dot q_{a_{tv}}\dot\ell_Y(r_{tv})
        -
        \dot q_{a_0}\dot\ell_Y(r_0)|
        \leq
        \rho(t)g(z)\|\eta(Y)\|
        \|\nabla_r\ell_Y(r_0)\|\|Az+u\|
        +
        \rho(t)g(z)c_Y
        e^{\gamma|tv|\|Az+u\|}
        \|Az+u\|^2.
    \end{aligned}
\end{equation*}
Integrating this inequality and using
\cref{eq:general-beta-integral-bounds}, together with
(H3), (H4) and the Cauchy-Schwarz inequality, yields
\begin{equation*}
        \left|
            \mathbb E_Y\left[
                \int
                \left(
                    \dot q_{a_{tv}}\dot\ell_Y(r_{tv})
                    -
                    \dot q_{a_0}\dot\ell_Y(r_0)
                \right)dz
            \right]
        \right|
        \leq
        C\rho(t)
        \left(
            \|\eta\|_{L^2}^2
            +
            \|A\|_F^2
            +
            \|u\|^2
        \right).
\end{equation*}

For the third contribution, using the expression of
$\ddot\ell_Y$, we have
\begin{equation*}
    \begin{aligned}
        q_{a_{tv}}\ddot\ell_Y(r_{tv})
        -
        p\ddot\ell_Y(r_0)
        =
        (Az+u)^\top
        \left(
            q_{a_{tv}}(z)\nabla_r^2\ell_Y(r_{tv}(z))
            -
            p(z)\nabla_r^2\ell_Y(r_0)
        \right)
        (Az+u).
    \end{aligned}
\end{equation*}
For $0\leq\rho\leq\rho_0$, define
\begin{equation*}
    \Delta_\rho(Y,z)
    :=
    \sup_{\substack{
        \|a-a_0\|\leq\rho\\
        \|r-r_0\|\leq\rho(1+\|z\|)
    }}
    \left\|
        q_a(z)\nabla_r^2\ell_Y(r)
        -
        p(z)\nabla_r^2\ell_Y(r_0)
    \right\|_{\mathrm{op}}.
\end{equation*}
The supremum is measurable since, by continuity, it can
be taken over countable dense subsets of the corresponding
parameter balls.

By (H1) and $q_{a_0}=p$, we have
$\Delta_\rho(Y,z)\to0$ as $\rho\to0$ for almost every
$(Y,z)$. Moreover, by (H2) and (H3),
\begin{equation*}
    \Delta_\rho(Y,z)
    \leq
    g(z)c_Y
    \left(
        e^{\gamma\rho_0(1+\|z\|)}+1
    \right).
\end{equation*}
Consequently, by the choice of $\rho_0$ and
\cref{eq:general-beta-exponential-bound},
\begin{equation*}
    (1+\|z\|)^2\Delta_\rho(Y,z)
    \leq
    Cc_Ye^{c\|z\|}g(z),
\end{equation*}
where the right-hand side is integrable by (H2) and (H3).

Defining
\begin{equation*}
    \omega_{\mathrm{rec}}(\rho)
    :=
    \mathbb E_Y\left[
        \int
        (1+\|z\|)^2\Delta_\rho(Y,z)\,dz
    \right],
\end{equation*}
the dominated convergence theorem gives
$\omega_{\mathrm{rec}}(\rho)\to0$ as $\rho\to0$.

Since
$\|a_{tv}(Y)-a_0\|\leq\rho(t)$ 
and
$\|r_{tv}(z)-r_0\|\leq\rho(t)(1+\|z\|)$, we obtain
\begin{equation*}
    \begin{aligned}
        \left|
            \mathbb E_Y\left[
                \int
                \left(
                    q_{a_{tv}}\ddot\ell_Y(r_{tv})
                    -
                    p\ddot\ell_Y(r_0)
                \right)dz
            \right]
        \right|
        &\quad\leq
        \mathbb E_Y\left[
            \int
            \Delta_{\rho(t)}(Y,z)
            \|Az+u\|^2\,dz
        \right]\\
        &\quad\leq
        2\omega_{\mathrm{rec}}(\rho(t))
        \left(
            \|A\|_F^2+\|u\|^2
        \right).
    \end{aligned}
\end{equation*}

Combining the bounds on the three contributions gives
\begin{equation*}
    \begin{aligned}
        |L''_{\mathrm{rec.}}(tv)-L''_{\mathrm{rec.}}(0)|
        \leq
        C\rho(t)
        \left(
            \|\eta\|_{L^2}^2
            +
            \|A\|_F^2
            +
            \|u\|^2
        \right)
        +
        2\omega_{\mathrm{rec}}(\rho(t))
        \left(
            \|A\|_F^2+\|u\|^2
        \right),
    \end{aligned}
\end{equation*}
uniformly in $v\in[0,1]$.

\subparagraph{Regularization term.}
Using the expression of $L''_{\textrm{reg.}}$ derived above, we have
\begin{equation*}
    L''_{\textrm{reg.}}(tv)-L''_{\textrm{reg.}}(0)
    =
    \mathbb E_Y
    \left[
        \eta(Y)^\top
        \left(
            \nabla_a^2\mathrm{KL}(q_{a_{tv}}\|p)
            -
            H_{\mathrm{KL}}
        \right)
        \eta(Y)
    \right].
\end{equation*}
Define, for $0 \leq \rho \leq \rho_0$,
\begin{equation*}
    \omega_{\mathrm{KL}}(\rho)
    :=
    \sup_{\|a-a_0\|\leq\rho}
    \left\|
        \nabla_a^2\mathrm{KL}(q_a\|p)
        -
        H_{\mathrm{KL}}
    \right\|_{\mathrm{op}}.
\end{equation*}
By continuity of the KL Hessian at $a_0$ (H1), $\omega_{\mathrm{KL}}(\rho)\to0$ as $\rho\to0$. Since $\|a_{tv}(Y)-a_0\|\leq\rho(t)$ $P_Y$-a.s., Cauchy-Schwarz yields
\begin{equation*}
    |L''_{\textrm{reg.}}(tv)-L''_{\textrm{reg.}}(0)|
    \leq
    \omega_{\mathrm{KL}}(\rho(t))\|\eta\|_{L^2}^2,
\end{equation*}
uniformly in $v\in[0,1]$.

\subparagraph{Combining both terms.}
Finally, combining the reconstruction and regularization bounds
and defining
\begin{equation*}
    \omega_\beta(\rho)
    :=
    C\rho
    +
    2\omega_{\mathrm{rec}}(\rho)
    +
    \beta\omega_{\mathrm{KL}}(\rho),
\end{equation*}
we obtain, uniformly in $v\in[0,1]$,
\begin{equation*}
    |L''(tv)-L''(0)|
    \leq
    \omega_\beta(\rho(t))
    \left(
        \|\eta\|_{L^2}^2
        +
        \|A\|_F^2
        +
        \|u\|^2
    \right),
\end{equation*}
where $\omega_\beta(\rho)\to0$ as $\rho\to0$ and
$\omega_\beta$ is independent of the perturbation direction.
Using the integral expression of the remainder, we finally obtain
\begin{equation}
    \label{eq:uniform-remainder-bound}
    \begin{aligned}
        |R_\beta(t)|
        \leq
        t^2\int_0^1(1-v)|L''(tv)-L''(0)|\,dv
        \leq
        \frac{t^2}{2}\omega_\beta(\rho(t))
        \left(
            \|\eta\|_{L^2}^2
            +
            \|A\|_F^2
            +
            \|u\|^2
        \right).
    \end{aligned}
\end{equation}


\paragraph{Reduction of the quadratic form and identification of the critical $\beta$-threshold.} Now, we are looking for a condition on $\beta$ that leads the collapse to be either a saddle point or a local minimum. We propose to reduce the quadratic form by noting that we can minimize it over the decoder parameters. To do so, we develop the term below, 
\begin{equation*}
        \mathbb{E}_{Z\sim p}
        \left[(AZ+u)^\top H_F(AZ+u)\right]
        =
        \operatorname{Tr}(H_FA\Sigma_ZA^\top)
        +(Am_0+u)^\top H_F(Am_0+u).
\end{equation*}

\subparagraph{Bias reduction.} Since $H_F\succ0$, the term in $u$ is non-negative. Hence, the minimum of $\mathcal{Q}_\beta$ with respect to $u$ is attained at $u^\star(A)=-Am_0$.

\subparagraph{Weight matrix reduction.} Now fixing $\eta$ and substituting $u^\star$ in $\mathcal{Q}_\beta$, gives
\begin{equation*}
    \mathcal Q_\beta(\eta,A,u^\star)
    =
    \|H_F^{1/2}A\Sigma_Z^{1/2}\|_F^2
    +
    2
    \mathbb E_Y
    \left[
        \nabla_r\ell_Y(r_0)^\top AJ_m\eta(Y)
    \right]
    +
    \beta\mathcal Q^{\mathrm{KL}}(\eta).
\end{equation*}

Now, to identify a minimizer $A^\star$ for a fixed $\eta$, we aim to complete the square in $A$. Ideally, we would like to use the identity
\begin{equation*}
    \|X\|_F^2 
    + 
    2\langle X,B\rangle_F
    =
    \|X+B\|_F^2 
    - 
    \|B\|_F^2,
\end{equation*}
with $X=H_F^{1/2}A\Sigma_Z^{1/2}$. To this end, we need to express the cross term as a Frobenius inner product involving $X$. If $\Sigma_Z$ were invertible, we could simply write
\begin{equation*}
    A J_m
    =
    A \Sigma_Z^{1/2} \Sigma_Z^{-1/2} J_m
\end{equation*}
which would get us the minimum. However, since $\Sigma_Z$ may be singular, as in the Dirichlet case, we have to obtain an analogous factorization using its pseudo-inverse $\Sigma_Z^\dagger$ such that,
\begin{equation*}
    AJ_m
    =
    A\Sigma_Z^{1/2}(\Sigma_Z^\dagger)^{1/2}J_m.
\end{equation*}
Since $\Sigma_Z^{1/2}(\Sigma_Z^\dagger)^{1/2}$ is the orthogonal projection onto $\operatorname{Im}(\Sigma_Z)$, this factorization would hold provided that
\begin{equation*}
    \operatorname{Im}(J_m)
    \subseteq
    \operatorname{Im}(\Sigma_Z).
\end{equation*}
The reduced quadratic form would then depend on $A$ only through $A\Sigma_Z^{1/2}$, and the minimizer would be unique up to the addition of a matrix whose rows belong to $\ker(\Sigma_Z)$. Let's establish it. 

Let $v \in \ker(\Sigma_Z)$. By definition of the covariance matrix,
\begin{equation*}
    0
    =
    v^\top\Sigma_Zv
    =
    \mathbb E_{Z\sim p}
    \left[
        \left(v^\top(Z-m_0)\right)^2
    \right].
\end{equation*}
Hence, $v^\top(Z-m_0)=0$ $p$-a.s. Since $q_a\ll p$, this equality also holds $q_a$-a.s. for all admissible $a$. Taking the expectation under $q_a$ gives
\begin{equation*}
    v^\top(m(a)-m_0)=0.
\end{equation*}
Differentiating this identity at $a_0$, which is justified by (H1) and (H2), yields $v^\top J_m=0$. Consequently,
$
    \ker(\Sigma_Z)
    \subseteq
    \ker(J_m^\top).
$
Since $\Sigma_Z$ is symmetric, taking orthogonal complements gives
$
    \operatorname{Im}(J_m)
    \subseteq
    \operatorname{Im}(\Sigma_Z),
$
which yields the desired factorization.

To simplify the computation, we define
\begin{equation*}
    h(Y)
    :=
    H_F^{-1/2}\nabla_r\ell_Y(r_0),
    \qquad
    B_\eta
    :=
    \mathbb E_Y
    \left[
        h(Y)\eta(Y)^\top
    \right]
    J_m^\top,
\end{equation*}
and we can then rewrite the cross term as
\begin{equation*}
    \begin{aligned}
        \mathbb E_Y
        \left[
            \nabla_r\ell_Y(r_0)^\top AJ_m\eta(Y)
        \right]
        &=
        \mathbb E_Y
        \left[
            h(Y)^\top
            H_F^{1/2}A\Sigma_Z^{1/2}
            (\Sigma_Z^\dagger)^{1/2}J_m\eta(Y)
        \right]\\
        &=
        \left\langle
            H_F^{1/2}A\Sigma_Z^{1/2},
            B_\eta(\Sigma_Z^\dagger)^{1/2}
        \right\rangle_F.
    \end{aligned}
\end{equation*}
Completing the square then gives
\begin{equation*}
    \begin{aligned}
        \mathcal Q_\beta(\eta,A,u^\star)
        =
        \left\|
            H_F^{1/2}A\Sigma_Z^{1/2}
            +
            B_\eta(\Sigma_Z^\dagger)^{1/2}
        \right\|_F^2
        -
        \left\|
            B_\eta(\Sigma_Z^\dagger)^{1/2}
        \right\|_F^2
        +
        \beta\mathcal Q^{\mathrm{KL}}(\eta).
    \end{aligned}
\end{equation*}
Since only the first term depends on $A$ and is non-negative, we look for a matrix $A^\star$ such that
\begin{equation*}
    H_F^{1/2} A^\star \Sigma_Z^{1/2}
    =
    -B_\eta(\Sigma_Z^\dagger)^{1/2}.
\end{equation*}
Using the identity
$
    \Sigma_Z^\dagger\Sigma_Z^{1/2}
    =
    (\Sigma_Z^\dagger)^{1/2}
$,
we see that a minimizer is given by
\begin{equation*}
    A^\star
    =
    -H_F^{-1/2}B_\eta\Sigma_Z^\dagger.
\end{equation*}

\subparagraph{Reduced quadratic form.}
Minimizing over the decoder perturbations $(A,u)$ thus yields a quadratic form depending only on the encoder perturbation $\eta$,
\begin{equation*}
    \begin{aligned}
        \mathcal Q_\beta^\star(\eta)
        :=
        \min_{A,u}\mathcal Q_\beta(\eta,A,u)
        =
        \mathcal Q_\beta(\eta,A^\star,u^\star)
        =
        -
        \left\|
            B_\eta(\Sigma_Z^\dagger)^{1/2}
        \right\|_F^2
        +
        \beta\mathcal Q^{\mathrm{KL}}(\eta),
    \end{aligned}
\end{equation*}
where $u^\star=-A^\star m_0$.

\subparagraph{Identification of the critical $\beta$-threshold.}
By construction of the reduced quadratic form, we have
$\mathcal Q_\beta\succeq0$ if and only if
$\mathcal Q_\beta^\star\succeq0$.
Since $H_{\mathrm{KL}}\succ0$, for any nonzero admissible
perturbation $\eta$, we have
\begin{equation*}
    \mathcal Q_\beta^\star(\eta)\geq0
    \quad\Longleftrightarrow\quad
    \beta
    \geq
    \frac{
        \|B_\eta(\Sigma_Z^\dagger)^{1/2}\|_F^2
    }{
        \mathcal Q^{\mathrm{KL}}(\eta)
    }.
\end{equation*}
Requiring this inequality to hold for all admissible
perturbations yields the critical threshold
\begin{equation*}
    \beta_c
    :=
    \sup_{\substack{\eta\in L^\infty(P_Y)\\\eta\neq0}}
    \frac{
        \|B_\eta(\Sigma_Z^\dagger)^{1/2}\|_F^2
    }{
        \mathcal Q^{\mathrm{KL}}(\eta)
    },
\end{equation*}
so that
\begin{equation}
    \label{eq:quadratic-form-positivity}
    \mathcal Q_\beta\succeq0
    \quad\Longleftrightarrow\quad
    \mathcal Q_\beta^\star\succeq0
    \quad\Longleftrightarrow\quad
    \beta\geq\beta_c.
\end{equation}
We now show that this supremum is given by the expression in the theorem.

To compute this supremum, we introduce the normalized quantities
\begin{equation*}
    \widetilde\eta(Y)
    :=
    H_{\mathrm{KL}}^{1/2}\eta(Y),
    \qquad
    C_\eta
    :=
    \mathbb E_Y\left[
        h(Y)\widetilde\eta(Y)^\top
    \right].
\end{equation*}
By definition of $\widetilde\eta$ and $B_\eta$, we have
\begin{equation*}
    \mathcal Q^{\mathrm{KL}}(\eta)
    =
    \|\widetilde\eta\|_{L^2}^2,
    \qquad
    B_\eta
    =
    C_\eta H_{\mathrm{KL}}^{-1/2}J_m^\top.
\end{equation*}
Hence, using the definition of $M_Z$, we obtain
\begin{equation*}
    \begin{aligned}
        \|B_\eta(\Sigma_Z^\dagger)^{1/2}\|_F^2
        &=
        \operatorname{Tr}
        \left(
            B_\eta\Sigma_Z^\dagger B_\eta^\top
        \right)\\
        &=
        \operatorname{Tr}
        \left(
            C_\eta H_{\mathrm{KL}}^{-1/2}
            J_m^\top\Sigma_Z^\dagger J_m
            H_{\mathrm{KL}}^{-1/2}C_\eta^\top
        \right)\\
        &=
        \operatorname{Tr}
        \left(C_\eta M_Z C_\eta^\top\right).
    \end{aligned}
\end{equation*}
The critical threshold can therefore be rewritten as
\begin{equation*}
    \beta_c
    =
    \sup_{\substack{\eta\in L^\infty(P_Y)\\\eta\neq0}}
    \frac{
        \operatorname{Tr}(C_\eta M_Z C_\eta^\top)
    }{
        \|\widetilde\eta\|_{L^2}^2
    }.
\end{equation*}
Since $M_Z\succeq0$, we have
\begin{equation*}
    \operatorname{Tr}(C_\eta M_Z C_\eta^\top)
    \leq
    \lambda_{\max}(M_Z)\|C_\eta\|_F^2.
\end{equation*}
Moreover, by the Cauchy-Schwarz, for any unit vector $v$ and any component $\widetilde\eta_j$, we have
\begin{equation*}
    \begin{aligned}
        \left(
            \mathbb E_Y[
                v^\top h(Y)\widetilde\eta_j(Y)
            ]
        \right)^2
        &\leq
        \mathbb E_Y[(v^\top h(Y))^2]
        \mathbb E_Y[\widetilde\eta_j(Y)^2]\\
        &=
        v^\top M_Yv
        \mathbb E_Y[\widetilde\eta_j(Y)^2]\\
        &\leq
        \lambda_{\max}(M_Y)
        \mathbb E_Y[\widetilde\eta_j(Y)^2],
    \end{aligned}
\end{equation*}
where $M_Y=\mathbb E_Y[h(Y)h(Y)^\top]$. Taking the supremum over unit vectors $v$ and summing over $j$ yields
\begin{equation*}
    \|C_\eta\|_F^2
    \leq
    \lambda_{\max}(M_Y)
    \|\widetilde\eta\|_{L^2}^2.
\end{equation*}
Combining both inequalities gives
\begin{equation*}
    \beta_c
    \leq
    \lambda_{\max}(M_Z)\lambda_{\max}(M_Y).
\end{equation*}

To show that this upper bound is tight, let $e_Z$ and $e_Y$ be unit eigenvectors associated with the largest eigenvalues of $M_Z$ and $M_Y$, respectively. Assuming $\lambda_{\max}(M_Y)>0$, consider
\begin{equation*}
    \widetilde\eta^\star(Y)
    :=
    e_Z e_Y^\top h(Y).
\end{equation*}
For $\eta^\star=H_{\mathrm{KL}}^{-1/2}\widetilde\eta^\star$, we obtain
\begin{equation*}
    \begin{aligned}
        C_{\eta^\star}
        &=
        \mathbb E_Y[h(Y)h(Y)^\top]e_Ye_Z^\top\\
        &=
        M_Ye_Ye_Z^\top\\
        &=
        \lambda_{\max}(M_Y)e_Ye_Z^\top.
    \end{aligned}
\end{equation*}
Consequently,
\begin{equation*}
    \operatorname{Tr}
    \left(C_{\eta^\star}M_Z C_{\eta^\star}^\top\right)
    =
    \lambda_{\max}(M_Z)\lambda_{\max}(M_Y)^2,
\end{equation*}
and
\begin{equation*}
    \|\widetilde\eta^\star\|_{L^2}^2
    =
    \mathbb E_Y[(e_Y^\top h(Y))^2]
    =
    \lambda_{\max}(M_Y).
\end{equation*}
Hence,
\begin{equation*}
    \frac{
        \operatorname{Tr}
        (C_{\eta^\star}M_Z C_{\eta^\star}^\top)
    }{
        \|\widetilde\eta^\star\|_{L^2}^2
    }
    =
    \lambda_{\max}(M_Z)\lambda_{\max}(M_Y).
\end{equation*}
However, although $\eta^\star\in L^2(P_Y)$ by (H4), it need not belong to $L^\infty(P_Y)$. To obtain admissible perturbations, we consider the bounded truncations
\begin{equation*}
    \eta_N(Y)
    :=
    \eta^\star(Y)
    \mathbf 1_{\{\|\eta^\star(Y)\|\leq N\}}.
\end{equation*}
Since $\eta_N\in L^\infty(P_Y)$ and $a_0$ is an interior point of the variational parameter space, each $\eta_N$ defines an admissible perturbation for sufficiently small $|t|$. Moreover, $\eta_N \to \eta^\star$ in $L^2(P_Y)$ by the dominated convergence theorem hence 
$
    \widetilde\eta_N\to\widetilde\eta^\star
$ in $L^2(P_Y)$.
By the Cauchy-Schwarz and since $h\in L^2(P_Y)$ by (H4), we have
\begin{equation*}
    C_{\eta_N}\longrightarrow C_{\eta^\star},
    \qquad
    \|\widetilde\eta_N\|_{L^2}^2
    \longrightarrow
    \lambda_{\max}(M_Y)>0.
\end{equation*}
The corresponding quotient therefore converges to $\lambda_{\max}(M_Z)\lambda_{\max}(M_Y)$, which establishes sharpness over admissible perturbations. If $\lambda_{\max}(M_Y)=0$, the upper bound and the non-negativity of the quotient directly give $\beta_c=0$. We thus obtain
\begin{equation*}
    \beta_c
    =
    \lambda_{\max}(M_Z)\lambda_{\max}(M_Y).
\end{equation*}


\textbf{Saddle point when $\beta < \beta_c$.}
Assume $\beta<\beta_c$. By \cref{eq:quadratic-form-positivity}, there exists $\eta(Y)$ such that 
$
    \mathcal{Q}_\beta^\star(\eta) 
    = 
    \mathcal{Q}_\beta(\eta, A^\star, u^\star) < 0
$. Injecting it in the Taylor expansion, we get
\begin{equation*}
    L(t) - L(0) 
    = 
    \frac{t^2}{2} 
    \mathcal{Q}_\beta(\eta, A^\star, u^\star) 
    +
    o(t^2).
\end{equation*}
Hence, for $t \neq 0$ sufficiently small, $L(t) < L(0)$ and therefore collapse isn't a local minimum. Conversely, taking $(\eta=0,A=0,u\neq0)$ gives
\begin{equation*}
    \mathcal{Q}_\beta(0,0,u) = u^\top H_F u > 0
\end{equation*}
since $H_F \succ 0$ and by the same Taylor expansion argument above, we obtain $L(t)>L(0)$ for sufficiently small nonzero $t$. Therefore, collapse is a saddle point.

\paragraph{Local minimum when $\beta>\beta_c$.}
The uniform control of the remainder is already established in \cref{eq:uniform-remainder-bound}. It remains to prove coercivity modulo decoder directions invisible on the prior support, i.e. that on the restricted perturbation space $A|_{\ker(\Sigma_Z)}=0$, there exists a scalar $c_\beta>0$ such that
\begin{equation*}
    \mathcal Q_\beta(\eta,A,u)
    \geq
    c_\beta
    \left(
        \|\eta\|_{L^2}^2
        +
        \|A\|_F^2
        +
        \|u\|^2
    \right).
\end{equation*}

\textit{Coercivity of the quadratic form.}
By definition of $\beta_c$, we have
\begin{equation*}
    \|B_\eta(\Sigma_Z^\dagger)^{1/2}\|_F^2
    \leq
    \beta_c\mathcal{Q}^{\textrm{KL}}(\eta).
\end{equation*}
Hence, by the Cauchy-Schwarz inequality,
\begin{equation*}
    \begin{aligned}
        \left|
            \left\langle
                H_F^{1/2}A\Sigma_Z^{1/2},
                B_\eta(\Sigma_Z^\dagger)^{1/2}
            \right\rangle_F
        \right|
        &\leq
        \|H_F^{1/2}A\Sigma_Z^{1/2}\|_F
        \|B_\eta(\Sigma_Z^\dagger)^{1/2}\|_F\\
        &\leq
        \sqrt{\beta_c}
        \|H_F^{1/2}A\Sigma_Z^{1/2}\|_F
        \sqrt{\mathcal{Q}^{\textrm{KL}}(\eta)}.
    \end{aligned}
\end{equation*}
Denoting
\begin{equation*}
    x
    :=
    \|H_F^{1/2}A\Sigma_Z^{1/2}\|_F,
    \qquad
    y
    :=
    \sqrt{\beta\mathcal{Q}^{\textrm{KL}}(\eta)},
\end{equation*}
we obtain from the expression of the quadratic form
\begin{equation*}
    \mathcal{Q}_\beta(\eta,A,u)
    \geq
    x^2+y^2
    -
    2\sqrt{\frac{\beta_c}{\beta}}xy
    +
    (Am_0+u)^\top H_F(Am_0+u).
\end{equation*}
Since $2xy\leq x^2+y^2$ and $\beta>\beta_c$, we have
\begin{equation*}
    \mathcal{Q}_\beta(\eta,A,u)
    \geq
    \left(
        1-\sqrt{\frac{\beta_c}{\beta}}
    \right)
    (x^2+y^2)
    +
    (Am_0+u)^\top H_F(Am_0+u),
\end{equation*}
where $1-\sqrt{\beta_c/\beta}>0$.

Now, it remains to obtain a lower bound in terms of the
norms of the perturbations. However, to establish coercivity,
we must take into account that $\Sigma_Z$ can be singular
(see the Dirichlet case in \cite{dirichlet-beta-vae}).
Indeed, for any $A\neq0$ satisfying $A\Sigma_Z=0$,
setting $u=-Am_0$ gives $AZ+u=0$, $p$-a.s., which implies
$\mathcal{Q}_\beta(0,A,-Am_0)=0$ and therefore coercivity
cannot hold in these directions. Let $P$ denote the
orthogonal projection onto $\operatorname{Im}(\Sigma_Z)$.
Since $(I-P)(Z-m_0)=0$ $p$-a.s., we have
\begin{equation*}
    AZ+u
    =
    APZ+u+A(I-P)m_0,
    \qquad p\text{-a.s.}
\end{equation*}
The perturbations $(A,u)$ and $(AP,u+A(I-P)m_0)$ produce
the same decoder output $p$-a.s. and, by absolute continuity,
under all admissible variational posteriors. The projection
is continuous, so we may restrict $A$ to vanish on
$\ker(\Sigma_Z)$ without losing any objective values
near collapse, i.e. $A|_{\ker(\Sigma_Z)}=0$.

If $\Sigma_Z=0$, the restriction gives $A=0$, and coercivity
follows immediately from the bias and encoder terms.
Otherwise, since $H_F\succ0$, $H_{\mathrm{KL}}\succ0$
and $A=AP$, we obtain
\begin{equation*}
    \begin{aligned}
        x^2
        & =
        \|H_F^{1/2}A\Sigma_Z^{1/2}\|_F^2
        & \geq
        \lambda_{\min}(H_F)
        \lambda_{\min}^{+}(\Sigma_Z)
        \|A\|_F^2, \\
        y^2
        & =
        \beta\mathcal{Q}^{\textrm{KL}}(\eta)
        & \geq
        \beta\lambda_{\min}(H_{\mathrm{KL}})
        \|\eta\|_{L^2}^2,\\
    \end{aligned}
\end{equation*}
and
\begin{equation*}
    (Am_0+u)^\top H_F(Am_0+u)
    \geq
    \lambda_{\min}(H_F)\|Am_0+u\|^2,
\end{equation*}
where $\lambda_{\min}^{+}(\Sigma_Z)$ is the smallest
strictly positive eigenvalue of $\Sigma_Z$.
Moreover, by the triangle inequality,
\begin{equation*}
    \|u\|
    \leq
    \|Am_0+u\|+\|A\|_F\|m_0\|.
\end{equation*}
Squaring this inequality yields
\begin{equation*}
    \|u\|^2
    \leq
    2\|Am_0+u\|^2
    +
    2\|A\|_F^2\|m_0\|^2.
\end{equation*}
Hence, combining all the inequalities and the lower bounds,
we finally obtain that there exists $c_\beta>0$,
independent of the perturbation direction, such that
\begin{equation*}
    \mathcal{Q}_\beta(\eta,A,u)
    \geq
    c_\beta\left(
        \|\eta\|_{L^2}^2
        +
        \|A\|_F^2
        +
        \|u\|^2
    \right),
\end{equation*}
establishing coercivity on the restricted perturbation
space defined by $A|_{\ker(\Sigma_Z)}=0$
and $\eta\in L^\infty(P_Y)$.


Combining this lower bound with the Taylor expansion
and the uniform control of the remainder established in
\cref{eq:uniform-remainder-bound} yields
\begin{equation*}
    L(t)-L(0)
    \geq
    \frac{t^2}{2}
    \left(
        c_\beta-\omega_\beta(\rho(t))
    \right)
    \left(
        \|\eta\|_{L^2}^2
        +
        \|A\|_F^2
        +
        \|u\|^2
    \right).
\end{equation*}
Since $\omega_\beta(\rho)\to0$ as $\rho\to0$, this proves
strict local minimality on the restricted space for
sufficiently small perturbations and therefore local
minimality on the full space by the continuous projection
above.
At $\beta=\beta_c$, the second-order analysis is inconclusive
in general.
\end{proof}


\subsection{Proof of \cref{cor:f-divergence-threshold}: Threshold Rescaling for $f$-Divergences}
\label{app:f-divergences}

\begin{proof}[Proof of \cref{cor:f-divergence-threshold}.]
Consider an admissible perturbation $a_t(Y)=a_0+t\eta(Y)$,
with $\eta\in L^\infty(P_Y)$. For fixed $Y$, define
\begin{equation*}
    w_t:=\frac{dq_{a_t}}{dp},
    \qquad K_f(t):=\int f(w_t)\,dp.
\end{equation*}
At collapse, $w_0=1$ $p$-a.s. Since $q_{a_t}$ is a
probability distribution, $\int w_t\,dp=1$. We use the
assumed twice differentiability of the density ratio and
the validity of differentiation under the integral,
including for this normalization identity, to obtain
\begin{equation*}
    \int \dot w_t\,dp=0,
    \qquad \int \ddot w_t\,dp=0.
\end{equation*}

\paragraph{First- and second-order derivatives.}
Applying the chain rule gives
\begin{equation*}
    \begin{aligned}
        K_f'(t)&=\int f'(w_t)\dot w_t\,dp,\\
        K_f''(t)&=\int f''(w_t)\dot w_t^2\,dp
        +\int f'(w_t)\ddot w_t\,dp.
    \end{aligned}
\end{equation*}
Evaluating at $t=0$ and using the normalization identities,
we obtain
\begin{equation*}
    \begin{aligned}
        K_f'(0)&=f'(1)\int\dot w_0\,dp=0,\\
        K_f''(0)&=f''(1)\int\dot w_0^2\,dp
        +f'(1)\int\ddot w_0\,dp\\
        &=f''(1)\int\dot w_0^2\,dp.
    \end{aligned}
\end{equation*}
Since $w_0=1$, the log-derivative identity yields
\begin{equation*}
    \dot w_0(z)
    =\left.\nabla_a\log\frac{dq_a}{dp}(z)\right|_{a=a_0}^\top
    \eta(Y).
\end{equation*}
Consequently,
\begin{equation*}
    K_f''(0)=f''(1)\eta(Y)^\top\mathcal H_{\mathrm{KL}}\eta(Y),
\end{equation*}
where $H_{\mathrm{KL}}$ is the Fisher information matrix at $a_0$.
For the KL divergence, the generator $f(x)=x\log x$
satisfies $f''(1)=1$. Thus, $H_{\mathrm{KL}}=\mathcal I(a_0)$
and the Hessian of the $f$-divergence at collapse,
$H_{\mathcal D_f}:=\nabla_a^2\mathcal D_f(q_a,p)|_{a=a_0}$, satisfies
\begin{equation}
    \label{eq:f-divergence-hessian}
    H_{\mathcal D_f}=f''(1)H_{\mathrm{KL}}.
\end{equation}

\paragraph{Uniform remainder control.}
Let $H_f(a):=\nabla_a^2\mathcal D_f(q_a,p)$, so that
$H_f(a_0)=H_{\mathcal D_f}$. Taylor's formula with integral
remainder gives, after averaging over $Y$,
\begin{equation*}
    \begin{aligned}
        \mathbb E_Y[K_f(t)]
        &=\frac{t^2}{2}\mathbb E_Y
        [\eta^\top H_{\mathcal D_f}\eta]+R_f(t),\\
        R_f(t)&=t^2\mathbb E_Y\left[
            \int_0^1(1-v)\eta^\top
            [H_f(a_{tv})-H_f(a_0)]\eta\,dv
        \right].
    \end{aligned}
\end{equation*}
Writing $\rho=|t|\|\eta\|_{L^\infty}$, we obtain
\begin{equation*}
    |R_f(t)|\leq
    \frac{t^2}{2}\|\eta\|_{L^2}^2
    \sup_{\|a-a_0\|\leq\rho}
    \|H_f(a)-H_f(a_0)\|_{\mathrm{op}}.
\end{equation*}
By continuity of $H_f$ at $a_0$, the supremum tends to zero
as $\rho\to0$. This gives the uniform remainder control
required for the regularization term.

\paragraph{Rescaling of the critical threshold.}
The reconstruction term is unchanged, and hence
\begin{equation*}
    \mathcal Q_\beta^{(f)}(\eta,A,u)
    =\mathcal Q_{\beta f''(1)}^{(\mathrm{KL})}(\eta,A,u).
\end{equation*}
Since $f''(1)>0$, the spectral characterization and
coercivity arguments of \cref{thm:general-critical-beta},
together with the uniform remainder bounds, apply with
$\beta$ replaced by $\beta f''(1)$. In particular,
\begin{equation*}
    \mathcal Q_\beta^{(f)}\succeq0
    \iff \beta f''(1)\geq\beta_c^{(\mathrm{KL})}
    \iff \beta\geq\frac{\beta_c^{(\mathrm{KL})}}{f''(1)}.
\end{equation*}
The saddle-point and local-minimum regimes therefore
follow for $\beta<\beta_c^{(f)}$ and $\beta>\beta_c^{(f)}$,
respectively, where
\begin{equation*}
    \beta_c^{(f)}=\frac{\beta_c^{(\mathrm{KL})}}{f''(1)}.
\end{equation*}
At equality, the second-order analysis is inconclusive.
\end{proof}

\input{tables/f_divergence_generators}


\subsection{Proof of \cref{cor:vae-couples}: Explicit Latent and Likelihood Factors}
\label{app:explicit-factors}

In this subsection, we prove \cref{cor:vae-couples} by verifying the hypotheses of \cref{thm:collapsed-equilibria} and of \cref{thm:general-critical-beta} and we compute the latent and likelihood factors of $\beta_c$ reported in \cref{tab:spectral-factors}. 

\subsubsection{Hypothesis of \cref{thm:collapsed-equilibria}}
For each family, we first show that $\ell_Y(\cdot,r) \in L^1(P_Y)$ for all $r$ by exhibiting an integrable dominating function. Then, we prove that $F$ is finite, continuous (by the Dominated Convergence Theorem), strictly convex, and attains its unique minimum at $r_0$.

\paragraph{Gaussian family} Assume a fixed likelihood covariance $\Sigma \succ 0$ and 
$\mathbb{E}[\|Y\|^2] < \infty$. Let $r \in \mathbb{R}^d$ and 
consider a sequence $(r_n)_n$ converging to $r$. The negative 
log-likelihood is given by
\begin{equation*}
    \ell_Y(r)
    =
    \frac{1}{2}(Y-r)^\top \Sigma^{-1}(Y-r)
    + \frac{1}{2}\log\det(2\pi\Sigma).
\end{equation*}
Since $(r_n)_n$ is bounded, there exists $M > 0$ such that
$\|r_n\| \leq M$ for all $n$. Hence,
\begin{align*}
    |\ell_Y(r_n)|
    \leq \frac{1}{2}\|\Sigma^{-1}\|_{\mathrm{op}}
    \|Y-r_n\|^2
    + \frac{1}{2}|\log\det(2\pi\Sigma)| 
    \leq \|\Sigma^{-1}\|_{\mathrm{op}}
    \left(\|Y\|^2 + M^2\right)
    + \frac{1}{2}|\log\det(2\pi\Sigma)|
    =: g(Y).
\end{align*}
Since $g \in L^1(P_Y)$ and $\ell_Y(r_n) \to \ell_Y(r)$ point-wise by continuity, the Dominated Convergence Theorem yields $F$ is finite and continuous on $\mathbb{R}^d$. Let $\mu := \mathbb{E}[Y]$. By expanding the quadratic form and using $\mathbb{E}[Y-\mu]=0$, we obtain
\begin{align*}
    F(r)
    = 
    \frac{1}{2}
    \int_{\mathbb{R}^d}
    (y-r)^\top 
    \Sigma^{-1}
    (y-r)
    \,dP_Y(y)
    + 
    \frac{1}{2}\log\det(2\pi\Sigma) 
    = 
    F(\mu)
    + 
    \frac{1}{2}(r-\mu)^\top \Sigma^{-1}(r-\mu).
\end{align*}
Since $\Sigma^{-1} \succ 0$, $F$ is strictly convex and attains its unique minimum at
$
    r_0 = \mathbb{E}[Y]
$.

\paragraph{Poisson family}
Consider a product Poisson likelihood with log-rate vector $r \in \mathbb{R}^d$. Assume that $Y$ takes values in $\mathbb{N}^d$, that $\mathbb{E}[\|Y\|^2] < \infty$, and that every component of $\mu_Y := \mathbb{E}[Y]$ is strictly positive.
Let $(r_n)_n$ be a sequence converging to $r$. The negative log-likelihood is given by
\begin{equation*}
    \ell_Y(r)
    = \sum_{j=1}^d \left(e^{r_j} - Y_j r_j + \log(Y_j!)\right).
\end{equation*}
Since $(r_n)_n$ is bounded, there exists $M > 0$ such that $\|r_n\| \leq M$ for all $n$. Using the Cauchy-Schwarz inequality and the bound $0 \leq \log(k!) \leq k^2$ for all $k \in \mathbb{N}$, we obtain
\begin{align*}
    |\ell_Y(r_n)|
    \leq \sum_{j=1}^d e^{r_{n,j}} + |Y^\top r_n|
    + \sum_{j=1}^d \log(Y_j!) 
    \leq d e^M + M\|Y\| + \|Y\|^2 =: g(Y).
\end{align*}
Since $Y \in L^2(P_Y)$, we have $g \in L^1(P_Y)$. The same bound holds at $r$, so $\ell_Y(r) \in L^1(P_Y)$. Since $\ell_y(r_n) \to \ell_y(r)$ for every $y \in \mathbb{N}^d$ by continuity, the Dominated Convergence Theorem yields $F$ is finite and continuous on $\mathbb{R}^d$. Let $r_0 := \log \mu_Y$, where the logarithm is taken component-wise. Using $e^{r_{0,j}} = \mu_{Y,j}$, we obtain
\begin{align*}
    F(r) - F(r_0)
    = \sum_{j=1}^d \left(
        e^{r_j} - e^{r_{0,j}} - \mu_{Y,j}(r_j-r_{0,j})
    \right) 
    = \sum_{j=1}^d \mu_{Y,j} \left(
        e^{r_j-r_{0,j}} - 1 - (r_j-r_{0,j})
    \right).
\end{align*}
Since $t \mapsto e^t - 1 - t$ is strictly convex and uniquely minimized at $t=0$, and since $\mu_{Y,j}>0$ for every $j$, $F$ is strictly convex and attains its unique minimum at $r_0 = \log \mathbb{E}[Y]$.

\paragraph{Negative binomial family}
Following the implementation of expiMap by \citet{transcriptomic-nb-vae}, we consider a negative binomial likelihood that factorizes over the coordinates of $Y$ conditional on $Z$. In our setting, we assume a fixed dispersion parameter $\kappa>0$ shared across all coordinates and a conditional mean $\mu(r)=\exp(r)$, where $r\in\mathbb{R}^d$ and the exponential is taken componentwise.

Assume that $Y$ takes values in $\mathbb{N}^d$, that $\mathbb{E}[\|Y\|^2]<\infty$, and that every component of $\mu_Y:=\mathbb{E}[Y]$ is strictly positive. Let $r\in\mathbb{R}^d$ and consider a sequence $(r_n)_n$ converging to $r$. Defining $A(t):=\log(\kappa+e^t)$, the negative log-likelihood is given by
\begin{equation*}
    \ell_Y(r)
    = \sum_{j=1}^d \left(
        (Y_j+\kappa)A(r_j)-Y_jr_j
    \right) + C(Y),
    \text{ 
    where 
    }
    C(Y) := -\sum_{j=1}^d \left(
        \log\frac{\Gamma(Y_j+\kappa)}{\Gamma(\kappa)Y_j!}
        + \kappa\log\kappa
    \right).
\end{equation*}
By the classical recurrence relation for the Gamma function, $\Gamma(x+1)=x\Gamma(x)$ for all $x>0$, we obtain, for every $k\in\mathbb{N}$,
\begin{equation*}
    \left|\log\frac{\Gamma(k+\kappa)}{\Gamma(\kappa)k!}\right|
    = \left|\sum_{i=1}^k
    \log\left(1+\frac{\kappa-1}{i}\right)\right|
    \leq k|\log\kappa|,
\end{equation*}
since each factor $1+(\kappa-1)/i$ lies between $1$ and $\kappa$. Consequently,
$
    |C(Y)| \leq (\|Y\|_1+d\kappa)|\log\kappa|.
$

Since $(r_n)_n$ is bounded, there exists $M>0$ such that $\|r_n\|\leq M$ for all $n$. Let $B_M:=\max_{|t|\leq M}|A(t)|$, which is finite by continuity
of $A$. Hence,
\begin{align*}
    |\ell_Y(r_n)|
    \leq B_M(\|Y\|_1+d\kappa)+M\|Y\|_1+|C(Y)| 
    \leq (B_M+M+|\log\kappa|)(\|Y\|_1+d\kappa)
    =: g(Y).
\end{align*}
Since $Y\in L^2(P_Y)\subset L^1(P_Y)$, we have $g\in L^1(P_Y)$. The same bound holds at $r$, so $\ell_Y(r)\in L^1(P_Y)$. Moreover, since $\ell_y(r_n)\to\ell_y(r)$ point-wise by continuity, the Dominated Convergence Theorem yields $F$ is finite and continuous on $\mathbb{R}^d$.

Taking the expectation of the negative log-likelihood yields
$
    F(r)
    = \sum_{j=1}^d (\mu_{Y,j}+\kappa)A(r_j)
    - \mu_Y^\top r + \mathbb{E}[C(Y)].
$
Since
\begin{equation*}
    A''(t)=\frac{\kappa e^t}{(\kappa+e^t)^2}>0
    \qquad \forall t\in\mathbb{R},
\end{equation*}
$A$ is strictly convex. Moreover, since all coefficients $\mu_{Y,j}+\kappa$ are strictly positive, $F$ is a sum of strictly convex functions of the individual coordinates and an affine function, and is therefore strictly convex on
$\mathbb{R}^d$.

Let $r_0:=\log\mu_Y$, where the logarithm is taken component-wise. Using $A'(r_{0,j})=\mu_{Y,j}/(\kappa+\mu_{Y,j})$, we obtain
\begin{align*}
    F(r)-F(r_0)
    &= \sum_{j=1}^d \left[
        (\mu_{Y,j}+\kappa)\bigl(A(r_j)-A(r_{0,j})\bigr)
        - \mu_{Y,j}(r_j-r_{0,j})
    \right] \\
    &= \sum_{j=1}^d (\mu_{Y,j}+\kappa)\left[
        A(r_j)-A(r_{0,j})-A'(r_{0,j})(r_j-r_{0,j})
    \right].
\end{align*}
By the first-order characterization of strict convexity of $A$, each term in brackets is nonnegative and vanishes if and only if $r_j=r_{0,j}$. Consequently, $F(r)\geq F(r_0)$ for all $r\in\mathbb{R}^d$, with equality if and only if $r=r_0$.
Hence, $F$ attains its unique global minimum at $r_0=\log\mathbb{E}[Y]$.

\paragraph{Inversion of integrals at posterior collapse}
At posterior collapse, the reconstruction term is integrated with respect to $P_Y\otimes p$. Since the negative log-likelihood is nonnegative for the count likelihoods and bounded below by a constant for the Gaussian likelihood, Tonelli's theorem applies, after subtracting this lower bound in the Gaussian case, yielding
\begin{equation*}
    \mathbb{E}_Y\left[
        \mathbb{E}_{Z\sim p}[\ell_Y(WZ+b)]
    \right]
    =
    \mathbb{E}_{Z\sim p}[F(WZ+b)],
\end{equation*}
with both sides possibly taking the value $+\infty$. This completes the verification of the hypotheses of \cref{thm:collapsed-equilibria}.

\subsubsection{Hypothesis of \cref{thm:general-critical-beta}}

For each latent family, we verify the smoothness and domination conditions (H1) and (H2), together with $H_{\mathrm{KL}}\succ0$, and compute $M_Z$. For each likelihood, we establish the strict convexity of $F$, identify its minimizer $r_0$, verify the corresponding conditions in (H1), (H3) and (H4), together with $H_F\succ0$, and compute $M_Y$.

\subparagraph{(H1) Smoothness.}
The smoothness of the three negative log-likelihoods follows directly from their expressions derived above.

For the Gaussian, Dirichlet, Poisson and fixed-dispersion negative binomial distributions, the classical closed-form expressions of their densities and KL divergences show that the mappings $a\mapsto q_a(z)$ and $a\mapsto D_{\mathrm{KL}}(q_a\|p)$ are $\mathcal{C}^\infty$ in the interior of their respective parameter spaces, the former for almost every $z$. This establishes (H1).

\paragraph{(H2) Uniform domination of the latent densities and their derivatives.}

Let $\mathcal B$ be a sufficiently small closed ball centered at $a_0$ and contained in the interior of the variational parameter space. For each latent distribution, we first establish a uniform bound on the density and the first two derivatives of its logarithm over $\mathcal B$. We then construct a dominating function $g$ and verify that it admits a finite exponential moment.

To this end and to simplify the demonstration later, we use the log-derivative trick and an identity derived from it. Both are valid on the common support of the densities. We have
\begin{equation*}
    \nabla_a q_a(z)
    = q_a(z)\nabla_a\log q_a(z)
    \quad
    \text{ 
    and 
    }
    \quad
    \nabla_a^2 q_a(z)
    = q_a(z)\left(
        \nabla_a^2\log q_a(z)
        + \nabla_a\log q_a(z)
          \nabla_a\log q_a(z)^\top
    \right).
\end{equation*}
Consequently, since $\|vv^\top\|_{\mathrm{op}}=\|v\|^2$, the triangle inequality gives
\begin{equation}
    \label{eq:density-derivative-bound}
    \begin{aligned}
        q_a(z) + \|\nabla_a q_a(z)\|
        +
        \|\nabla_a^2 q_a(z)\|_{\mathrm{op}}
        \leq 
        q_a(z)\left(
            1
            +
            \|\nabla_a\log q_a(z)\|
            +
            \|\nabla_a\log q_a(z)\|^2
            +
            \|\nabla_a^2\log q_a(z)\|_{\mathrm{op}}
        \right) 
    \end{aligned}
\end{equation}

For each latent distribution, we now construct a nonnegative measurable function $g$ satisfying the uniform bound in (H2) and verify that
$
    \int e^{c\|z\|}g(z)\,dz<\infty
$
for some $c>0$. Throughout this paragraph, $C$ denotes a positive constant independent of $a\in\mathcal B$ and $z$, whose value may change from one inequality to another.

\paragraph{Gaussian.}
Let $q_a=\mathcal N(m,\Sigma)$, where $\Sigma\succ 0$.
By compactness of $\mathcal B$ and continuity of the norm,
trace and determinant, there exist $M,L,D>0$ such that,
uniformly over $a\in\mathcal B$,
\begin{equation*}
    \|m\|\leq M,
    \qquad
    \operatorname{tr}(\Sigma)\leq L,
    \qquad
    \det(\Sigma)\geq D.
\end{equation*}
Since $\Sigma\succ 0$, we have
$
    \lambda_{\min}(\Sigma^{-1})
    = \frac{1}{\lambda_{\max}(\Sigma)}
    \geq \frac{1}{\operatorname{tr}(\Sigma)}
    \geq \frac{1}{L}.
$
Hence,
\begin{align*}
    q_a(z)
    &= 
    \frac{1}{(2\pi)^{K/2}\sqrt{\det\Sigma}}
    \exp
    \left(
        -\frac12 (z-m)^\top \Sigma^{-1} (z-m)
    \right)  \\
    & \leq 
    C \exp\left(
        -\frac{\|z-m\|^2}{2L}
    \right) 
    && \text{(by the above bounds)} \\
    & \leq 
    C\exp\left(
        -\frac{\|z\|^2}{4L}
        +\frac{\|m\|^2}{2L}
    \right)
    && \text{(since $\|z\|^2\leq 2\|z-m\|^2+2\|m\|^2$)} \\
    & \leq 
    Ce^{-\tau\|z\|^2}
    &&\text{(since $\|m\|\leq M$)},
\end{align*}
where $\tau:=1/(4L)$. Moreover, the log-density is a quadratic polynomial in $z$ whose coefficients depend smoothly on $a$. By compactness of $\mathcal B$, their first and second derivatives are uniformly bounded. Hence,
\begin{equation*}
    \|\nabla_a\log q_a(z)\|
    +\|\nabla_a^2\log q_a(z)\|_{\mathrm{op}}
    \leq C(1+\|z\|^2).
\end{equation*}
Consequently,
\begin{align*}
    q_a(z)
    +
    \|\nabla_a q_a(z)\|
    +
    \|\nabla_a^2 q_a(z)\|_{\mathrm{op}} 
    &\leq 
    C q_a(z)(1+\|z\|^2)^2
    &&\text{(by the log-derivative identities)} \\
    &\quad\leq C(1+\|z\|^4)e^{-\tau\|z\|^2}
    &&\text{(by the density bound)} \\
    &\quad=:g(z).
\end{align*}
Finally, for every $c>0$, the function $t\mapsto (1+t^4)e^{ct-\frac{\tau}{2}t^2}$ is continuous on $[0,\infty)$ and vanishes at infinity, hence is bounded. Consequently,
\begin{align*}
    \int_{\mathbb R^K}e^{c\|z\|}g(z)\,dz
    = 
    C\int_{\mathbb R^K}(1+\|z\|^4)
    e^{c\|z\|-\tau\|z\|^2}\,dz 
    \leq C\int_{\mathbb R^K}
    e^{-\frac{\tau}{2}\|z\|^2}\,dz 
    <\infty.
\end{align*}

\paragraph{Dirichlet.}
Let $q_a=\operatorname{Dir}(a)$, where $a\in(0,\infty)^K$. By compactness of $\mathcal B$, there exists $\epsilon>0$ such that $a_j\geq 2\epsilon$ for every $j$ and every $a\in\mathcal B$.

On the relative interior of the simplex, letting $\mathrm B$ denote the multivariate beta function, we have
\begin{equation*}
    \log q_a(z)
    = -\log\mathrm B(a)
    +\sum_{j=1}^K(a_j-1)\log z_j.
\end{equation*}
Since $\log\mathrm B$ is smooth on $(0,\infty)^K$, its first two derivatives are bounded on $\mathcal B$. Hence, letting $u(z):=\sum_{j=1}^K|\log z_j|$, we obtain
\begin{align*}
    \|\nabla_a\log q_a(z)\|
    \leq C(1+u(z)),
    \quad 
    \text{ and }
    \quad 
    \|\nabla_a^2\log q_a(z)\|_{\mathrm{op}}
    \leq C.
\end{align*}
Consequently,
\begin{align*}
    q_a(z)+\|\nabla_a q_a(z)\|
    +\|\nabla_a^2q_a(z)\|_{\mathrm{op}}
    &\leq Cq_a(z)(1+u(z))^2
    &&\text{(by the log-derivative identities)} \\
    &\leq C(1+u(z))^2
    \prod_{j=1}^K z_j^{2\epsilon-1}
    &&\text{(since $a_j\geq 2\epsilon$ and $\mathcal B$ is compact)} \\
    &= C(1+u(z))^2e^{-\epsilon u(z)}
    \prod_{j=1}^K z_j^{\epsilon-1} \\
    &\leq Cq_{\epsilon\mathbf 1}(z)
    =:g(z),
\end{align*}
where the last inequality follows from the boundedness of $t\mapsto(1+t)^2e^{-\epsilon t}$ on $[0,\infty)$.

Finally, since $\|z\|\leq 1$ on the simplex, for every $c>0$,
\begin{align*}
    \int_{\Delta_{K-1}}e^{c\|z\|}g(z)\,dz
    \leq Ce^c\int_{\Delta_{K-1}}
    q_{\epsilon\mathbf 1}(z)\,dz 
    = Ce^c<\infty.
\end{align*}

\paragraph{Poisson.}
Let $q_a$ be a product of Poisson distributions with mean vector $a\in(0,\infty)^K$. By compactness of $\mathcal B$, there exist $\epsilon,\Lambda>0$ such that, uniformly over $a\in\mathcal B$,
$
    \epsilon\leq a_j\leq\Lambda,
    \text{ for }
     j=1,\ldots,K.
$
For every $z\in\mathbb N^K$, we have
\begin{equation*}
    \log q_a(z)
    =\sum_{j=1}^K\left(
        z_j\log a_j-a_j-\log(z_j!)
    \right).
\end{equation*}
Hence,
\begin{align*}
    \frac{\partial}{\partial a_j}\log q_a(z)
    =\frac{z_j}{a_j}-1
    \quad
    \text{ and }
    \quad
    \frac{\partial^2}{\partial a_i\partial a_j}\log q_a(z)
    =-\mathbf 1_{\{i=j\}}\frac{z_j}{a_j^2}.
\end{align*}
Since $a_j\geq\epsilon$, letting $u(z):=\sum_{j=1}^K z_j$, we obtain
$
    \|\nabla_a\log q_a(z)\|
    \leq 
    C(1+u(z)), 
    \|\nabla_a^2\log q_a(z)\|_{\mathrm{op}}
    \leq 
    Cu(z).
$
Moreover,
\begin{align*}
    \frac{q_a(z)}{q_{2\Lambda\mathbf 1}(z)}
    =
    \prod_{j=1}^K
    e^{2\Lambda-a_j}
    \left(\frac{a_j}{2\Lambda}\right)^{z_j} 
    &\leq 
    e^{2K\Lambda}\prod_{j=1}^K 2^{-z_j}
    &&\text{(since $a_j\leq\Lambda$)} \\
    &=
    e^{2K\Lambda}2^{-u(z)}.
\end{align*}
Consequently,
\begin{align*}
    q_a(z)+\|\nabla_a q_a(z)\|
    +
    \|\nabla_a^2q_a(z)\|_{\mathrm{op}} 
    &\leq Cq_a(z)(1+u(z))^2
    &&\text{(by the log-derivative identities)} \\
    &\leq C(1+u(z))^2 2^{-u(z)}
    q_{2\Lambda\mathbf 1}(z)
    &&\text{(by the above bound)} \\
    &\leq Cq_{2\Lambda\mathbf 1}(z)
    =:g(z),
\end{align*}
where the last inequality follows from the boundedness of $t\mapsto(1+t)^2 2^{-t}$ on $[0,\infty)$.

Finally, for every $c>0$,
\begin{align*}
    \sum_{z\in\mathbb N^K}e^{c\|z\|}g(z)
    &\leq C\sum_{z\in\mathbb N^K}
    e^{cu(z)}q_{2\Lambda\mathbf 1}(z)
    &&\text{(since $\|z\|\leq u(z)$)} \\
    &=C\prod_{j=1}^K
    \sum_{k=0}^{\infty}
    e^{-2\Lambda}\frac{(2\Lambda e^c)^k}{k!} \\
    &=C\exp\left(2K\Lambda(e^c-1)\right) 
    <\infty.
\end{align*}

\paragraph{Negative binomial.}
Let $q_a$ be a product of negative binomial distributions with mean vector $a\in(0,\infty)^K$ and fixed dispersion parameter $\kappa_Z>0$. As in the Poisson case, there exist $\epsilon,\Lambda>0$ such that $\epsilon\leq a_j\leq\Lambda$ for every $j$ and every $a\in\mathcal B$.

For every $z\in\mathbb N^K$, we have
\begin{equation*}
    \log q_a(z)
    =\sum_{j=1}^K\left(
        z_j\log a_j
        -(z_j+\kappa_Z)\log(\kappa_Z+a_j)
    \right)+h(z),
\end{equation*}
where $h(z)$ is independent of $a$. By compactness of $\mathcal B$, the first two derivatives of the log-mass function are therefore uniformly bounded by $C(1+\|z\|)$.

Moreover, since $t\mapsto t/(\kappa_Z+t)$ is increasing,
\begin{align*}
    q_a(z)
    \leq C\prod_{j=1}^K
    \frac{\Gamma(z_j+\kappa_Z)}{\Gamma(\kappa_Z)z_j!}
    \left(\frac{\Lambda}{\kappa_Z+\Lambda}\right)^{z_j} 
    = Cq_{\Lambda\mathbf 1}(z).
\end{align*}
Consequently,
\begin{align*}
    q_a(z)+\|\nabla_a q_a(z)\|
    +\|\nabla_a^2q_a(z)\|_{\mathrm{op}} 
    &\leq Cq_a(z)(1+\|z\|)^2
    &&\text{(by the log-derivative identities)} \\
    &\leq Cq_{\Lambda\mathbf 1}(z)(1+\|z\|)^2
    &&\text{(by the above bound)} \\
    &=:g(z).
\end{align*}
Finally, choosing $c>0$ such that $2c<\log(1+\kappa_Z/\Lambda)$, we obtain
\begin{align*}
    \sum_{z\in\mathbb N^K}e^{c\|z\|}g(z)
    &\leq C\sum_{z\in\mathbb N^K}
    e^{2c\|z\|}q_{\Lambda\mathbf 1}(z)
    &&\text{(since $(1+t)^2\leq Ce^{ct}$)} \\
    &\leq C\mathbb E_{q_{\Lambda\mathbf 1}}\left[
        e^{2c\sum_{j=1}^K Z_j}
    \right]
    &&\text{(since $\|z\|\leq\sum_{j=1}^K z_j$)} \\
    &= C\left(
        \frac{\kappa_Z}
        {\kappa_Z+\Lambda(1-e^{2c})}
    \right)^{K\kappa_Z}
    &&\text{(by the negative binomial MGF)} \\
    &<\infty.
\end{align*}

This establishes (H2) for all four latent distributions considered in the paper.

\subparagraph{(H3) Growth of the likelihood Hessian.}
We use the expressions of the negative log-likelihoods derived above.

\textit{Gaussian.}
Since the likelihood covariance $\Sigma_\varepsilon\succ 0$ is fixed,
$
    \|\nabla_r^2\ell_Y(r)\|_{\mathrm{op}}
    = \|\Sigma_\varepsilon^{-1}\|_{\mathrm{op}}.
$
Thus, (H3) holds with $\gamma=0$ and $c_Y=\|\Sigma_\varepsilon^{-1}\|_{\mathrm{op}}$.

\textit{Poisson.}
Since $r_0=\log\mu_Y$, we have
\begin{align*}
    \|\nabla_r^2\ell_Y(r)\|_{\mathrm{op}}
    = 
    \|\operatorname{diag}(e^r)\|_{\mathrm{op}} 
    = 
    \max_{1\leq j\leq d}e^{r_j} 
    = 
    \max_{1\leq j\leq d}\mu_{Y,j}e^{r_j-r_{0,j}} 
    \leq 
    \|\mu_Y\|_\infty e^{\|r-r_0\|}.
\end{align*}
Thus, (H3) holds with $\gamma=1$ and
$c_Y=\|\mu_Y\|_\infty$.

\textit{Negative binomial.}
Recall that $A(t)=\log(\kappa+e^t)$. For every
$t\in\mathbb R$,
\begin{equation*}
    A''(t)=\frac{\kappa e^t}{(\kappa+e^t)^2}
    \leq\frac14,
\end{equation*}
since $(\kappa+e^t)^2\geq 4\kappa e^t$. Hence,
\begin{align*}
    \|\nabla_r^2\ell_Y(r)\|_{\mathrm{op}}
    = 
    \max_{1\leq j\leq d}(Y_j+\kappa)A''(r_j) 
    \leq 
    \frac14(\|Y\|_\infty+\kappa).
\end{align*}
Thus, (H3) holds with $\gamma=0$ and $c_Y=\frac14(\|Y\|_\infty+\kappa)$.

In all three cases, $c_Y\in L^1(P_Y)$, since it is constant in the Gaussian and Poisson cases and $Y\in L^2(P_Y)$ in the negative binomial case. This establishes (H3).

\subparagraph{(H4) Integrability at the minimizer.}
We have already established that $\ell_Y(r)\in L^1(P_Y)$ for every $r\in\mathbb R^d$. In particular, $\ell_Y(r_0)\in L^1(P_Y)$.

Evaluating the gradients of the negative log-likelihoods at their respective minimizers yields
\begin{equation*}
    \nabla_r\ell_Y(r_0)
    =
    \begin{cases}
        \Sigma_\varepsilon^{-1}(\mu_Y-Y)
        &\text{(Gaussian)}, \\[6pt]
        \mu_Y-Y
        &\text{(Poisson)}, \\[6pt]
        \displaystyle
        \left(
            \frac{\kappa(\mu_{Y,j}-Y_j)}
            {\kappa+\mu_{Y,j}}
        \right)_{j=1}^d
        &\text{(Negative binomial)}.
    \end{cases}
\end{equation*}
Consequently, in all three cases, there exists a constant $C>0$ such that
$
    \|\nabla_r\ell_Y(r_0)\|
    \leq C\|\mu_Y-Y\|.
$
Hence,
\begin{align*}
    \int_{\mathbb R^d}
    \|\nabla_r\ell_y(r_0)\|^2\,dP_Y(y)
    \leq C^2\int_{\mathbb R^d}
    \|\mu_Y-y\|^2\,dP_Y(y) 
    = C^2\operatorname{tr}(\Sigma_Y) 
    <\infty,
\end{align*}
since $Y\in L^2(P_Y)$. This establishes (H4).

\paragraph{Positive definiteness of $H_F$ and $H_{\mathrm{KL}}$.}
Finally, it remains to verify whether the likelihood and latent Hessians are definite positive. For all three likelihoods, the expressions derived in (H3)
show that $\nabla_r^2\ell_Y(r_0)\succ 0$ $P_Y$-almost surely. Hence,
\begin{equation*}
    H_F=\mathbb E_Y[\nabla_r^2\ell_Y(r_0)]\succ 0.
\end{equation*}

Differentiating the KL divergences given in (H1) twice at $a_0$, we obtain
\begin{equation*}
    H_{\mathrm{KL}}=
    \begin{cases}
        \operatorname{diag}(1/a_{0,j})
        &\text{(Poisson)}, \\[4pt]
        \operatorname{diag}\left(
            \dfrac{\kappa_Z}{a_{0,j}(\kappa_Z+a_{0,j})}
        \right)
        &\text{(Negative binomial)},
    \end{cases}
\end{equation*}
which are both positive definite.

For the Gaussian family, the second directional derivative along any nonzero admissible mean and covariance perturbation $(v,U)$ is
\begin{equation*}
    v^\top\Sigma_Z^{-1}v
    +\frac12\|\Sigma_Z^{-1/2}U\Sigma_Z^{-1/2}\|_F^2>0.
\end{equation*}

For the Dirichlet family, using
\citet[Eq.~(36)]{dirichlet-beta-vae}, we have
\begin{align*}
    H_{\mathrm{KL}}
    = \operatorname{diag}\bigl(\psi_1(a_{0,j})\bigr)_{j=1}^K
    -\psi_1\left(\sum_{j=1}^K a_{0,j}\right)
    \mathbf 1\mathbf 1^\top 
    &= \nabla_a^2\log\mathrm B(a_0) \\
    &= \frac{\nabla_a^2\mathrm B(a_0)}{\mathrm B(a_0)}
    -\frac{\nabla_a\mathrm B(a_0)
    \nabla_a\mathrm B(a_0)^\top}{\mathrm B(a_0)^2} \\
    &= \mathbb E_p[\log Z\log Z^\top]
    -\mathbb E_p[\log Z]\mathbb E_p[\log Z]^\top \\
    &= \operatorname{Cov}_p(\log Z),
\end{align*}
where the fourth equality follows by differentiating
the integral defining $\mathrm B$ twice under the integral
sign, as justified by the bounds established in (H2).
Since no nonzero linear combination of the $\log Z_j$
is constant on the relative interior of the simplex,
we obtain $H_{\mathrm{KL}}\succ 0$.

\paragraph{Computation of the spectral factors.}
We now derive the expressions reported in
\cref{tab:spectral-factors}.

\subparagraph{Likelihood factor.}
Let $D_Y:=\operatorname{diag}(\mu_Y)$ and $\Sigma_Y:=\operatorname{Cov}(Y)$. Using the expressions derived in the verification of (H3) and (H4), we obtain
\begin{equation*}
    H_F^{-1/2}\nabla_r\ell_Y(r_0)
    = V^{-1/2}(\mu_Y-Y),
    \qquad
    V=
    \begin{cases}
        \Sigma_\varepsilon &\text{(Gaussian)},\\
        D_Y &\text{(Poisson)},\\
        D_Y+D_Y^2/\kappa &\text{(Negative binomial)}.
    \end{cases}
\end{equation*}
Consequently,
\begin{equation*}
    M_Y=V^{-1/2}\Sigma_Y V^{-1/2}.
\end{equation*}
By similarity,
$\lambda_{\max}(M_Y)=\lambda_{\max}(V^{-1}\Sigma_Y)$.
In particular, for $\Sigma_\varepsilon=\sigma^2 I$,
we recover $\lambda_{\max}(M_Y)=\lambda_{\max}(\Sigma_Y)/\sigma^2$.

\subparagraph{Latent factor.}
For Gaussian latents with fixed covariance, Poisson and negative binomial latents, we have $J_m=I$ and $H_{\mathrm{KL}}=\Sigma_Z^{-1}$. Hence, $M_Z=I$. For Gaussian latents with learned covariance, $J_m=(I\;\;0)$ and the block-diagonal structure of $H_{\mathrm{KL}}$ yields $M_Z=\operatorname{diag}(I,0)$. Thus, $\lambda_{\max}(M_Z)=1$ in all three cases.

For the symmetric Dirichlet prior $a_0=\alpha\mathbf 1$, let $P:=I-\mathbf 1\mathbf 1^\top/K$. Using the $H_{KL}$ expression in \citet{dirichlet-beta-vae}, we have
\begin{equation*}
    J_m=\frac{P}{K\alpha},
    \qquad
    \Sigma_Z^\dagger=K(K\alpha+1)P,
    \qquad
    H_{\mathrm{KL}}
    =\psi_1(\alpha)I
    -\psi_1(K\alpha)\mathbf 1\mathbf 1^\top.
\end{equation*}
Since $P^2=P$ and $H_{\mathrm{KL}}^{-1/2}P=P/\sqrt{\psi_1(\alpha)}$, we obtain
\begin{equation*}
    M_Z=\frac{K\alpha+1}{K\alpha^2\psi_1(\alpha)}P,
    \qquad
    \lambda_{\max}(M_Z)
    =\frac{K\alpha+1}{K\alpha^2\psi_1(\alpha)}.
\end{equation*}
Combining both spectral factors yields the critical thresholds for all twelve latent-likelihood pairs. This completes the proof of \cref{cor:vae-couples}.

%% file: tables/f_divergence_generators.tex
\begin{table}[htbp!]
    \centering
    \caption{Generators, second derivatives, strict convexity conditions and threshold rescaling factors for common $f$-divergences.}
    \label{tab:f-divergences}
    \renewcommand{\arraystretch}{1.8}
    \setlength{\tabcolsep}{5pt}
    \small
    \begin{tabular*}{\columnwidth}{@{\extracolsep{\fill}}lccccc@{}}
        \toprule
        \textbf{Divergence}
        & $f(t)$
        & $f''(t)$
        & \textbf{Strict convexity}
        & $f''(1)$
        & $1/f''(1)$ \\
        \midrule

        $\mathrm{KL}(q\|p)$
        (reverse)
        & $t\log t$
        & $t^{-1}$
        & Always
        & $1$
        & $1$ \\

        $\mathrm{KL}(p\|q)$
        (forward)
        & $-\log t$
        & $t^{-2}$
        & Always
        & $1$
        & $1$ \\

        General $\chi^n$
        & $t^n-1$
        & $n(n-1)t^{n-2}$
        & $n<0$ or $n>1$
        & $n(n-1)$
        & $\frac{1}{n(n-1)}$ \\

        Hellinger $\alpha$
        & $\frac{t^\alpha-1}{\alpha-1}$
        & $\alpha t^{\alpha-2}$
        & $\alpha>0,\ \alpha\neq1$
        & $\alpha$
        & $\frac{1}{\alpha}$ \\

        Pearson $\chi^2$
        & $(t-1)^2$
        & $2$
        & Always
        & $2$
        & $\frac{1}{2}$ \\

        Jensen-Shannon
        & $\frac{1}{2}\left[
            t\log t-(t+1)\log\frac{t+1}{2}
          \right]$
        & $\frac{1}{2t(t+1)}$
        & Always
        & $\frac{1}{4}$
        & $4$ \\

        Squared Hellinger
        & $(\sqrt{t}-1)^2$
        & $\frac{1}{2t^{3/2}}$
        & Always
        & $\frac{1}{2}$
        & $2$ \\

        \bottomrule
    \end{tabular*}
\end{table}

%% file: appendices/llm_declaration.tex
\section{LLM Usage}
ChatGPT and Codex (OpenAI) assisted in improving the manuscript’s language and notation, implementing the code, and refining and checking the mathematical proofs. The authors carefully reviewed and revised all AI-generated content and assume full responsibility for the originality and scientific integrity of this work.

%% file: example_paper.bib
@article{poisson-vae,
  title={Poisson variational autoencoder},
  author={Vafaii, Hadi and Galor, Dekel and Yates, Jacob L},
  journal={Advances in Neural Information Processing Systems},
  volume={37},
  pages={44871--44906},
  year={2024}
}

@inproceedings{nb-vae,
  title={Negative binomial variational autoencoders for overdispersed latent modeling},
  author={Zhang, Yixuan and Sheng, Jinhao and Zhang, Wenxin and Kong, Quyu and Zhou, Feng},
  booktitle={Proceedings of the IEEE/CVF Conference on Computer Vision and Pattern Recognition},
  pages={16289--16298},
  year={2026}
}

@article{sicks-glm-vae,
  title={A generalised linear model framework for {$\beta$}-variational autoencoders based on exponential dispersion families},
  author={Sicks, Robert and Korn, Ralf and Schwaar, Stefanie},
  journal={Journal of Machine Learning Research},
  volume={22},
  number={233},
  pages={1--41},
  year={2021}
}

@article{linear-posterior-wang,
  title={Posterior collapse of a linear latent variable model},
  author={Wang, Zihao and Ziyin, Liu},
  journal={Advances in Neural Information Processing Systems},
  volume={35},
  pages={37537--37548},
  year={2022}
}

@article{tipping-and-bishop-ppca,
  title={Probabilistic principal component analysis},
  author={Tipping, Michael E and Bishop, Christopher M},
  journal={Journal of the Royal Statistical Society Series B: Statistical Methodology},
  volume={61},
  number={3},
  pages={611--622},
  year={1999},
  publisher={Oxford University Press}
}

@article{lucas-dontblameelbo,
  title={Don't blame the elbo! a linear vae perspective on posterior collapse},
  author={Lucas, James and Tucker, George and Grosse, Roger B and Norouzi, Mohammad},
  journal={Advances in neural information processing systems},
  volume={32},
  year={2019}
}

@article{dirichlet-beta-vae,
  title={A Critical {$\beta$}-Scale for Posterior Collapse in Dirichlet {$\beta$}-{VAE}s},
  author={Doutsas, Delphine and Figliuzzi, Bruno},
  journal={Advances in neural information processing systems},
  volume={},
  year={2026}
}

@misc{vae-kingma-intro-2019,
  title={An introduction to variational autoencoders. Found. Trends. Mach. Learn. 12 (4): 307--392},
  author={Kingma, DP and Welling, M},
  year={2019}
}

@inproceedings{rezende-vae,
  title={Stochastic backpropagation and approximate inference in deep generative models},
  author={Rezende, Danilo Jimenez and Mohamed, Shakir and Wierstra, Daan},
  booktitle={International conference on machine learning},
  pages={1278--1286},
  year={2014},
  organization={PMLR}
}

@article{kingma-welling-vae,
  title={Auto-encoding variational bayes},
  author={Kingma, Diederik P and Welling, Max},
  journal={arXiv preprint arXiv:1312.6114},
  year={2013}
}

@article{burgess-beta-vae,
  title={Understanding disentangling in {$\beta$}-VAE},
  author={Burgess, Christopher P and Higgins, Irina and Pal, Arka and Matthey, Loic and Watters, Nick and Desjardins, Guillaume and Lerchner, Alexander},
  journal={arXiv preprint arXiv:1804.03599},
  year={2018}
}

@inproceedings{higgins-beta-vae,
  title={beta-vae: Learning basic visual concepts with a constrained variational framework},
  author={Higgins, Irina and Matthey, Loic and Pal, Arka and Burgess, Christopher and Glorot, Xavier and Botvinick, Matthew and Mohamed, Shakir and Lerchner, Alexander},
  booktitle={International conference on learning representations},
  year={2017}
}

@inproceedings{alemi-fixing-broken-elbo,
  title={Fixing a broken ELBO},
  author={Alemi, Alexander and Poole, Ben and Fischer, Ian and Dillon, Joshua and Saurous, Rif A and Murphy, Kevin},
  booktitle={International conference on machine learning},
  pages={159--168},
  year={2018},
  organization={PMLR}
}

@inproceedings{surgery-elbo,
  title={Elbo surgery: yet another way to carve up the variational evidence lower bound},
  author={Hoffman, Matthew D and Johnson, Matthew J},
  booktitle={Workshop in advances in approximate Bayesian inference, NIPS},
  volume={1},
  year={2016}
}

@article{chen-isolating-source-of-disen,
  title={Isolating sources of disentanglement in variational autoencoders},
  author={Chen, Ricky TQ and Li, Xuechen and Grosse, Roger B and Duvenaud, David K},
  journal={Advances in neural information processing systems},
  volume={31},
  year={2018}
}

@article{achille-and-saotto,
  title={Emergence of invariance and disentanglement in deep representations},
  author={Achille, Alessandro and Soatto, Stefano},
  journal={Journal of Machine Learning Research},
  volume={19},
  number={50},
  pages={1--34},
  year={2018}
}

@article{taming-vaes,
  title={Taming vaes},
  author={Rezende, Danilo Jimenez and Viola, Fabio},
  journal={arXiv preprint arXiv:1810.00597},
  year={2018}
}

@inproceedings{dang-conditional-hierachical-beta-vae,
  title={Beyond vanilla variational autoencoders: Detecting posterior collapse in conditional and hierarchical variational autoencoders},
  author={Dang, Hien and Tran, Tho-Huu and Nguyen, Tan and Ho, Nhat},
  booktitle={International Conference on Learning Representations},
  year={2024}
}

@inproceedings{ichikawa-training-dynamics-linear-gaussian-vae,
  title={Learning dynamics in linear vae: Posterior collapse threshold, superfluous latent space pitfalls, and speedup with kl annealing},
  author={Ichikawa, Yuma and Hukushima, Koji},
  booktitle={International Conference on Artificial Intelligence and Statistics},
  pages={1936--1944},
  year={2024},
  organization={PMLR}
}

@article{ichikawa-high-dimensional-collapse,
  title={High-dimensional asymptotics of VAEs: threshold of posterior collapse and dataset-size dependence of rate-distortion curve},
  author={Ichikawa, Yuma and Hukushima, Koji},
  journal={Journal of Statistical Mechanics: Theory and Experiment},
  volume={2025},
  number={7},
  pages={073402},
  year={2025},
  publisher={IOP Publishing}
}

@article{joo-dirichlet-vae,
  title={Dirichlet variational autoencoder},
  author={Joo, Weonyoung and Lee, Wonsung and Park, Sungrae and Moon, Il-Chul},
  journal={Pattern Recognition},
  volume={107},
  pages={107514},
  year={2020},
  publisher={Elsevier}
}

@article{mantripragada-hyperspectral-dirihchlet-latent-vae,
  title={Hyperspectral pixel unmixing with latent dirichlet variational autoencoder},
  author={Mantripragada, Kiran and Qureshi, Faisal Z},
  journal={IEEE Transactions on Geoscience and Remote Sensing},
  volume={62},
  pages={1--12},
  year={2024},
  publisher={IEEE}
}

@inproceedings{beta-vae-controller,
  title={Effective-Dimension Control of $\beta$ in Dirichlet $\beta$-VAE for Blind Hyperspectral Unmixing},
  author={Doutsas, Delphine and Figliuzzi, Bruno},
  booktitle={Proceedings of the IEEE/CVF Conference on Computer Vision and Pattern Recognition (MORSE Workshop)},
  pages={7762--7771},
  year={2026}
}

@article{srivastava-topic-modelling-vae,
  title={Autoencoding variational inference for topic models},
  author={Srivastava, Akash and Sutton, Charles},
  journal={arXiv preprint arXiv:1703.01488},
  year={2017}
}

@article{svensson-ldvae-scrna,
  title={Interpretable factor models of single-cell RNA-seq via variational autoencoders},
  author={Svensson, Valentine and Gayoso, Adam and Yosef, Nir and Pachter, Lior},
  journal={Bioinformatics},
  volume={36},
  number={11},
  pages={3418--3421},
  year={2020},
  publisher={Oxford University Press}
}

@article{f-divergence,
  title={F-divergence variational inference},
  author={Wan, Neng and Li, Dapeng and Hovakimyan, Naira},
  journal={Advances in neural information processing systems},
  volume={33},
  pages={17370--17379},
  year={2020}
}

@article{wang-latent-non-identifiabilty-collapse,
  title={Posterior collapse and latent variable non-identifiability},
  author={Wang, Yixin and Blei, David and Cunningham, John P},
  journal={Advances in neural information processing systems},
  volume={34},
  pages={5443--5455},
  year={2021}
}

@article{lagging-inference-in-vae,
  title={Lagging inference networks and posterior collapse in variational autoencoders},
  author={He, Junxian and Spokoyny, Daniel and Neubig, Graham and Berg-Kirkpatrick, Taylor},
  journal={arXiv preprint arXiv:1901.05534},
  year={2019}
}

@inproceedings{dai-usual-supsect,
  title={The usual suspects? Reassessing blame for VAE posterior collapse},
  author={Dai, Bin and Wang, Ziyu and Wipf, David},
  booktitle={International conference on machine learning},
  pages={2313--2322},
  year={2020},
  organization={PMLR}
}

@inproceedings{lipschitz-decoder-vae,
  title={Controlling posterior collapse by an inverse lipschitz constraint on the decoder network},
  author={Kinoshita, Yuri and Oono, Kenta and Fukumizu, Kenji and Yoshida, Yuichi and Maeda, Shin-ichi},
  booktitle={International Conference on Machine Learning},
  pages={17041--17060},
  year={2023},
  organization={PMLR}
}

@inproceedings{yacoby-collapse-can-be-global-minima,
  title={Characterizing and avoiding problematic global optima of variational autoencoders},
  author={Yacoby, Yaniv and Pan, Weiwei and Doshi-Velez, Finale},
  booktitle={Symposium on Advances in Approximate Bayesian Inference},
  pages={1--17},
  year={2020},
  organization={PMLR}
}

@inproceedings{bowman-first-collapse-vae,
  title={Generating sentences from a continuous space},
  author={Bowman, Samuel and Vilnis, Luke and Vinyals, Oriol and Dai, Andrew and Jozefowicz, Rafal and Bengio, Samy},
  booktitle={Proceedings of the 20th SIGNLL conference on computational natural language learning},
  pages={10--21},
  year={2016}
}

@inproceedings{camuto-towards-better-und-vaes,
  title={Towards a theoretical understanding of the robustness of variational autoencoders},
  author={Camuto, Alexander and Willetts, Matthew and Roberts, Stephen and Holmes, Chris and Rainforth, Tom},
  booktitle={International Conference on Artificial Intelligence and Statistics},
  pages={3565--3573},
  year={2021},
  organization={PMLR}
}

@inproceedings{kumar-poole-approx-elbo,
  title={On Implicit Regularization in $\beta$-VAEs},
  author={Kumar, Abhishek and Poole, Ben},
  booktitle={International Conference on Machine Learning},
  pages={5480--5490},
  year={2020},
  organization={PMLR}
}

@article{takida-oversmoothing,
  title={Preventing oversmoothing in VAE via generalized variance parameterization},
  author={Takida, Yuhta and Liao, Wei-Hsiang and Lai, Chieh-Hsin and Uesaka, Toshimitsu and Takahashi, Shusuke and Mitsufuji, Yuki},
  journal={Neurocomputing},
  volume={509},
  pages={137--156},
  year={2022},
  publisher={Elsevier}
}

@article{li-collapse-phase-transition,
  title={Posterior collapse as a phase transition in variational autoencoders},
  author={Li, Zhen and Zhang, Fan and Zhang, Zheng and Chen, Yu},
  journal={Physica A: Statistical Mechanics and its Applications},
  volume={683},
  pages={131228},
  year={2026},
  publisher={Elsevier}
}

@article{kl-replaced-by-jensen,
  title={Constraining variational inference with geometric jensen-shannon divergence},
  author={Deasy, Jacob and Simidjievski, Nikola and Li{\'o}, Pietro},
  journal={Advances in Neural Information Processing Systems},
  volume={33},
  pages={10647--10658},
  year={2020}
}

@article{kl-replaced-by-cauchy,
  title={Cauchy--Schwarz regularized autoencoder},
  author={Tran, Linh and Pantic, Maja and Deisenroth, Marc Peter},
  journal={Journal of Machine Learning Research},
  volume={23},
  number={115},
  pages={1--37},
  year={2022}
}

@article{kl-replaced-general-inference,
  title={An optimization-centric view on Bayes' rule: Reviewing and generalizing variational inference},
  author={Knoblauch, Jeremias and Jewson, Jack and Damoulas, Theodoros},
  journal={Journal of Machine Learning Research},
  volume={23},
  number={132},
  pages={1--109},
  year={2022}
}

@inproceedings{cyclical-kl-annealing,
  title={Cyclical annealing schedule: A simple approach to mitigating kl vanishing},
  author={Fu, Hao and Li, Chunyuan and Liu, Xiaodong and Gao, Jianfeng and Celikyilmaz, Asli and Carin, Lawrence},
  booktitle={Proceedings of the 2019 Conference of the North American Chapter of the Association for Computational Linguistics: Human Language Technologies, Volume 1 (Long and Short Papers)},
  pages={240--250},
  year={2019}
}

@inproceedings{control-vae,
  title={Controlvae: Controllable variational autoencoder},
  author={Shao, Huajie and Yao, Shuochao and Sun, Dachun and Zhang, Aston and Liu, Shengzhong and Liu, Dongxin and Wang, Jun and Abdelzaher, Tarek},
  booktitle={International conference on machine learning},
  pages={8655--8664},
  year={2020},
  organization={PMLR}
}

@inproceedings{avoiding-collapse-skip-connections,
  title={Avoiding latent variable collapse with generative skip models},
  author={Dieng, Adji B and Kim, Yoon and Rush, Alexander M and Blei, David M},
  booktitle={The 22nd International Conference on Artificial Intelligence and Statistics},
  pages={2397--2405},
  year={2019},
  organization={PMLR}
}

@article{transcriptomic-nb-vae,
  title={Biologically informed deep learning to query gene programs in single-cell atlases},
  author={Lotfollahi, Mohammad and Rybakov, Sergei and Hrovatin, Karin and Hediyeh-Zadeh, Soroor and Talavera-L{\'o}pez, Carlos and Misharin, Alexander V and Theis, Fabian J},
  journal={Nature Cell Biology},
  volume={25},
  number={2},
  pages={337--350},
  year={2023},
  publisher={Nature Publishing Group UK, London}
}

@article{hellinger-alpha,
  title={Log-determinant divergences revisited: Alpha-beta and gamma log-det divergences},
  author={Cichocki, Andrzej and Cruces, Sergio and Amari, Shun-ichi},
  journal={Entropy},
  volume={17},
  number={5},
  pages={2988--3034},
  year={2015},
  publisher={MDPI}
}

@article{pbmc-kang-2018,
  title={Multiplexed droplet single-cell RNA-sequencing using natural genetic variation},
  author={Kang, Hyun Min and Subramaniam, Meena and Targ, Sasha and Nguyen, Michelle and Maliskova, Lenka and McCarthy, Elizabeth and Wan, Eunice and Wong, Simon and Byrnes, Lauren and Lanata, Cristina M and others},
  journal={Nature biotechnology},
  volume={36},
  number={1},
  pages={89--94},
  year={2018},
  publisher={Nature Publishing Group US, New York}
}
